\documentclass[10pt,twocolumn,letterpaper]{article}
\usepackage[pagenumbers]{cvpr}
\makeatletter
\newcommand{\clearfullpage}{%
  \clearpage
  \global\@colroom\@colht
  \global\vsize\@colht
}
\makeatother

\definecolor{cvprblue}{rgb}{0.21,0.49,0.74}
\usepackage[pagebackref,bookmarksnumbered,bookmarksopen,bookmarksopenlevel=1,breaklinks,colorlinks,allcolors=cvprblue]{hyperref}
\title{\vspace*{-18pt}Same Rankings, Different Learning Outcomes:\\ Evaluating Visual Rewards for Robot Learning}
\author{Junnan Nie\qquad Linbo Zhai\qquad Zitian Fan\qquad Yixue Zhang\qquad Chenghao Liu\\[3pt]%
  Junyi Lao\qquad Yuchen Xue\qquad Xiaoyang Lu\qquad Songfang Huang\\[5pt]%
  {\normalsize Peking University}}
\hypersetup{pdftitle={Same Rankings, Different Learning Outcomes: Evaluating Visual Rewards for Robot Learning},pdfauthor={Junnan Nie, Linbo Zhai, Zitian Fan, Yixue Zhang, Chenghao Liu, Junyi Lao, Yuchen Xue, Xiaoyang Lu, Songfang Huang},pdfdisplaydoctitle=true}
\begin{document}
\maketitle
\begin{abstract}
Visual reward and value models aim to support policy learning, yet their quality is often assessed through offline temporal correlation and trajectory-quality ranking. Strong performance on these metrics has been interpreted as evidence that their predictions provide useful rewards for learning. We test this interpretation through reinforcement learning experiments in simulation and on real robots. High offline scores do not consistently translate into learning gains, and adding highly scored rewards can even hinder learning. Controlled transformations reveal substantial differences in learning outcomes despite identical ranking scores, while stronger temporal correlation can favor less effective rewards. Selecting reward models by offline scores likewise shows no clear advantage over uniform random selection. These findings show that improvements in the evaluated offline metrics do not establish improvements in learning utility. Whether presented as reward models or value models, claims that these models or their design changes improve policy learning through reward shaping require direct reinforcement learning evidence.
\end{abstract}

\section{Introduction}
\label{sec:introduction}

Visual reward models aim to accelerate policy learning and improve task success rates by providing reward shaping signals derived from visual observations and task instructions~\cite{robometer2026,robodopamine2025,rynnvalue2026,nie2026event2reward}. Prior work uses offline temporal correlation and trajectory-quality ranking metrics to compare visual reward models and assess design improvements~\cite{robometer2026,rynnvalue2026}, and interprets more accurate trajectory-quality rankings as evidence that a model can provide more useful rewards for policy learning~\cite{robometer2026}. However, whether rewards with higher offline scores are more useful for policy learning requires direct and systematic evaluation~\cite{konyushkova2020semi,wen2024rethinking,thiruvenkadam2026wrong}.

To understand this connection, we consider how visual predictions become rewards for policy learning. In progress-based reward shaping, these rewards are derived from changes in predictions between consecutive observations. Temporal correlation and trajectory-quality ranking assess how predictions relate to time and distinguish execution quality, respectively. However, these metrics do not directly establish whether the feedback derived from the predictions helps the policy learn. Predictions with identical rankings can produce different shaping rewards, while stronger temporal correlation need not make those rewards more useful. We therefore test whether offline metrics capture reward differences that affect policy learning and whether higher scores correspond to greater learning benefits.

We first test whether high temporal correlation provides reliable evidence that visual reward shaping improves policy learning. We measure Value-Order Correlation (VOC), the Spearman correlation between predicted progress and temporal position within successful trajectories~\cite{gvl2024}. On 30 LIBERO~\cite{libero2023} tasks, we compare shaping rewards from RoboMeter~\cite{robometer2026}, Robo-Dopamine~\cite{robodopamine2025}, and RynnValue~\cite{rynnvalue2026} with sparse rewards under matched training conditions and interaction budgets. Despite their high VOC scores, RoboMeter and Robo-Dopamine improve learning on some tasks but hinder it on others. RynnValue has the lowest mean VOC among the three models, yet achieves the highest mean NAUC and final success rate. In complementary PPO experiments on RoboTwin~\cite{chen2025robotwin}, mean final success with visual reward shaping is nearly identical to that with sparse rewards across three paired training runs per task and condition. These results show that high VOC scores alone do not establish that visual rewards improve policy learning.

We next test whether offline metrics capture reward differences that matter for policy learning. We transform visual predictions to preserve their ordering while changing the differences between consecutive predictions used to construct shaping rewards. VOC and trajectory-quality ranking scores remain unchanged, yet the resulting rewards lead to substantially different learning outcomes. Temporal Pearson correlation distinguishes the transformed predictions, but assigns higher scores to rewards that produce worse learning outcomes in our comparisons. These results show that rewards with different learning outcomes can receive identical offline scores, while less effective rewards may even score higher.

Finally, we examine whether offline scores help select more effective visual reward models. Across four candidate models on LIBERO-Object, choosing the highest-scoring model for each task using VOC, temporal Pearson correlation, or trajectory-quality ranking offers no clear learning advantage over uniform random selection. Real-robot comparisons also show that higher offline scores do not consistently correspond to higher task success. Together, these findings show that temporal correlation and trajectory-quality ranking can miss reward differences that affect policy learning. They challenge the use of these scores as standalone evidence for improvements in reward design or as criteria for selecting visual rewards.

\section{Related Work}
\label{sec:related-work}

\paragraph{Visual reward and value models.}
Visual reward and value models estimate task progress or completion from observations and task instructions to support robot learning~\cite{zhang2025rewind,xu2026dopamine2}. GVL~\cite{gvl2024} elicits progress estimates from pretrained vision-language models, while RoboMeter~\cite{robometer2026} and Robo-Dopamine~\cite{robodopamine2025} learn reward predictions using trajectory comparisons and process supervision, respectively. RynnValue~\cite{rynnvalue2026} learns temporal-distance estimates, and VLAC~\cite{vlac2025} integrates a progress critic with action learning. These approaches make visual predictions available for downstream learning, motivating careful evaluation of their usefulness as reward signals. Learned scores can also guide action selection at inference time~\mbox{\cite{zhang2026frozenvla,dai2025rover}}, while rewards can steer action generation through noise-space optimization~\mbox{\cite{wagenmaker2025dsrl,zhang2026coract}}.

\paragraph{Offline evaluation of visual rewards.}
Offline evaluations assess several properties of reward predictions~\mbox{\cite{luo2026critichack,thiruvenkadam2026wrong}}. GVL~\cite{gvl2024} and OpenGVL~\cite{opengvl2025} assess temporal correlation through Value-Order Correlation (VOC). Robo-Dopamine~\cite{robodopamine2025} follows GVL in measuring rank correlation between predicted progress and the chronological order of shuffled frames, whereas RoboMeter~\cite{robometer2026} reports Pearson correlation with time under the same name. RoboMeter and RynnValue also evaluate trajectory-quality rankings~\cite{robometer2026,rynnvalue2026}. Episode-level progress error in RoboReward~\cite{roboreward2026} and diagnostic tests of reversals and elapsed-time shortcuts in RoboValue~\cite{robovalue2026} cover additional properties. These evaluations characterize agreement with offline targets. We examine whether the temporal and ranking criteria tested in our study distinguish learning utility when these predictions are used as rewards.

\paragraph{Reward shaping and learning behavior.}
Potential-based reward shaping connects numerical feedback to both policy invariance and learning behavior. In tabular Q-learning, Wiewiora~\cite{wiewiora2003} shows that potential-based shaping is equivalent to a corresponding Q-value initialization, while Grze\'{s}~\cite{grzes2017} analyzes terminal-potential conditions in episodic learning. Gleave et al.~\cite{gleave2020epic} introduce EPIC, a distance between reward functions that is invariant to potential-based shaping and positive scaling. This equivalence concerns optimal policies and does not imply identical learning behavior under a finite budget. In RLHF, Razin et al.~\cite{razin2025teacher} show that reward-model accuracy alone does not ensure efficient optimization, as low reward variance under the initial policy can slow learning even with a perfectly accurate model. We test whether temporal correlation and trajectory-quality ranking support comparisons of visual reward designs and model selection for policy learning. Our experiments combine controlled changes to reward construction with comparisons among released reward models.

\section{Evaluation Setup}
\label{sec:design}

We compare offline scores with policy learning outcomes to test whether temporal correlation and trajectory-quality ranking metrics can serve as reliable proxies for downstream learning utility. We describe how visual predictions are converted into training rewards (Section~\ref{sec:reward-construction}), how offline metrics are computed (Section~\ref{sec:offline-protocol}), and how learning utility is measured (Section~\ref{sec:learning-protocol}). On LIBERO~\cite{libero2023}, we train a residual policy~\cite{johannink2018residual,xiao2025pld,joyaira2026dual} with SAC~\cite{haarnoja2018sac} to correct actions from a frozen \(\pi_{0.5}\)~\cite{pi052025} base policy, and on RoboTwin~\cite{chen2025robotwin}, we fine-tune OpenVLA-OFT~\cite{kim2025oft} with PPO~\cite{PPOSchulmanWDRK17}. The training and evaluation setup for our real-robot experiments is described in Section~\ref{sec:real-world-utility}.

\subsection{Visual Reward Construction}
\label{sec:reward-construction}

We use visual predictions to construct potentials for shaping sparse environment rewards. RoboMeter, Robo-Dopamine, and Event2Reward provide progress scores in \([0,1]\), while RynnValue predicts remaining completion time in seconds. Following RynnValue's reinforcement-learning setup~\cite{rynnvalue2026}, we use the negative of its time prediction as the shaping score and set the shaping weight to \(\lambda=0.1\). The other three models use \(\lambda=1.0\). Let \(q_m(z)\) denote the resulting score for model \(m\), where \(z\) contains its visual observations and task context. We set \(\Phi(z)=q_m(z)\) and, for consecutive queries at \(z_t\) and \(z_{t+1}\), construct the training reward as
\begin{equation}
    \widetilde R_t = R_{\mathrm{env},t} + \lambda\left[\gamma\Phi(z_{t+1})-\Phi(z_t)\right],
    \label{eq:training-reward}
\end{equation}
where \(R_{\mathrm{env},t}\) is the discounted environment reward between queries and \(\gamma\) is the corresponding discount factor. With \(\lambda=1\), Eq.~\eqref{eq:training-reward} has the same form as the policy-invariant shaping reward that Robo-Dopamine uses for policy learning~\cite{robodopamine2025}. All reward models remain frozen during policy training. Model interfaces are detailed in Appendix A.

Under standard conditions, this construction preserves the optimal policies of the original task~\cite{ng1999policy}, as detailed in Appendix A. It can nevertheless change how quickly a policy learns and the performance it reaches within a finite training budget. We therefore compare success-rate learning curves over fixed training budgets (Section~\ref{sec:learning-protocol}). We query the reward models at action-chunk boundaries~\mbox{\cite{chi2023diffusion,nie2026pace,wang2026topodex,zhang2026joyaira01}} in both LIBERO and RoboTwin, with chunk and terminal handling detailed in Appendices A and B. The Sparse baseline uses environment rewards alone.

\subsection{Offline Evaluation Metrics}
\label{sec:offline-protocol}

We evaluate the model scores \(q_m(z)\) defined in Section~\ref{sec:reward-construction} using temporal correlation and trajectory-quality ranking. For LIBERO, both metric families are computed on offline trajectories collected separately from policy-training rollouts.

\paragraph{Temporal correlation.}
We measure the correlation between model scores and temporal position within successful trajectories, using time as a proxy for task progress. Following GVL~\cite{gvl2024}, we refer to the Spearman correlation as Value-Order Correlation (VOC). We also report the temporal Pearson correlation used by RoboMeter~\cite{robometer2026}. For a successful trajectory \(\xi\), let \(\mathbf q_\xi=(q_m(z_1),\ldots,q_m(z_{T_\xi}))\) and \(\boldsymbol\theta_\xi=(\theta_1,\ldots,\theta_{T_\xi})\) denote its prediction and query-time sequences. We compute VOC as
\begin{equation}
    \mathrm{VOC}(\xi)=\operatorname{Corr}\!\left(
        \operatorname{rank}(\mathbf q_\xi),
        \operatorname{rank}(\boldsymbol\theta_\xi)
    \right),
    \label{eq:voc}
\end{equation}
where \(\operatorname{Corr}\) denotes Pearson correlation and \(\operatorname{rank}\) assigns average ranks to ties. The temporal Pearson correlation is
\begin{equation}
    \mathrm{Pearson}(\xi)=\operatorname{Corr}\!\left(
        \mathbf q_\xi,\boldsymbol\theta_\xi
    \right).
    \label{eq:pearson}
\end{equation}
VOC measures agreement in ordering, whereas Pearson measures linear association. We compute both metrics per trajectory, average within each task, and then weight tasks equally.

\paragraph{Trajectory-quality ranking.}
We assess whether successful trajectories receive higher endpoint scores than failed trajectories within the same task. We apply RoboMeter's quality-ranking aggregation~\cite{robometer2026} to binary success--failure outcomes. Let \(\mathcal S\) and \(\mathcal F\) denote the successful and failed trajectory sets of a task. We define the endpoint score as the model's last queried score on each trajectory, \(q_{m,\mathrm{end}}(\xi)=q_m(z_{T_\xi})\). Terminal masking applies only to reward construction and leaves these offline scores unchanged. Following RoboMeter's quality-class aggregation, we average Kendall's \(\tau_a\) over all success--failure trajectory pairs.
\begin{equation}
    \tau_a=
    \frac{1}{|\mathcal S|\,|\mathcal F|}
    \sum_{\substack{\xi_s\in\mathcal S\\\xi_f\in\mathcal F}}
    \operatorname{sgn}\!\left(
        q_{m,\mathrm{end}}(\xi_s)-q_{m,\mathrm{end}}(\xi_f)
    \right).
    \label{eq:quality-ranking}
\end{equation}
We average \(\tau_a\) equally over tasks containing both successful and failed trajectories. The resulting \(\tau_a\) depends only on the ordering of endpoint scores, including ties.

\subsection{Downstream Learning Evaluation}
\label{sec:learning-protocol}
\label{sec:utility-statistics}

We evaluate learning utility through policy performance over a fixed training budget and the final task success rate. We measure success in separate evaluation episodes at regular policy checkpoints. Within each task and experiment, reward conditions share the same base policy, learner configuration, and training budget.

For LIBERO, our primary measure of learning utility is the normalized area under the evaluation success-rate curve (NAUC),
\begin{equation}
    U_B = \frac{100}{B}\int_0^B p(e)\,\mathrm{d}e,
    \label{eq:nauc}
\end{equation}
where \(B=300\mathrm{K}\) environment steps and \(p(e)\in[0,1]\) is the evaluation success rate at step \(e\). NAUC measures average policy performance over the interaction budget, accounting for the learning trajectory rather than only its endpoint. We also report the final task success rate at 300K environment steps. For RoboTwin, we report final success after 500 PPO iterations, averaged over three paired training runs per task and condition. NAUC and success rates are reported as percentages.

LIBERO learning curves in the main text show training success, while NAUC and final success are computed from separate evaluations. RoboTwin curves show checkpoint evaluation success. We average results equally across tasks. Paired differences are computed within each task and seed before averaging.

\begin{figure*}[t]
    \centering
    \includegraphics[width=\textwidth]{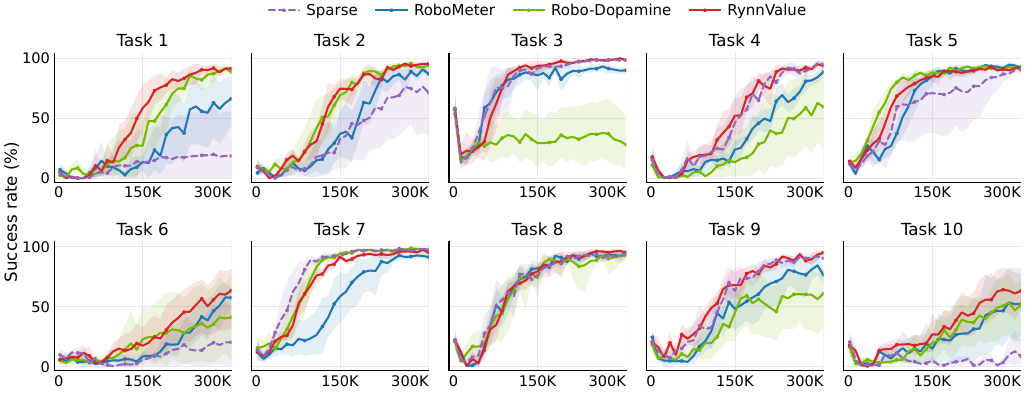}
    \caption{\textbf{Training success on ten LIBERO tasks.} Success rates are computed for each consecutive interval of 10K environment steps, with curves showing the average over five seeds. Shaded regions indicate pointwise 95\% bootstrap confidence intervals. Complete results are in Appendix B.}
    \label{fig:voc450-representative}
\end{figure*}

\section{Evaluating Offline Metrics}
\label{sec:findings}

\subsection{High Scores and Learning Utility}
\label{sec:utility-overview}

We test whether high VOC scores indicate that visual reward shaping will accelerate policy learning or improve final success rates. We evaluate RoboMeter, Robo-Dopamine, and RynnValue on 30 LIBERO tasks, with ten tasks each from the Spatial, Object, and Goal suites. We measure VOC on the same 20 successful demonstrations per task, following the protocol in Section~\ref{sec:offline-protocol}, with data and scoring details provided in Appendix B. Averaged equally across tasks, VOC is 0.9249 for RoboMeter, 0.9885 for Robo-Dopamine, and 0.8081 for RynnValue. We then compare potential-based shaping from each model against Sparse on these same tasks to assess the learning benefits associated with these scores (Table~\ref{tab:voc450-summary}).

\begin{table}[tbp]
\centering
\caption{\textbf{Offline scores and learning outcomes on LIBERO.} Offline scores are averaged across 30 tasks. Learning outcomes are averaged over five training seeds per task and then across tasks. NAUC and success rate are percentages, with success evaluated at 300K environment steps. Bold indicates column maxima. Evaluation details and complete results are in Appendix B.}
\label{tab:voc450-summary}
\begingroup\fontsize{9}{11}\selectfont
\setlength{\tabcolsep}{2pt}\renewcommand{\arraystretch}{1.2}
\newcommand{\voctablemetrichead}[2]{\makebox[#1][c]{#2\rlap{\,$\uparrow$}}}
\begin{tabular*}{\linewidth}{@{\extracolsep{\fill}}lccc@{}}
\toprule
Reward & \voctablemetrichead{32pt}{VOC} & \voctablemetrichead{39pt}{NAUC} & \voctablemetrichead{45pt}{Success} \\
\midrule
Sparse & --- & 39.68 & 60.63 \\
RoboMeter & 0.9249 & 36.01 & 63.83 \\
Robo-Dopamine & \textbf{0.9885} & 38.06 & 63.24 \\
RynnValue & 0.8081 & \textbf{44.67} & \textbf{77.28} \\
\bottomrule\end{tabular*}
\endgroup
\end{table}

\begin{table}[tbp]
\centering
\caption{\textbf{Success rates on ten RoboTwin tasks (\%).} Results average three paired training runs per task and condition at PPO iteration 500. $\Delta$ is Robo-Dopamine minus Sparse in percentage points before rounding. Curves, per-run results, standard deviations, and paired confidence intervals are in Appendix~B.}
\label{tab:robotwin-utility}
\begingroup\fontsize{9}{11}\selectfont
\setlength{\tabcolsep}{3pt}\renewcommand{\arraystretch}{1.15}
\begin{tabular*}{\linewidth}{@{\extracolsep{\fill}}lrrr@{}}
\toprule
Task & Sparse & Robo-Dopamine & $\Delta$ \\
\midrule
Stack blocks two & 79.95 & 77.08 & $-2.86$ \\
Place a2b right & 41.67 & 47.14 & $+5.47$ \\
Blocks ranking size & 32.81 & 35.94 & $+3.12$ \\
Grab roller & 41.93 & 41.15 & $-0.78$ \\
Place phone stand & 64.32 & 61.98 & $-2.34$ \\
Lift pot & 19.79 & 20.31 & $+0.52$ \\
Move pillbottle pad & 13.80 & 15.62 & $+1.82$ \\
Pick diverse bottles & 36.46 & 39.84 & $+3.39$ \\
Place a2b left & 48.96 & 41.41 & $-7.55$ \\
Place mouse pad & 24.74 & 23.70 & $-1.04$ \\
\midrule
Ten-task average & 40.44 & 40.42 & $-0.03$ \\
\bottomrule
\end{tabular*}
\endgroup
\end{table}

High VOC does not consistently translate into learning gains over Sparse. On Task~3, for example, VOC is approximately 0.99 for Robo-Dopamine, yet adding its rewards reduces final success from 95.6\% to 29.2\% (Appendices B and D). Figure~\ref{fig:voc450-representative} shows training curves for ten tasks chosen to illustrate the range of outcomes, with results for all 30 tasks in Appendix B. This mismatch also appears beyond the individual example. Robo-Dopamine achieves VOC $\geq 0.98$ on 26 of the 30 evaluated tasks. Adding its rewards improves mean NAUC over Sparse on 15 of these tasks. On the remaining 11, however, mean NAUC falls below the sparse-reward baseline, indicating that the additional shaping rewards hinder rather than improve learning over the training budget despite their high VOC scores. Across all 30 tasks, RoboMeter and Robo-Dopamine achieve slightly higher mean final success rates than Sparse, but their lower mean NAUC indicates worse average performance over the training budget (Table~\ref{tab:voc450-summary}). RynnValue has the lowest mean VOC of the three models, yet it achieves the highest mean NAUC and final success, and is the only model whose mean NAUC exceeds Sparse.

We further evaluate learning utility on ten RoboTwin2.0~\cite{chen2025robotwin} tasks by fine-tuning OpenVLA-OFT~\cite{kim2025oft} policies with PPO~\cite{PPOSchulmanWDRK17}. We compare Sparse with shaping rewards from Robo-Dopamine, whose authors report high VOC on this benchmark~\cite{robodopamine2025}. We perform three paired training runs per task and condition. At PPO iteration 500, mean success is 40.44\% with Sparse and 40.42\% with visual reward shaping (Table~\ref{tab:robotwin-utility}). Paired comparisons show no clear mean success advantage from shaping, with uncertainty estimates reported in Appendix B. Early gains also need not persist. On Stack blocks two, the shaping condition leads at iteration 100 but finishes below Sparse at iteration 500 (Appendix B).

\subsection{Metrics under Reward Transformations}
\label{sec:ranking-utility}
\label{sec:controlled-comparison}
\begingroup
\clubpenalty=10000
\begin{figure*}[t]
    \centering
    \includegraphics[width=\textwidth]{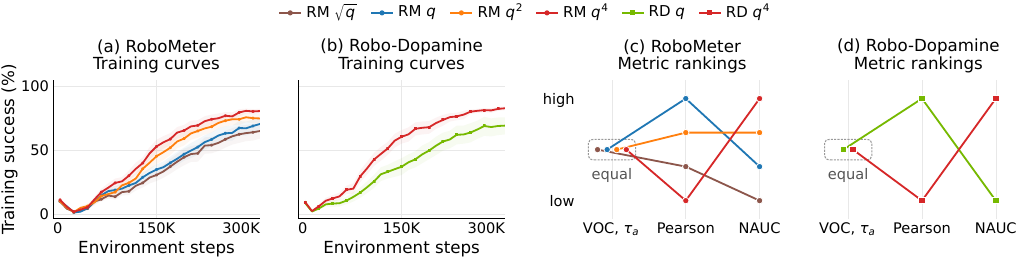}
    \caption{\textbf{Offline metrics and learning utility under reward transformations.} (a,b) Training success over consecutive intervals of 10K environment steps, averaged over five seeds and ten tasks. Shading indicates pointwise 95\% bootstrap confidence intervals. (c,d) Pearson and NAUC rank reward transformations differently within each model, while VOC and $\tau_a$ remain unchanged. Details are in Appendix C.}
    \label{fig:ranking-utility}
\end{figure*}

We next test whether offline metrics capture reward differences that affect policy learning. Applying a strictly increasing transformation $f$ to model predictions preserves their order and ties, leaving Spearman VOC and endpoint-based trajectory-quality $\tau_a$ unchanged. However, for a nonterminal transition between consecutive queries, the shaping term before multiplication by $\lambda$ depends on the prediction values,
\begin{equation}
    F_f(u,v)=\gamma f(v)-f(u),
    \label{eq:transformed-shaping-feedback}
\end{equation}
where $u$ and $v$ are consecutive predictions and $\gamma$ is the query-transition discount from Section~\ref{sec:reward-construction}. Preserving rankings therefore does not guarantee unchanged shaping feedback. We test whether these differences, undetected by the ranking metrics, affect policy learning. Full proofs are provided in Appendix C.

On ten LIBERO-Object tasks, we hold each reward model fixed and compare potentials $\Phi_p(z)=q_m(z)^p$, using $p\in\{\tfrac12,1,2,4\}$ for RoboMeter and $p\in\{1,4\}$ for Robo-Dopamine. We compare the resulting rewards under the same learning conditions and training budget defined in Section~\ref{sec:learning-protocol}.

\begin{table}[t]
    \centering
\caption{\textbf{Reward transformations on LIBERO-Object.} Offline scores are averaged across ten tasks. Learning outcomes are averaged over five training seeds per task and then across tasks. NAUC and success rate are percentages, with success evaluated at 300K environment steps. RM denotes RoboMeter and RD denotes Robo-Dopamine. Bold highlights the best Pearson and learning outcomes per model. RoboMeter\textquotesingle{}s $q$ results are from Section~\ref{sec:utility-overview}. Offline trajectories and Robo-Dopamine training runs differ from Table~\ref{tab:offline-selection}. Data sources, paired differences, and confidence intervals are in Appendix C.}
\label{tab:ranking-utility}
\begingroup\fontsize{9}{11}\selectfont
\setlength{\tabcolsep}{2pt}\renewcommand{\arraystretch}{1.18}
\begin{tabular*}{\linewidth}{@{\extracolsep{\fill}}llcccc@{}}
\toprule
Model & Potential & VOC $\uparrow$ & Pearson $\uparrow$ & NAUC $\uparrow$ & Success $\uparrow$ \\
\midrule
RM & $\sqrt q$ & 0.9722 & 0.9457 & 32.91 & 63.52 \\
 & $q$ & 0.9722 & \textbf{0.9601} & 35.73 & 69.68 \\
 & $q^2$ & 0.9722 & 0.9530 & 41.83 & 76.36 \\
 & $q^4$ & 0.9722 & 0.8912 & \textbf{46.64} & \textbf{79.48} \\
\midrule
RD & $q$ & 0.9957 & \textbf{0.9913} & 37.62 & 72.20 \\
 & $q^4$ & 0.9957 & 0.8266 & \textbf{50.55} & \textbf{81.84} \\
\bottomrule
\end{tabular*}
\endgroup

\end{table}

Identical VOC and $\tau_a$ scores correspond to substantially different learning outcomes within each model (Figure~\ref{fig:ranking-utility}). For RoboMeter, $q^4$ achieves higher mean NAUC than the original $q$, and exceeds $\sqrt q$ by 13.73 percentage points. For Robo-Dopamine, $q^4$ improves mean NAUC over the original $q$ on all ten tasks, with an average gain of 12.93 percentage points. Paired comparisons and their 95\% bootstrap confidence intervals are reported in Appendix C. Both models also achieve higher mean final success with $q^4$ than with their original rewards (Table~\ref{tab:ranking-utility}). For RoboMeter, matching the overall magnitudes of the shaping rewards on fixed reference transitions leaves the $q^4$ versus $\sqrt q$ learning gap nearly unchanged (Appendix C). Equal scores on these ranking metrics therefore do not imply equal learning utility.

Pearson distinguishes these reward variants, but favors rewards that are less effective for policy learning. For both models, the original $q$ receives the highest Pearson score, while $q^4$ receives the lowest. Yet $q^4$ achieves the highest mean NAUC and final success among the evaluated variants (Table~\ref{tab:ranking-utility}). Higher temporal linear correlation therefore does not imply greater learning utility.

Pearson can also remain unchanged when final success differs. In a separate four-task RoboMeter experiment, shifting the predicted scores from $q$ to $q-1$ preserves Pearson and ranking scores, yet increases mean final success from 59.17\% to 80.17\%. Full results and uncertainty analyses are provided in Appendix C.

RoboMeter~\cite{robometer2026} interprets higher trajectory-quality ranking accuracy as evidence that a model can provide appropriate reward signals for policy learning. Our results show that neither trajectory-quality ranking nor temporal correlation alone establishes the learning utility of a reward. Claims that a reward model better supports reinforcement learning therefore require direct policy-learning evidence.

\par\endgroup

\subsection{Reward Selection by Offline Scores}
\label{sec:offline-selection}
\label{sec:selection-protocol}

We test whether offline scores help choose reward models that improve policy learning. We compare four publicly available reward models on ten LIBERO-Object tasks, namely RoboMeter, Robo-Dopamine, Event2Reward~\cite{nie2026event2reward}, and RynnValue~\cite{rynnvalue2026}. For each task, we score all four models on the same offline data and separately select the highest-scoring model under VOC, Pearson, or $\tau_a$. We compare these selections with four fixed choices, each using one of the models for all ten tasks. We also compare with choosing among the four models with equal probability on each task. All choices are assessed using policy-learning results obtained under the settings of Section~\ref{sec:utility-overview}.

\begin{table}[tbp]
\caption{\textbf{Reward model comparison and selection.} Offline scores are averaged across ten LIBERO-Object tasks. Learning outcomes are averaged over five training seeds per task and then across tasks. Success is evaluated at 300K environment steps. Sparse is excluded from selection. Uniform random averages the four candidates\textquotesingle{} outcomes equally per task. Bold indicates column maxima within each block. Evaluation details are in Appendix D.}
\label{tab:offline-selection}
\centering
\begingroup\definecolor{baselinegray}{RGB}{240,243,246}\fontsize{9}{11}\selectfont
\setlength{\tabcolsep}{2pt}\renewcommand{\arraystretch}{1.2}
\newcommand{\metrichead}[2]{\makebox[#1][c]{#2\rlap{\,$\uparrow$}}}
\begin{tabular*}{\linewidth}{@{\extracolsep{\fill}}lcccc@{}}
\toprule
& \multicolumn{2}{c}{Offline scores} & \multicolumn{2}{c}{Learning outcomes (\%)} \\
\cmidrule(lr){2-3}\cmidrule(l){4-5}
Model & \metrichead{32pt}{VOC} & \metrichead{32pt}{$\tau_a$} & \metrichead{39pt}{NAUC} & \metrichead{45pt}{Success} \\
\midrule
Sparse & --- & --- & 34.40 & 61.48 \\
RoboMeter & 0.9390 & \textbf{0.8079} & 35.73 & 69.68 \\
Robo-Dopamine & \textbf{0.9935} & 0.3417 & 41.00 & 75.20 \\
Event2Reward & 0.6394 & 0.6433 & \textbf{46.02} & \textbf{83.84} \\
RynnValue & 0.7773 & 0.6508 & 45.94 & 82.64 \\
\midrule[\heavyrulewidth]
\multicolumn{3}{@{}l}{Selection rule} & \metrichead{39pt}{NAUC} & \metrichead{45pt}{Success} \\
\addlinespace[2pt]
\multicolumn{3}{@{}l}{Select by VOC / Pearson} & 40.87 & 75.24 \\
\multicolumn{3}{@{}l}{Select by $\tau_a$} & \textbf{42.69} & 76.21 \\
\multicolumn{3}{@{}l}{\makebox[0pt][l]{\color{baselinegray}\rule[-3pt]{\linewidth}{12pt}}Uniform random} & 42.17 & \textbf{77.84} \\
\bottomrule
\end{tabular*}
\endgroup
\end{table}

\begin{figure}[tbp]
    \centering
    \includegraphics[width=\linewidth]{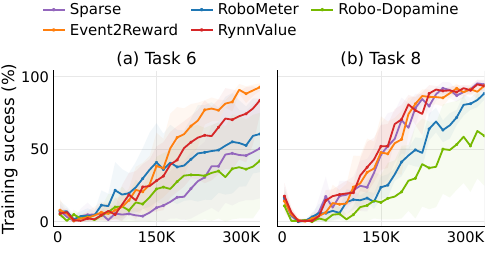}
    \caption{\textbf{Training success on two LIBERO-Object tasks.} Success rates are computed for each consecutive interval of 10K environment steps, with curves showing the average over five seeds. Shaded regions indicate pointwise 95\% bootstrap intervals.}
    \label{fig:selection-examples}
\end{figure}

RoboMeter and Robo-Dopamine have higher mean VOC scores than Event2Reward and RynnValue, but lower mean NAUC and final success (Table~\ref{tab:offline-selection}). RoboMeter has the highest mean $\tau_a$ but the lowest mean NAUC and final success.

VOC and Pearson make identical model choices across all ten tasks, yielding lower mean NAUC and final success than uniform random selection. Selection by $\tau_a$ achieves slightly higher mean NAUC but lower final success (Table~\ref{tab:offline-selection}). Paired comparisons show no clear advantage over random selection for either selection rule in either measure, with confidence intervals reported in Appendix D.

On the chocolate pudding task (Object 8), VOC and Pearson select Robo-Dopamine, whose reward yields a mean NAUC of 22.41\% (Figure~\ref{fig:selection-examples}b). The $\tau_a$ rule selects RoboMeter, yielding 33.65\%. Both fall below Sparse at 48.37\%, while RynnValue yields 49.16\%.

We also evaluate selection across all 30 LIBERO tasks, using RoboMeter, Robo-Dopamine, and RynnValue as candidates. VOC and Pearson select Robo-Dopamine on every task. The resulting mean NAUC is 38.06\%, compared with 39.58\% for uniform random selection and 44.67\% for using RynnValue on every task (Appendix D).

Across the evaluated tasks and candidate models, selection by offline scores shows no clear learning advantage over uniform random selection.

\subsection{Diagnosing Reward Predictions}
\label{sec:prediction-diagnostics}

\begin{figure*}[t]
    \centering
    \includegraphics[width=\textwidth]{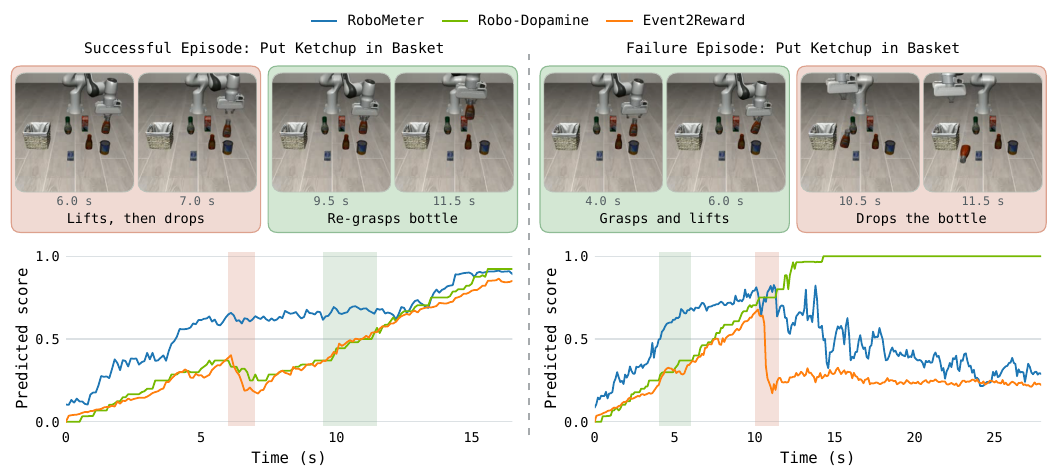}
    \caption{\textbf{Reward predictions during object loss and recovery.} Left and right show successful and failed executions of the same LIBERO-Object task. Keyframes show selected stages. In the plots, red bands mark the drop, and green bands mark re-grasping (left) or grasping and lifting (right). Predictions are shown without smoothing or rescaling.}
    \label{fig:object-qualitative-diagnostics}
\end{figure*}

We next examine whether correct trajectory-quality rankings establish appropriate local feedback. Consider predictions $q_t$ along each trajectory and modified predictions $\widehat q_t=q_t+e_t$, with $e_T=0$ at the final query. Every endpoint score remains unchanged, so endpoint-based trajectory-quality rankings are identical. For a nonterminal transition, however, the shaping terms before multiplication by $\lambda$ differ by
\begin{equation}
    \widehat F_t-F_t=\gamma e_{t+1}-e_t.
    \label{eq:endpoint-local-feedback}
\end{equation}
Thus, identical endpoint scores can coexist with different local feedback. Correctly ordering final outcomes does not establish whether predictions respond appropriately to a loss or recovery of progress (Appendix~C).

Figure~\ref{fig:object-qualitative-diagnostics} compares three reward models on two executions of placing a ketchup bottle in a basket. Both executions contain a dropped bottle, but only the successful execution recovers through re-grasping. In that execution, Robo-Dopamine and Event2Reward scores decrease after the drop and rise during recovery, while RoboMeter responds less clearly to the drop. In the failed execution, Robo-Dopamine scores approach their maximum despite the absence of recovery. RoboMeter fluctuates before ending at a low score, while Event2Reward remains below its pre-drop level.

RoboMeter correctly orders the two executions by their endpoint scores, yet responds weakly to the drop in the successful execution. This illustrates how correct outcome ranking can coexist with an inadequate local response. VOC and Pearson assess temporal association rather than directly evaluating responses to specific losses or recoveries of progress.

\subsection{Learning Utility on Real Robots}
\label{sec:real-world-utility}

\begin{figure*}[t]
    \centering
    \includegraphics[width=\textwidth]{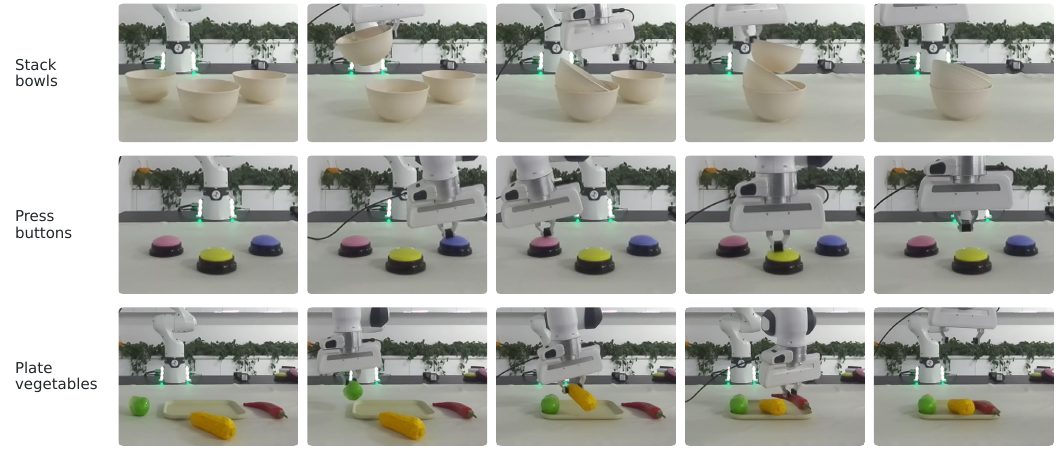}
    \caption{\textbf{Real-robot manipulation tasks.} From top to bottom, the tasks are Stack Bowls, Press Buttons, and Plate Vegetables. Each row shows the task progressing from left to right.}
    \label{fig:real-world-tasks}
\end{figure*}

We further evaluate the learning utility of visual rewards on three Franka manipulation tasks, Stack Bowls, Press Buttons, and Plate Vegetables (Figure~\ref{fig:real-world-tasks}). We compare Sparse with shaping rewards from RoboMeter and Robo-Dopamine, using StarVLA-GR00T~\cite{community2026starvla} as the base policy. For each task, all reward conditions start from the same checkpoint, trained on 50 trajectories for 30,000 steps with a batch size of 32.

Online learning uses DSRL~\cite{wagenmaker2025dsrl} to control the base policy's latent noise while the base policy and reward models remain frozen. In our asynchronous actor--learner system, the learner updates during episode execution and pauses between episodes. Rewards are computed during resets, before interaction and learning resume. Each run receives one hour of online training, including interaction, resets, and reward computation. We perform three independent runs per task and reward condition, evaluate each one-hour checkpoint over 40 autonomous episodes, and report the mean success rate.

For each task, we measure VOC and temporal Pearson correlation on ten successful trajectories, uniformly sampling 40 observations from each trajectory. We evaluate trajectory-quality ranking using Kendall's $\tau_b$ on ten successful, ten suboptimal, and ten failed trajectories.

\begin{table}[tbp]
\centering
\caption{\textbf{Offline scores and learning outcomes on real robots.} Each run is evaluated over 40 episodes after one hour of training. Success rate (\%) is averaged over three independent training runs. Bold indicates column maxima within each task. Per-run results and standard deviations are in Appendix B.}
\label{tab:real-world-summary}
\begingroup\fontsize{9}{11}\selectfont
\setlength{\tabcolsep}{2pt}\renewcommand{\arraystretch}{1.18}
\begin{tabular*}{\linewidth}{@{\extracolsep{\fill}}lcccc@{}}
\toprule
Reward & VOC $\uparrow$ & Pearson $\uparrow$ & $\tau_b\uparrow$ & Success $\uparrow$ \\
\midrule
\multicolumn{5}{@{}l}{\textit{Stack Bowls}} \\
Sparse & --- & --- & --- & 54.2 \\
Robo-Dopamine & \textbf{0.99} & \textbf{0.98} & 0.61 & \textbf{77.5} \\
RoboMeter & 0.96 & 0.94 & \textbf{0.82} & 65.0 \\
\midrule
\multicolumn{5}{@{}l}{\textit{Press Buttons}} \\
Sparse & --- & --- & --- & 41.7 \\
Robo-Dopamine & \textbf{0.98} & \textbf{0.97} & 0.68 & 52.5 \\
RoboMeter & 0.96 & 0.93 & \textbf{0.79} & \textbf{60.0} \\
\midrule
\multicolumn{5}{@{}l}{\textit{Plate Vegetables}} \\
Sparse & --- & --- & --- & 46.7 \\
Robo-Dopamine & 0.97 & 0.96 & 0.54 & 60.0 \\
RoboMeter & \textbf{0.99} & \textbf{0.98} & \textbf{0.74} & \textbf{72.5} \\
\bottomrule
\end{tabular*}
\endgroup
\end{table}

Both visual rewards improve mean success over Sparse on all three tasks, but higher offline scores do not consistently correspond to better learning outcomes (Table~\ref{tab:real-world-summary}). On Press Buttons, Robo-Dopamine has higher VOC and temporal Pearson scores, yet achieves 52.5\% mean success, compared with 60.0\% for RoboMeter. Kendall's $\tau_b$ favors RoboMeter on all three tasks, although Robo-Dopamine achieves higher mean success on Stack Bowls, at 77.5\% versus 65.0\%.

\section{Discussion and Limitations}
\label{sec:discussion}

Our results show that the evaluated offline metrics alone do not establish whether a visual reward improves policy learning. Optimizing models solely for these scores may improve offline performance without learning gains.

Offline evaluation should examine model predictions together with the shaping feedback received by the learner (Section~\ref{sec:ranking-utility}). Evaluation data should include losses and recoveries of task progress, as well as periods without progress, to test whether predictions track these changes (Section~\ref{sec:prediction-diagnostics}). Controls without visual input can reveal scores introduced by the evaluation procedure itself (Appendix E). These checks provide diagnostics of prediction and reward behavior. Their ability to predict learning utility remains to be validated.

Shaping rewards should be compared against sparse task rewards to determine whether adding the learned reward improves learning. Comparisons between reward models should use the same policy-learning setup and training budget. Both performance over training and final success should be reported across tasks, since higher final success can coexist with worse performance during learning. Claims about individual design components should likewise be tested through ablations that measure their effects on policy learning.

We evaluate visual predictions as potential-based shaping rewards. Model-specific tuning of shaping functions and weights~\cite{shen2026pressure} may change the relative performance reported here. Whether the same offline metrics reflect the utility of visual predictions for advantage weighting or data filtering remains to be tested.

\section{Conclusion}
\label{sec:conclusion}

We evaluated whether temporal correlation and trajectory-quality ranking support comparisons of visual reward designs and model selection for policy learning. Higher offline scores did not consistently correspond to better learning outcomes, and identical ranking scores corresponded to substantially different learning outcomes. Selecting reward models by offline scores showed no clear advantage over uniform random selection. These findings show that temporal agreement and correct outcome ordering alone do not establish the effectiveness of the resulting shaping rewards. Reward designs and model choices should therefore be evaluated by their effects on policy learning.

\clearpage
\pdfbookmark[1]{LLM Usage Statement}{statement}
\section*{LLM Usage Statement}
We used LLM-based coding and writing assistants (OpenAI Codex and Anthropic Claude) in this work. They drafted and edited text that the authors then revised, implemented and ran experiment, analysis and plotting code under author direction, and helped check references and formatting. The authors designed the study and verified all results, figures and citations against the experimental records. The authors take full responsibility for the content of this paper.

{\small
\raggedbottom
\pdfbookmark[1]{References}{refs}
\bibliographystyle{ieeenat_fullname}
\bibliography{main}
\clearpage
}
\onecolumn
\begingroup
\pdfbookmark[1]{Appendix Contents}{appendixcontents}
\setlength{\parindent}{0pt}
\setlength{\parskip}{0pt}
\newcommand{\navrow}[2]{\noindent\hyperref[#1]{\makebox[36pt][l]{\ref*{#1}}#2}\nobreak\leaders\hbox to .65em{\hss\textcolor{black!32}{.}\hss}\hfill\nobreak\hyperref[#1]{\makebox[2em][r]{\pageref*{#1}}}\par}
\newcommand{\navpart}[2]{\par\vspace{10pt}{\large\bfseries\navrow{#1}{#2}}}
\newcommand{\navitem}[2]{{\hypersetup{linkcolor=black}\fontsize{10.5}{16.5}\selectfont\navrow{#1}{#2}}}
\begin{center}
\begin{minipage}{0.91\linewidth}
{\LARGE\bfseries Appendix Contents}\par
\vspace{4pt}
{\color{cvprblue}\hrule height .75pt}
\navpart{nav:1}{Evaluation Details}
\navitem{nav:2}{Reward Models and Scoring Interfaces}
\navitem{nav:3}{Reward Construction and Return Invariance}
\navitem{nav:4}{Offline Metrics}
\navitem{nav:5}{Learning Evaluation and Statistical Units}
\navitem{nav:6}{Training Curves and Evaluation Curves}
\navpart{nav:7}{Learning Utility across Tasks}
\navitem{nav:8}{LIBERO}
\navitem{nav:9}{RoboTwin}
\navitem{nav:10}{Real-Robot Results}
\navpart{nav:11}{Controlled Reward Transformations}
\navitem{nav:12}{Ordering Invariance and Reward Differences}
\navitem{nav:13}{Offline Scoring Protocol}
\navitem{nav:14}{Learning Comparisons and Magnitude Calibration}
\navitem{nav:15}{Offline Equivalence and Family Results}
\navitem{nav:16}{Matched Comparisons and Uncertainty}
\navitem{nav:17}{Reward Transformations with Fixed Learner Updates}
\navitem{nav:18}{Recorded Outcome Discrimination}
\navitem{nav:19}{Translation and Inference-Retaining Sparse Controls}
\navitem{nav:20}{Shaping-Weight Sensitivity}
\navitem{nav:21}{Geometric Intervention Outside a Reference Envelope}
\navpart{nav:22}{Reward Selection by Offline Scores}
\navitem{nav:23}{Four-Candidate Object Comparison}
\navitem{nav:24}{Three-Candidate Extension across 30 Tasks}
\navitem{nav:25}{Two-Candidate Extension across 30 Tasks}
\navitem{nav:26}{Three-Candidate Selection on Object}
\navpart{nav:27}{Scores without Visual Input}
\navitem{nav:28}{Controls and Score Extraction}
\navitem{nav:29}{Results and Interpretation}
\end{minipage}
\end{center}
\endgroup
\twocolumn

\appendix
\begingroup
\raggedbottom
\setcounter{topnumber}{4}
\setcounter{bottomnumber}{3}
\setcounter{totalnumber}{6}
\setcounter{dbltopnumber}{4}
\renewcommand{\topfraction}{0.94}
\renewcommand{\bottomfraction}{0.90}
\renewcommand{\textfraction}{0.05}
\renewcommand{\floatpagefraction}{0.88}
\renewcommand{\dbltopfraction}{0.94}
\renewcommand{\dblfloatpagefraction}{0.88}
\setlength{\floatsep}{9pt plus 2pt minus 2pt}
\setlength{\textfloatsep}{11pt plus 2pt minus 2pt}
\setlength{\dblfloatsep}{10pt plus 2pt minus 2pt}
\setlength{\dbltextfloatsep}{11pt plus 2pt minus 2pt}
\makeatletter
\setlength{\@fptop}{0pt}
\setlength{\@fpsep}{12pt}
\setlength{\@fpbot}{0pt plus 1fil}
\setlength{\@dblfptop}{0pt}
\setlength{\@dblfpsep}{12pt}
\setlength{\@dblfpbot}{0pt plus 1fil}
\makeatother

\captionsetup[table]{skip=5pt}
\captionsetup[figure]{skip=6pt}

\newsavebox{\VOCsummarybox}
\newsavebox{\VOCdetailbox}
\newsavebox{\VOCchoicebox}

\section{Evaluation Details}\label{nav:1}
\label{app:evaluation-details}

\subsection{Reward Models and Scoring Interfaces}\label{nav:2}
\label{app:model-interfaces}

We use publicly released checkpoints for all four reward models and keep them frozen during policy learning. Each query uses the task instruction and the model-specific visual context described below. The scalar score defines the potential in Equation~\ref{eq:training-reward}. The same scoring interface is used for offline evaluation and reward construction within each comparison. Offline endpoint scores retain the model prediction, while terminal masking applies only when constructing training rewards.

\paragraph{RoboMeter.}
We use the 4B checkpoint~\cite{robometer2026}. The scorer receives a causal main-camera prefix of at most eight sampled frames, retaining the initial and current observations. Its parsed progress prediction is clipped to $[0,1]$ and used with shaping weight $\lambda=1$.

\paragraph{Robo-Dopamine.}
We evaluate Robo-Dopamine~\cite{robodopamine2025} using the 4B preview checkpoint from the GRM 2.0 release. Forward scoring uses fixed task-reference and goal images together with episode-start and current observations. In LIBERO, the scorer uses the recorded multiview context. The parsed progress score is clipped to $[0,1]$ and used with $\lambda=1$. The RoboTwin configuration and its additional Fusion comparison are specified in Appendix B.

\paragraph{Event2Reward.}
We use the 4B checkpoint released for LIBERO-Object~\cite{nie2026event2reward}. The scorer uses the task instruction, episode-start view, a fixed independent task-goal image, and five consecutive main-camera observations. It returns expected progress under a 101-bin distribution, with values in $[0,1]$ and $\lambda=1$. Offline inference uses BF16, SDPA, and batch size one. Appendix D describes the shared selection pool and its trajectory filtering.

\paragraph{RynnValue.}
We use the 4B quantile checkpoint without further adaptation~\cite{rynnvalue2026}. Each query contains the task instruction and four main-camera frames sampled uniformly from the episode start through the current observation. The model predicts remaining completion time in seconds, in the range $[0,636.3]$. Following its reinforcement-learning setup, we negate this prediction to obtain the potential and use $\lambda=0.1$. The resulting score is not clipped to $[0,1]$. Query timing, discounting, and terminal handling follow the same conventions as the other candidates.

\subsection{Reward Construction and Return Invariance}\label{nav:3}
\label{app:reward-details}

The model-specific scores in Section~\ref{app:model-interfaces} define the potential \(\Phi(z)\). We query the reward model at chunk boundaries. In LIBERO, for a chunk of \(k\) executed environment steps, the implemented training reward is
\begin{equation}
    \widetilde R = R_{\mathrm{env}} + \lambda\left[\gamma_{\mathrm{env}}^k b\,\Phi(z')-\Phi(z)\right],
    \label{eq:chunk-training-reward}
\end{equation}
where \(\gamma_{\mathrm{env}}\) is the per-environment-step discount and \(R_{\mathrm{env}}=\sum_{i=0}^{k-1}\gamma_{\mathrm{env}}^i r_{\mathrm{env},i}\) is the within-chunk discounted environment reward. This expands the query-level notation in Equation~\ref{eq:training-reward} to show the actual chunk length and terminal treatment. The continuation mask \(b\) is zero at episode termination or time-limit truncation and one otherwise. Normal LIBERO chunks contain five steps, and early termination uses the actual executed length. The shaping weight is fixed within each run. Appendix B gives the suite-specific discounts, and Appendix C specifies the coefficients used for the calibrated comparisons.

\paragraph{Episodic return invariance.}
Potential-based shaping preserves optimal policies when its boundary and discount conventions satisfy the return-invariance conditions~\cite{ng1999policy}. Grze{\'s}~\cite[Section~4.1, Equation~(3)]{grzes2017} writes the finite-trajectory shaped return as the original return minus the initial potential plus a discounted terminal potential. The terminal term can depend on the actions and alter the preferred policy. Setting the potential to zero wherever the learning trajectory terminates removes this term. This applies both to termination on reaching a terminal state and to a finite-horizon stopping time. It sets the terminal potential to zero, not the shaping reward on the final transition. The same physical observation can retain its original potential when it is nonterminal in another trajectory.

For LIBERO, the query-transition discount denoted by \(\gamma\) in Equation~\ref{eq:training-reward} is \(\gamma_{\mathrm{env}}^k\) for a chunk of \(k\) executed steps. We use the same discount in the environment return and shaping increments and hold \(\lambda\) fixed within each training run. Episode termination and time-limit truncation end the finite trajectory considered here, so the next potential is zeroed at both boundaries as required by the episodic argument above. RoboTwin instead uses a fixed discount per action chunk and sums rewards within each chunk without an inner discount. Section~\ref{app:robotwin-details} gives its reward, return, and advantage calculations and the corresponding return-invariance identity.

Consider an episode of \(N\) LIBERO chunks with lengths \(k_j\), cumulative times \(T_0=0\) and \(T_{j+1}=T_j+k_j\), and potentials \(\Phi_j=\Phi(z_j)\). Let \(b_j=1\) for \(j<N-1\) and \(b_{N-1}=0\). The discounted shaping contribution is
\begin{equation}
\begin{aligned}
    &\sum_{j=0}^{N-1}\gamma_{\mathrm{env}}^{T_j}\lambda
      \bigl(\gamma_{\mathrm{env}}^{k_j}b_j\Phi_{j+1}-\Phi_j\bigr)\\
    &\qquad=\lambda\sum_{j=1}^{N-1}\gamma_{\mathrm{env}}^{T_j}\Phi_j
      -\lambda\sum_{j=0}^{N-1}\gamma_{\mathrm{env}}^{T_j}\Phi_j\\
    &\qquad=-\lambda\Phi_0.
\end{aligned}
\label{eq:episodic-shaping-telescope}
\end{equation}
The intermediate terms cancel because \(T_{j+1}=T_j+k_j\), and the terminal mask removes the final potential. Thus, the shaped episodic return equals the environment return minus \(\lambda\Phi(z_0)\). For a fixed initial context, this offset is independent of all subsequent actions. With a policy-independent initial-context distribution, its expectation is also policy independent, preserving the ordering of expected returns and the set of optimal policies. Without terminal zeroing, the remaining term \(\lambda\gamma_{\mathrm{env}}^{T_N}\Phi(z_N)\) need not be policy independent, as in the finite-horizon analysis of Grze{\'s}~\cite{grzes2017}. This return invariance does not imply identical learning updates or performance within a finite training budget. The distinction is also consistent with Wiewiora's equivalence between potential-based shaping and Q-value initialization for tabular Q-learning~\cite{wiewiora2003}.

\paragraph{Corollary. Value and advantage invariance.}
The return identity also holds when conditioning on an intermediate decision. Let $x$ denote the complete environment history at a chunk boundary, including elapsed time and the context used by the frozen reward model. Write $\Phi(x)=\Phi(z(x))$. This notation does not assume that the model input $z$ alone is a Markov state. Compare both reward definitions under the same policy $\pi$ on this common history space, with the same environment dynamics and finite-episode stopping rule. Use the discount, terminal, and fixed-$\lambda$ conventions above. Assume the returns are integrable and the potential is bounded. For any nonterminal history $x$ and admissible action $a$, the exact task-return values satisfy
\begin{equation}
\begin{aligned}
    Q^\pi_\Phi(x,a)&=Q^\pi(x,a)-\lambda\Phi(x),\\
    V^\pi_\Phi(x)&=V^\pi(x)-\lambda\Phi(x),\\
    A^\pi_\Phi(x,a)&=A^\pi(x,a).
\end{aligned}
\label{eq:value-advantage-invariance}
\end{equation}
Here $Q^\pi_\Phi$ and $V^\pi_\Phi$ use shaped rewards, $Q^\pi$ and $V^\pi$ use environment rewards, and $A^\pi=Q^\pi-V^\pi$.

\noindent\textit{Proof.}
Apply Equation~\ref{eq:episodic-shaping-telescope} to the remaining chunks starting at $x$, resetting the cumulative discount exponent to zero at this boundary. On every continuation, the shaped remaining return equals the environment remaining return minus $\lambda\Phi(x)$. Conditional expectation given $(x,a)$ gives the first identity. Averaging over $a\sim\pi(\cdot\mid x)$ gives the second because the offset is action independent. Subtracting the second identity from the first gives the third. Terminal masking removes the final potential for every continuation, including one that ends at the finite horizon.

These identities concern exact values for the same policy and task-return objective. They preserve action advantages while permitting different intermediate reward values. They do not require finite-training value estimates to have already learned the corresponding offset.

\paragraph{Temporal-difference error under critic compensation.}
A one-step state-value TD identity makes this distinction explicit on a common transition, independently of the learner's optimization rule. Let $d=\gamma_{\mathrm{env}}^k b$ and let $\widehat V$ and $\widehat V_\Phi$ be two arbitrary state-value estimates. Define their compensation residual by
\begin{equation}
    e(x)=\widehat V_\Phi(x)-\widehat V(x)+\lambda\Phi(x).
    \label{eq:critic-compensation-residual}
\end{equation}
Using the same chunk reward, discount, and terminal mask, define
\begin{equation}
\begin{aligned}
    \delta&=R_{\mathrm{env}}+d\widehat V(x')-\widehat V(x),\\
    \delta_\Phi&=\widetilde R+d\widehat V_\Phi(x')-\widehat V_\Phi(x).
\end{aligned}
\label{eq:paired-td-errors}
\end{equation}
Then
\begin{equation}
    \delta_\Phi-\delta=d\,e(x')-e(x).
    \label{eq:td-compensation-identity}
\end{equation}

\noindent\textit{Proof.}
Substitute $\widehat V_\Phi=\widehat V-\lambda\Phi+e$ and Equation~\ref{eq:chunk-training-reward} into $\delta_\Phi$. The extra terms relative to $\delta$ are
\begin{equation*}
\begin{aligned}
    &\lambda\bigl[d\Phi(x')-\Phi(x)\bigr]\\
    &\quad+d\bigl[-\lambda\Phi(x')+e(x')\bigr]
          +\lambda\Phi(x)-e(x)\\
    &=d\,e(x')-e(x).
\end{aligned}
\end{equation*}
The potential terms cancel. The identity also holds at termination, where $d=0$ and the difference is $-e(x)$.

Exact compensation gives identical TD errors on the common transition. Actual training runs need not produce compensated estimates or visit the same inputs. Thus, neither return invariance nor a difference in immediate shaping rewards determines a finite-budget learning advantage. The learning comparisons in the paper measure that advantage empirically.

\subsection{Offline Metrics}\label{nav:4}
\label{app:metric-details}

Within each successful trajectory, VOC and Pearson relate the predicted scores to recorded query times or source-frame indices, retaining their spacing (Section~\ref{sec:offline-protocol}). Time serves as a proxy for progress. We average within tasks and weight tasks equally.

Trajectory-quality evaluation uses endpoint scores and recorded success--failure labels. If $C$, $D$, and $T$ count correctly ordered, incorrectly ordered, and tied success--failure pairs, the evaluated statistic is
\begin{equation}
\tau_a=\frac{C-D}{C+D+T}=2\,\mathrm{AUROC}-1,
\label{eq:quality-tau-auc}
\end{equation}
where $\mathrm{AUROC}=(C+T/2)/(C+D+T)$. Following RoboMeter~\cite{robometer2026}, only cross-outcome pairs enter the denominator, so both outcomes must be present. We omit undefined temporal correlations from task averages. Appendix E describes the public evaluator's handling of undefined Pearson values.

\subsection{Learning Evaluation and Statistical Units}\label{nav:5}
\label{app:learning-details}

In LIBERO, a residual SAC policy on a frozen $\pi_{0.5}$ base policy trains for 300K environment steps. We evaluate each of 31 policy snapshots independently over 50 episodes at steps $0,10{,}000,\ldots,300{,}000$. Evaluation episodes are outside the training budget. NAUC integrates checkpoint success by the trapezoidal rule (Equation~\ref{eq:nauc}). Final success uses the 300K snapshot. We report both as percentages and their differences in percentage points.

Learning runs alongside data collection after a 5,000-step warm-up. At a common interaction budget, asynchronous runs can complete different numbers of learner updates. Appendices B and C give the initialization and evaluation conventions for each experiment.

We average seeds within tasks and weight tasks equally. For paired contrasts, we subtract outcomes within task and seed. Fixed-task bootstrap intervals resample seeds independently within each task, sharing draws across conditions and holding offline choices fixed. These descriptive intervals quantify seed variation without multiplicity adjustment. We report task-resampling sensitivity separately. Appendix C specifies the permutation tests for the geometric intervention.

\subsection{Training Curves and Evaluation Curves}\label{nav:6}

The main LIBERO curves group completed training episodes by end step into non-overlapping 10K-step windows and average success first within seed. NAUC and final success use independent checkpoint evaluations. Figure captions identify the data source and uncertainty measure. Curves use the observed points without smoothing or extrapolation.

\section{Learning Utility across Tasks}\label{nav:7}
\label{app:utility-details}

We report task-level results for residual SAC on LIBERO, PPO on RoboTwin, and DSRL on three real-robot manipulation tasks (Sections~\ref{sec:utility-overview} and~\ref{sec:real-world-utility}).

\subsection{LIBERO}\label{nav:8}
\label{app:voc450-details}

\subsubsection{Representative Task Mapping}

Table~\ref{tab:voc450-task-mapping} gives the suite, zero-based index, and instruction for each example in Figure~\ref{fig:voc450-representative}. We selected these ten tasks after inspecting all 30 mean curves to illustrate gains, losses, and differences in learning timing. All aggregate comparisons include all 30 tasks.

\begin{table*}[!tbp]
\centering
\small
\caption{LIBERO task identities and prompts for Figure~\ref{fig:voc450-representative}. Original indices are zero-based.}
\label{tab:voc450-task-mapping}
\setlength{\tabcolsep}{4pt}
\renewcommand{\arraystretch}{1.15}
\begin{tabular}{lccp{112mm}}
\toprule
Display label & Suite & Index & Task instruction (prompt)\\
\midrule
Task 1 & Object & 1 & \raggedright pick up the cream cheese and place it in the basket\tabularnewline
Task 2 & Object & 5 & \raggedright pick up the tomato sauce and place it in the basket\tabularnewline
Task 3 & Goal & 7 & \raggedright turn on the stove\tabularnewline
Task 4 & Object & 8 & \raggedright pick up the chocolate pudding and place it in the basket\tabularnewline
Task 5 & Spatial & 6 & \raggedright pick up the black bowl next to the cookie box and place it on the plate\tabularnewline
Task 6 & Spatial & 5 & \raggedright pick up the black bowl on the ramekin and place it on the plate\tabularnewline
Task 7 & Spatial & 8 & \raggedright pick up the black bowl next to the plate and place it on the plate\tabularnewline
Task 8 & Object & 9 & \raggedright pick up the orange juice and place it in the basket\tabularnewline
Task 9 & Goal & 0 & \raggedright open the middle drawer of the cabinet\tabularnewline
Task 10 & Goal & 9 & \raggedright put the wine bottle on the rack\tabularnewline
\bottomrule
\end{tabular}
\end{table*}

\subsubsection{Offline Scoring Data}

All three models score the same 20 successful demonstrations per task (600 total), selected by deterministic hash ordering after excluding local episode 0. We reuse the archived RoboMeter and Robo-Dopamine predictions and score RynnValue on the same source-frame timeline. Mean VOC is 0.9249, 0.9885, and 0.8081, respectively (Table~\ref{tab:voc450-summary}). Appendix C uses a separate rollout pool.

\subsubsection{Benchmark and Reporting Protocol}

The benchmark crosses 30 tasks (ten each from Spatial, Object, and Goal), four reward conditions, and seeds 7, 8, 9, 17, and 27. RynnValue adds 150 runs to the original 450, including the 50 Object runs reused in Appendix D. RynnValue uses its negative remaining-time potential at weight 0.1. RoboMeter and Robo-Dopamine use clipped progress at weight 1 (Appendix A).

At step zero, we set residual actions to zero to evaluate the base policy. All later snapshots use the learned residual policy. NAUC includes this base-policy starting point.

Spatial uses environment discount 0.99 and residual action scale 0.5. Object and Goal use 0.998 and 0.2. The respective horizons for Spatial, Object, and Goal are 220, 280, and 300 steps, with five-step action chunks. At 300K steps, the average learner-update counts are approximately 91,799 (Sparse), 86,703 (RoboMeter), 164,329 (Robo-Dopamine), and 91,666 (RynnValue).

Figure~\ref{fig:voc450-representative} shows training success with pointwise intervals from 20,000 paired seed resamples per task. The suite figures below show the independent evaluations used for NAUC.

\subsubsection{Aggregate Contrasts and Task Sensitivity}

Table~\ref{tab:voc450-uncertainty} compares fixed-task seed uncertainty with sensitivity to task composition. The latter resamples 30 task blocks, retaining each task's five-seed mean. Both use 50,000 paired percentile bootstrap draws (random seed 20261106).

For RoboMeter and Robo-Dopamine versus Sparse, all four task-resampling intervals include zero. With tasks fixed, only RoboMeter's NAUC interval excludes zero, on the negative side. Resampling ten tasks per suite or resampling both tasks and paired seeds gives intervals spanning zero for all four contrasts.

RynnValue exceeds Sparse by 4.99 points in NAUC and 16.65 in final success. Both fixed-task intervals ($[2.82,7.19]$, $[12.56,20.76]$) and task-resampling intervals ($[0.57,9.49]$, $[8.75,25.27]$) favor RynnValue on these tasks.

\begin{table*}[!tbp]
\centering
\caption{\textbf{Aggregate visual-reward contrasts on LIBERO.} Differences from Sparse in percentage points, averaged equally over all 30 tasks. The 95\% percentile intervals use 50,000 draws: fixed-task intervals resample paired seeds within tasks; task-resampling intervals retain each task\textquotesingle s five-seed mean and assess sensitivity to task composition. Intervals are descriptive and unadjusted.}
\label{tab:voc450-uncertainty}
\begingroup\fontsize{9}{11}\selectfont
\setlength{\tabcolsep}{6pt}\renewcommand{\arraystretch}{1.15}
\begin{tabular}{llccc}
\toprule
Model vs.\ Sparse & Outcome & Mean $\Delta$ (pp) & Fixed tasks, paired seeds & Task resampling \\
\midrule
RoboMeter & NAUC & $-3.67$ & $[-6.37, -1.00]$ & $[-8.50, +0.82]$ \\
RoboMeter & Final success & $+3.20$ & $[-1.95, +8.28]$ & $[-4.75, +11.24]$ \\
\addlinespace[3pt]
Robo-Dopamine & NAUC & $-1.62$ & $[-4.31, +1.13]$ & $[-8.83, +5.10]$ \\
Robo-Dopamine & Final success & $+2.61$ & $[-2.47, +7.81]$ & $[-9.72, +15.01]$ \\
\addlinespace[3pt]
RynnValue & NAUC & $+4.99$ & $[+2.82, +7.19]$ & $[+0.57, +9.49]$ \\
RynnValue & Final success & $+16.65$ & $[+12.56, +20.76]$ & $[+8.75, +25.27]$ \\
\bottomrule
\end{tabular}
\endgroup
\end{table*}

\subsubsection{Complete Task-Level Results}

Counting the signs of unrounded task-mean NAUC differences from Sparse, RoboMeter improves on 11 tasks and declines on 19, Robo-Dopamine on 16 and 14, and RynnValue on 23 and seven, with no ties. Among tasks with VOC $\geq0.98$, RoboMeter improves on two of four and Robo-Dopamine on 15 of 26. RynnValue reaches this threshold on no task. These counts describe direction regardless of effect size.

Tables~\ref{tab:voc450-suite-summary} and~\ref{tab:voc450-all-tasks} give suite and task results, including low-success tasks. Task entries report mean and sample standard deviation across seeds. Bold values in Tables~\ref{tab:voc450-summary} and~\ref{tab:voc450-suite-summary} mark the largest observed means.

\begin{table*}[!tbp]
\centering
\caption{\textbf{Suite-level learning results on LIBERO.} Mean NAUC and final success (\%) over five training seeds, with equal task weights. RM, RD, and RV denote RoboMeter, Robo-Dopamine, and RynnValue. Bold identifies the largest mean, not significance. Aggregate contrasts appear in Table~\ref{tab:voc450-uncertainty}.}
\label{tab:voc450-suite-summary}
\begingroup\fontsize{9}{11}\selectfont
\setlength{\tabcolsep}{4pt}\renewcommand{\arraystretch}{1.15}
\begin{tabular}{lrrrrrrrr}
\toprule
 & \multicolumn{4}{c}{NAUC $\uparrow$} & \multicolumn{4}{c}{Final success $\uparrow$} \\
\cmidrule(lr){2-5}\cmidrule(lr){6-9}
Suite & Sparse & RM & RD & RV & Sparse & RM & RD & RV \\
\midrule
Spatial & 33.39 & 25.31 & 31.11 & \textbf{34.59} & 48.76 & 50.64 & 54.16 & \textbf{69.64} \\
Object & 34.40 & 35.73 & 41.00 & \textbf{45.94} & 61.48 & 69.68 & 75.20 & \textbf{82.64} \\
Goal & 51.26 & 46.99 & 42.07 & \textbf{53.49} & 71.64 & 71.16 & 60.36 & \textbf{79.56} \\
\midrule
\textbf{Average} & 39.68 & 36.01 & 38.06 & \textbf{44.67} & 60.63 & 63.83 & 63.24 & \textbf{77.28} \\
\bottomrule
\end{tabular}
\endgroup
\end{table*}

\begin{table*}[!tbp]
\centering
\caption{\textbf{Complete 30-task results for all four reward conditions.} NAUC and final success (\%) are mean $\pm$ sample standard deviation over five training seeds. RM, RD, and RV denote RoboMeter, Robo-Dopamine, and RynnValue. All 600 runs are included.}
\label{tab:voc450-all-tasks}
\begingroup\fontsize{9}{11}\selectfont
\setlength{\tabcolsep}{2pt}\renewcommand{\arraystretch}{1.15}
\begin{tabular}{lrrrrrrrr}
\toprule
 & \multicolumn{4}{c}{NAUC $\uparrow$} & \multicolumn{4}{c}{Final success $\uparrow$} \\
\cmidrule(lr){2-5}\cmidrule(lr){6-9}
Task & Sparse & RM & RD & RV & Sparse & RM & RD & RV \\
\midrule
Spatial 0 & $57.52 \pm 6.48$ & $33.36 \pm 27.94$ & $56.78 \pm 7.40$ & $62.07 \pm 6.78$ & $92.80 \pm 5.76$ & $56.80 \pm 47.59$ & $95.20 \pm 5.40$ & $96.80 \pm 3.03$ \\
Spatial 1 & $1.08 \pm 0.39$ & $15.37 \pm 21.58$ & $2.75 \pm 1.81$ & $10.11 \pm 5.16$ & $0.00 \pm 0.00$ & $26.80 \pm 40.83$ & $7.20 \pm 5.93$ & $37.20 \pm 26.02$ \\
Spatial 2 & $49.77 \pm 11.22$ & $16.67 \pm 22.45$ & $8.32 \pm 10.97$ & $39.49 \pm 15.51$ & $90.00 \pm 4.47$ & $38.40 \pm 45.11$ & $27.20 \pm 43.58$ & $90.00 \pm 8.00$ \\
Spatial 3 & $55.02 \pm 29.13$ & $24.70 \pm 21.00$ & $8.88 \pm 14.60$ & $23.86 \pm 15.02$ & $76.80 \pm 43.10$ & $57.60 \pm 44.44$ & $15.60 \pm 32.69$ & $60.40 \pm 39.02$ \\
Spatial 4 & $1.83 \pm 0.70$ & $6.06 \pm 9.03$ & $17.37 \pm 16.66$ & $7.93 \pm 6.12$ & $0.00 \pm 0.00$ & $15.60 \pm 33.78$ & $54.80 \pm 49.12$ & $36.40 \pm 37.51$ \\
Spatial 5 & $10.37 \pm 14.09$ & $18.64 \pm 6.73$ & $21.72 \pm 23.85$ & $28.22 \pm 15.40$ & $21.60 \pm 36.75$ & $64.80 \pm 16.89$ & $44.80 \pm 40.90$ & $60.80 \pm 31.26$ \\
Spatial 6 & $59.87 \pm 21.35$ & $65.30 \pm 5.49$ & $75.88 \pm 2.50$ & $67.89 \pm 6.13$ & $89.60 \pm 10.14$ & $95.20 \pm 3.63$ & $94.80 \pm 4.60$ & $89.60 \pm 6.07$ \\
Spatial 7 & $3.47 \pm 0.67$ & $4.91 \pm 3.67$ & $12.27 \pm 19.47$ & $12.21 \pm 8.89$ & $0.00 \pm 0.00$ & $9.20 \pm 14.81$ & $27.20 \pm 40.49$ & $46.80 \pm 32.30$ \\
Spatial 8 & $80.21 \pm 7.14$ & $53.88 \pm 12.04$ & $75.84 \pm 4.78$ & $71.64 \pm 3.39$ & $98.40 \pm 1.67$ & $92.00 \pm 7.07$ & $98.80 \pm 1.10$ & $96.80 \pm 1.10$ \\
Spatial 9 & $14.79 \pm 27.60$ & $14.23 \pm 12.02$ & $31.30 \pm 16.64$ & $22.47 \pm 9.48$ & $18.40 \pm 41.14$ & $50.00 \pm 38.99$ & $76.00 \pm 35.41$ & $81.60 \pm 15.19$ \\
\midrule
Object 0 & $55.83 \pm 3.96$ & $52.89 \pm 4.73$ & $54.07 \pm 13.72$ & $57.05 \pm 4.95$ & $92.40 \pm 9.53$ & $77.20 \pm 8.32$ & $94.40 \pm 4.10$ & $96.40 \pm 3.85$ \\
Object 1 & $11.39 \pm 24.19$ & $24.61 \pm 15.71$ & $42.30 \pm 13.08$ & $49.29 \pm 8.85$ & $19.60 \pm 43.83$ & $70.40 \pm 31.67$ & $90.40 \pm 10.90$ & $95.20 \pm 4.15$ \\
Object 2 & $20.79 \pm 27.92$ & $17.33 \pm 16.33$ & $34.82 \pm 14.41$ & $40.37 \pm 20.65$ & $29.60 \pm 43.99$ & $67.20 \pm 40.76$ & $94.00 \pm 7.35$ & $82.80 \pm 21.29$ \\
Object 3 & $29.59 \pm 17.04$ & $26.39 \pm 14.16$ & $45.53 \pm 10.08$ & $38.65 \pm 17.25$ & $68.00 \pm 33.88$ & $64.40 \pm 37.61$ & $83.60 \pm 10.14$ & $85.20 \pm 21.10$ \\
Object 4 & $0.08 \pm 0.11$ & $0.04 \pm 0.04$ & $0.14 \pm 0.15$ & $0.29 \pm 0.04$ & $0.00 \pm 0.00$ & $0.00 \pm 0.00$ & $0.40 \pm 0.89$ & $0.80 \pm 1.10$ \\
Object 5 & $35.41 \pm 20.53$ & $39.34 \pm 9.79$ & $55.57 \pm 8.88$ & $55.60 \pm 6.62$ & $76.40 \pm 42.27$ & $89.60 \pm 5.90$ & $95.60 \pm 3.58$ & $96.00 \pm 2.83$ \\
Object 6 & $19.10 \pm 16.35$ & $32.65 \pm 24.32$ & $22.21 \pm 26.46$ & $37.44 \pm 17.68$ & $49.60 \pm 44.98$ & $58.80 \pm 38.56$ & $40.40 \pm 48.15$ & $83.60 \pm 11.26$ \\
Object 7 & $61.36 \pm 5.12$ & $65.85 \pm 3.56$ & $67.03 \pm 2.87$ & $66.35 \pm 4.56$ & $98.80 \pm 1.79$ & $89.60 \pm 10.90$ & $93.60 \pm 5.18$ & $95.20 \pm 4.15$ \\
Object 8 & $48.37 \pm 7.12$ & $33.65 \pm 5.30$ & $22.41 \pm 19.49$ & $49.16 \pm 8.00$ & $85.60 \pm 7.67$ & $82.80 \pm 8.67$ & $64.80 \pm 41.05$ & $97.20 \pm 1.79$ \\
Object 9 & $62.06 \pm 3.28$ & $64.52 \pm 4.70$ & $65.88 \pm 12.15$ & $65.20 \pm 4.23$ & $94.80 \pm 5.22$ & $96.80 \pm 2.28$ & $94.80 \pm 3.63$ & $94.00 \pm 6.93$ \\
\midrule
Goal 0 & $57.19 \pm 5.53$ & $44.37 \pm 11.82$ & $33.03 \pm 16.65$ & $59.97 \pm 3.85$ & $96.40 \pm 2.97$ & $77.20 \pm 18.42$ & $55.20 \pm 28.93$ & $94.80 \pm 3.90$ \\
Goal 1 & $69.36 \pm 2.17$ & $63.38 \pm 2.82$ & $66.99 \pm 5.97$ & $69.26 \pm 1.57$ & $91.60 \pm 8.29$ & $88.80 \pm 5.76$ & $93.60 \pm 3.29$ & $95.20 \pm 4.60$ \\
Goal 2 & $67.39 \pm 5.14$ & $43.07 \pm 15.62$ & $37.47 \pm 35.35$ & $68.17 \pm 7.44$ & $90.80 \pm 9.01$ & $70.00 \pm 14.28$ & $42.40 \pm 47.55$ & $98.00 \pm 2.00$ \\
Goal 3 & $0.07 \pm 0.07$ & $0.04 \pm 0.06$ & $0.03 \pm 0.04$ & $0.09 \pm 0.10$ & $0.00 \pm 0.00$ & $0.00 \pm 0.00$ & $0.00 \pm 0.00$ & $0.00 \pm 0.00$ \\
Goal 4 & $74.69 \pm 3.16$ & $73.72 \pm 3.12$ & $82.68 \pm 4.44$ & $79.38 \pm 3.41$ & $92.40 \pm 9.10$ & $94.80 \pm 3.35$ & $96.40 \pm 1.67$ & $97.60 \pm 1.67$ \\
Goal 5 & $65.15 \pm 1.43$ & $58.85 \pm 15.22$ & $59.51 \pm 7.78$ & $54.64 \pm 15.79$ & $96.40 \pm 3.29$ & $96.80 \pm 2.28$ & $92.00 \pm 6.78$ & $94.00 \pm 5.48$ \\
Goal 6 & $26.03 \pm 18.58$ & $25.87 \pm 6.31$ & $23.93 \pm 12.20$ & $23.39 \pm 12.05$ & $52.00 \pm 33.08$ & $63.20 \pm 9.23$ & $58.00 \pm 22.58$ & $65.20 \pm 32.73$ \\
Goal 7 & $76.36 \pm 6.31$ & $72.35 \pm 5.85$ & $29.90 \pm 19.21$ & $76.64 \pm 3.01$ & $95.60 \pm 4.98$ & $84.80 \pm 7.01$ & $29.20 \pm 23.77$ & $98.80 \pm 2.68$ \\
Goal 8 & $72.44 \pm 1.91$ & $65.87 \pm 4.43$ & $65.59 \pm 3.50$ & $71.93 \pm 2.86$ & $96.40 \pm 3.29$ & $94.80 \pm 6.10$ & $92.00 \pm 3.16$ & $96.00 \pm 4.00$ \\
Goal 9 & $3.92 \pm 1.97$ & $22.36 \pm 18.91$ & $21.55 \pm 13.67$ & $31.43 \pm 10.40$ & $4.80 \pm 6.10$ & $41.20 \pm 36.89$ & $44.80 \pm 25.98$ & $56.00 \pm 20.05$ \\
\bottomrule
\end{tabular}
\endgroup
\end{table*}

\subsubsection{Complete Learning Curves}

The three suite figures cover all tasks and reward conditions. Pointwise intervals use 20,000 paired seed resamples within task (random seed 20261104).

\begin{figure*}[!tbp]
    \centering
    \includegraphics[width=\textwidth]{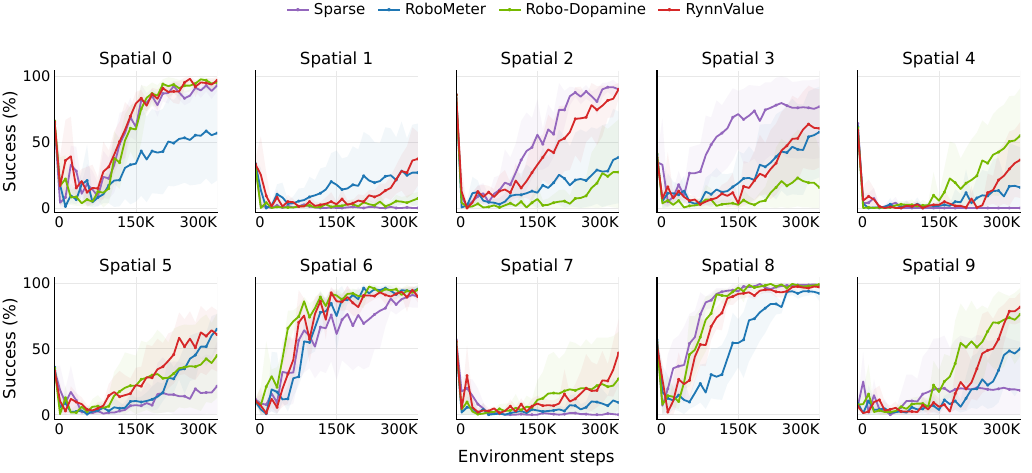}
    \caption{\textbf{Complete LIBERO-Spatial learning curves.} Success rates over five training seeds, with pointwise 95\% bootstrap intervals. All ten tasks and all 31 evaluation checkpoints are retained.}
    \label{fig:voc450-complete-spatial}
\end{figure*}

\begin{figure*}[!tbp]
    \centering
    \includegraphics[width=\textwidth]{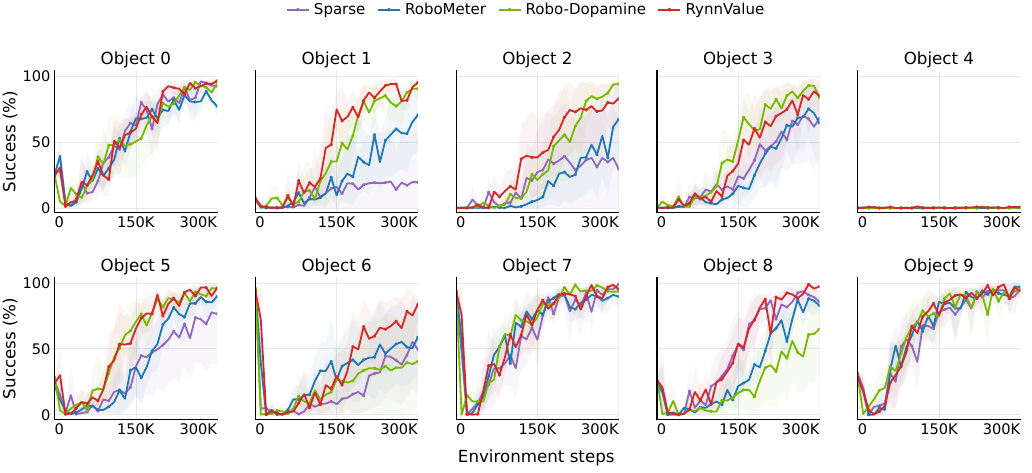}
    \caption{\textbf{Complete LIBERO-Object learning curves.} Success rates over five training seeds, with pointwise 95\% bootstrap intervals. All ten tasks and all 31 evaluation checkpoints are retained.}
    \label{fig:voc450-complete-object}
\end{figure*}

\begin{figure*}[!tbp]
    \centering
    \includegraphics[width=\textwidth]{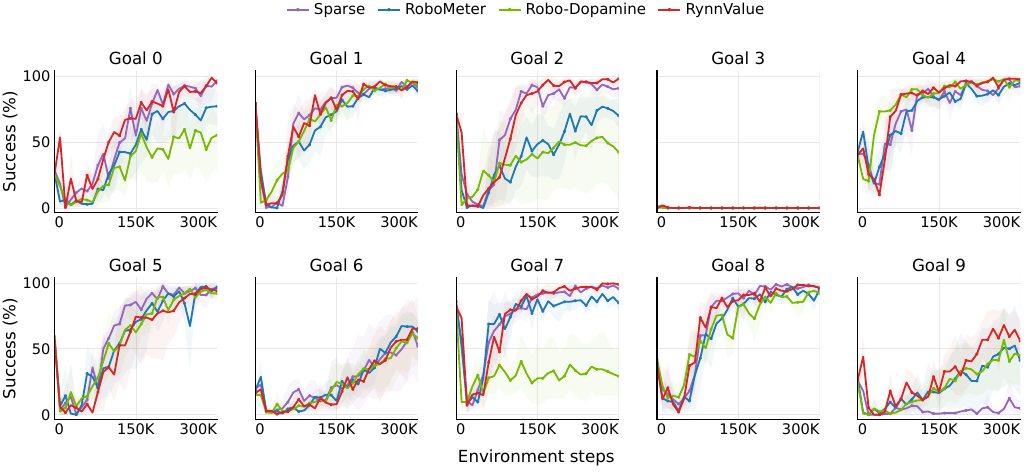}
    \caption{\textbf{Complete LIBERO-Goal learning curves.} Success rates over five training seeds, with pointwise 95\% bootstrap intervals. All ten tasks and all 31 evaluation checkpoints are retained.}
    \label{fig:voc450-complete-goal}
\end{figure*}

\subsection{RoboTwin}\label{nav:9}
\label{app:robotwin-details}

\subsubsection{Policy Learning and Reward Conditions}

Starting from supervised fine-tuning on each target task, we train OpenVLA-OFT policies with RLinf~\cite{zang2025rlinf} on RoboTwin ALOHA. The policy takes one RGB view and proprioception and predicts 25 steps of 14-dimensional actions. PPO uses LoRA rank 32, batch size 128, one update epoch per iteration, and sampling temperature 1.6. Policy and value learning rates are $2.5\times10^{-5}$ and $3.75\times10^{-4}$. The per-chunk discount is 0.99, with GAE parameter 0.95 and normalized advantages. Ratio clipping uses $[0.8,1.28]$, dual clipping 3.0, and value clipping 0.2. KL and entropy coefficients are zero.

Sparse uses environment rewards. For Forward scoring with Robo-Dopamine~\cite{robodopamine2025}, we adapt the released 4B checkpoint using one demonstration per task and freeze it during PPO. Table~\ref{tab:robotwin-tasks} gives the adaptation settings. We evaluate the potential at reset, clip Forward scores to $[0,1]$, and weight environment and shaping rewards equally at 1.0.

\paragraph{From chunk rewards to PPO targets.}
Both rewards and values use action chunks as the learning time unit~\cite{li2025chunking}. Let $j$ index chunks, $\Phi_j$ denote the boundary potential, and $b_j$ equal zero at task termination or the time limit and one otherwise. The chunk reward array has 25 slots. Shaping is added to its last slot, after which all slots are summed without an inner discount. Writing $R_{\mathrm{env},j}=\sum_i r_{\mathrm{env},j,i}$, the reward passed to GAE is
\[
    \widetilde R_j=R_{\mathrm{env},j}
       +\lambda\bigl(\gamma_c b_j\Phi_{j+1}-\Phi_j\bigr),
    \qquad \lambda=1.
\]
Thus, last-slot storage introduces no additional discount. The factor $\gamma_c$ is applied once per chunk, regardless of the number of executed physical actions. With chunk-level value estimates $V_j$, the TD residual, unnormalized advantage, and value target are
\[
\begin{aligned}
    \delta_j&=\widetilde R_j+\gamma_c b_j V_{j+1}-V_j,\\
    A_j&=\delta_j+\gamma_c(0.95)b_j A_{j+1},\\
    \widehat V_j&=A_j+V_j.
\end{aligned}
\]
PPO normalizes the advantages after this recursion. If success shortens physical execution within a chunk, that terminal chunk still forms one learning transition. Its next potential and value continuation are zero, as at time-limit truncation. Subsequent inactive padding contributes no shaping and is excluded by the loss mask.

For a complete episode of $N$ chunks with $b_{N-1}=0$, the same chunk discount gives
\[
    \sum_{j=0}^{N-1}\gamma_c^j\lambda
    \bigl(\gamma_c b_j\Phi_{j+1}-\Phi_j\bigr)
    =-\lambda\Phi_0.
\]
This is the return-invariance identity of Section~\ref{app:reward-details} under RoboTwin's chunk-time convention. It concerns complete discounted returns, not equality of GAE targets, PPO updates, or finite-budget learning utility.

The main comparison pairs Sparse and Forward under the same random conditions for three runs on each of ten tasks (60 runs). Each run comprises 500 PPO iterations of four rollouts in 32 environments, or 64,000 episodes. Episodes end on success or at the task horizon of 225--750 steps (Table~\ref{tab:robotwin-tasks}).

In the original 20-run batch (actor seed 1234, environment seed 0), runs spanned approximately 11.6M--45.8M training steps and 40--101 hours each on eight H200s (mean 55 hours, about 1,100 node-hours total, including evaluation and checkpointing).

Every five PPO iterations, greedy evaluation uses 128 episodes with fixed reset-state IDs and the training horizon. Evaluation continues after first success and counts episodes that succeed at least once. The historical SFT evaluations use longer horizons. Endpoint intervals use 20,000 paired bootstrap draws over the three run labels within each fixed task (random seed 20261117), weighting the ten tasks equally.

\subsubsection{Task-Level Results and Learning Curves}

All three Sparse--Forward pairs per task reach iteration 500. Mean final success is 40.44\% for Sparse and 40.42\% for Forward. The paired difference is $-0.03$ percentage points [$-0.83$, 0.76], leaving the direction uncertain.

Tables~\ref{tab:robotwin-tasks} and~\ref{tab:robotwin-run-results} give task horizons, per-run counts, and uncertainty. Figure~\ref{fig:robotwin-task-curves} shows all ten tasks with shading of one sample standard deviation across runs. On Stack blocks two, Forward leads by 15.36 points at iteration 100 and trails by 2.86 at iteration 500. Table~\ref{tab:robotwin-stages} gives selected checkpoints for grab\_roller.

\begin{table*}[!tbp]
\centering
\caption{RoboTwin task horizons and success rates (\%). PPO results average three paired runs per task and condition. Historical SFT evaluations use longer horizons and are not matched iteration-zero baselines. Horizons are in environment steps. Change is Robo-Dopamine minus Sparse at iteration 500, in percentage points. Task IDs follow Figure~\ref{fig:robotwin-task-curves}.}
\label{tab:robotwin-tasks}
\small\setlength{\tabcolsep}{5pt}
\begin{tabular}{clrrrrrr}\toprule
 & & \multicolumn{2}{c}{Historical SFT reference} & \multicolumn{4}{c}{PPO iteration 500}\\
\cmidrule(lr){3-4}\cmidrule(lr){5-8}
ID & Task & Horizon & Success & Horizon & Sparse & Robo-Dopamine & Change\\\midrule
1 & stack\_blocks\_two & 800 & 25.00 & 500 & 79.95 & 77.08 & -2.86\\
2 & place\_a2b\_right & 400 & 16.41 & 275 & 41.67 & 47.14 & +5.47\\
3 & blocks\_ranking\_size & 1200 & 13.28 & 750 & 32.81 & 35.94 & +3.12\\
4 & grab\_roller & 400 & 20.31 & 225 & 41.93 & 41.15 & -0.78\\
5 & place\_phone\_stand & 400 & 41.41 & 250 & 64.32 & 61.98 & -2.34\\
6 & lift\_pot & -- & -- & 225 & 19.79 & 20.31 & +0.52\\
7 & move\_pillbottle\_pad & 400 & 3.91 & 275 & 13.80 & 15.62 & +1.82\\
8 & pick\_diverse\_bottles & 400 & 25.78 & 250 & 36.46 & 39.84 & +3.39\\
9 & place\_a2b\_left & 400 & 29.69 & 275 & 48.96 & 41.41 & -7.55\\
10 & place\_mouse\_pad & 400 & 14.84 & 275 & 24.74 & 23.70 & -1.04\\
\midrule
\multicolumn{2}{l}{Ten-task average} & -- & -- & -- & 40.44 & 40.42 & -0.03\\
\bottomrule\end{tabular}
\par\smallskip
\begin{minipage}{\textwidth}\footnotesize
The historical SFT evaluation record for Task~6 was not available for verification; its PPO results remain included. All PPO conditions use the same horizon within a task. Changes and averages are computed before rounding.
\par\smallskip
\textit{One-shot adaptation (all tasks):} 1,000 training samples constructed from one target-task demonstration; two epochs (64 optimizer steps); global batch size 32; learning rate $10^{-5}$; vision learning rate $5\times10^{-7}$; seed 20260819. These settings apply to the reward model before PPO training.
\end{minipage}
\end{table*}

\begin{table*}[!tbp]
\centering
\caption{\textbf{RoboTwin results across paired training runs.} Runs 1--3 list successful evaluation episodes out of 128 at iteration 500. Success rates are mean $\pm$ sample standard deviation across runs. $\Delta$ is Forward minus Sparse in percentage points, with a paired 95\% bootstrap interval. The last row averages the ten task means and reports the interval for their mean difference. Run labels identify paired repetitions.}
\label{tab:robotwin-run-results}
\begingroup\fontsize{8}{10}\selectfont
\setlength{\tabcolsep}{3.2pt}\renewcommand{\arraystretch}{1.15}
\begin{tabular}{crrrrrrccc}
\toprule
& \multicolumn{3}{c}{Sparse runs} & \multicolumn{3}{c}{Forward runs} & \multicolumn{2}{c}{Success (\%)} & $\Delta$ [95\% CI] \\
\cmidrule(lr){2-4}\cmidrule(lr){5-7}\cmidrule(lr){8-9}
Task & 1 & 2 & 3 & 1 & 2 & 3 & Sparse & Forward & \\
\midrule
1 & 102 & 99 & 106 & 99 & 101 & 96 & $79.95 \pm 2.74$ & $77.08 \pm 1.97$ & $-2.86$ [-7.81, +1.56] \\
2 & 51 & 57 & 52 & 58 & 61 & 62 & $41.67 \pm 2.51$ & $47.14 \pm 1.63$ & $+5.47$ [+3.12, +7.81] \\
3 & 42 & 44 & 40 & 46 & 46 & 46 & $32.81 \pm 1.56$ & $35.94 \pm 0.00$ & $+3.12$ [+1.56, +4.69] \\
4 & 55 & 50 & 56 & 51 & 55 & 52 & $41.93 \pm 2.51$ & $41.15 \pm 1.63$ & $-0.78$ [-3.12, +3.91] \\
5 & 83 & 85 & 79 & 77 & 84 & 77 & $64.32 \pm 2.39$ & $61.98 \pm 3.16$ & $-2.34$ [-4.69, -0.78] \\
6 & 26 & 27 & 23 & 27 & 26 & 25 & $19.79 \pm 1.63$ & $20.31 \pm 0.78$ & $+0.52$ [-0.78, +1.56] \\
7 & 16 & 19 & 18 & 20 & 18 & 22 & $13.80 \pm 1.19$ & $15.62 \pm 1.56$ & $+1.82$ [-0.78, +3.12] \\
8 & 46 & 44 & 50 & 51 & 49 & 53 & $36.46 \pm 2.39$ & $39.84 \pm 1.56$ & $+3.39$ [+2.34, +3.91] \\
9 & 60 & 60 & 68 & 54 & 53 & 52 & $48.96 \pm 3.61$ & $41.41 \pm 0.78$ & $-7.55$ [-12.50, -4.69] \\
10 & 28 & 35 & 32 & 28 & 33 & 30 & $24.74 \pm 2.74$ & $23.70 \pm 1.97$ & $-1.04$ [-1.56, +0.00] \\
\midrule
\multicolumn{7}{l}{Ten-task average} & 40.44 & 40.42 & $-0.03$ [-0.83, +0.76] \\
\bottomrule
\end{tabular}
\endgroup
\end{table*}

\begin{figure*}[!tbp]
    \centering
    \includegraphics[width=\textwidth]{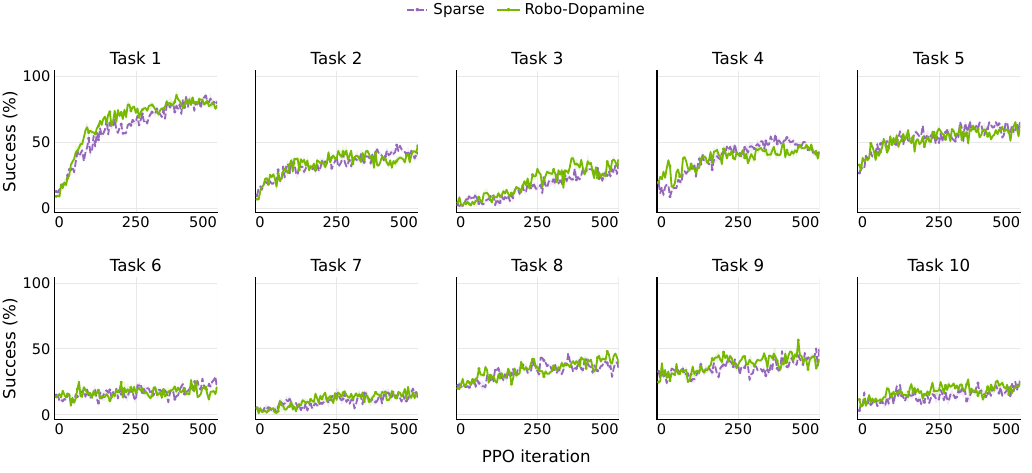}
    \caption{\textbf{Evaluation success on ten RoboTwin tasks.} Task IDs follow Table~\ref{tab:robotwin-tasks}. Curves show the mean over three paired training runs per task and condition, with shading of one sample standard deviation. All 100 checkpoints from PPO iteration 5 through 500 are retained. Each checkpoint is evaluated over 128 episodes per run.}
    \label{fig:robotwin-task-curves}
\end{figure*}

\subsubsection{Forward and Fusion Scoring}

Forward and Fusion use the same adapted Robo-Dopamine model for each task. Fusion combines the Forward estimate with progress reconstructed from incremental predictions and the backward estimate, takes their equal-weight mean, and clips the result to $[0,1]$. This changes how predictions are combined. It is distinct from the scalar transformations used in Section~\ref{sec:ranking-utility}.

Figure~\ref{fig:robotwin-fusion-curves} compares Fusion with Sparse and Forward from the original single-run batch. Fusion ends at iterations 495, 390, and 265 on Tasks~1, 3, and~9. On the seven tasks with all three endpoints, mean success is 34.82\% for both Forward and Fusion and 34.04\% for Sparse. Fusion exceeds Forward on five tasks and trails on two (Table~\ref{tab:robotwin-fusion}).

\begin{table*}[!tbp]
    \begin{minipage}[t]{0.47\textwidth}
        \centering
\caption{Mean evaluation success on grab\_roller (\%) over three training runs at selected PPO iterations. Figure~\ref{fig:robotwin-task-curves} retains all 100 evaluation points from iteration 5 to 500.}
\label{tab:robotwin-stages}
\small
\begin{tabular}{ccc}\toprule
Iteration & Sparse & Robo-Dopamine\\\midrule
100 & 29.95 & 28.39\\
200 & 41.41 & 33.33\\
300 & 45.05 & 36.98\\
400 & 53.39 & 43.75\\
500 & 41.93 & 41.15\\
\bottomrule\end{tabular}

    \end{minipage}\hfill
    \begin{minipage}[t]{0.49\textwidth}
        \centering
\caption{Robo-Dopamine scoring modes on RoboTwin at PPO iteration 500 (\%). All three conditions use the original single-run batch. The seven tasks have evaluations for Sparse, Forward, and Fusion at this iteration. These results are separate from the three-run main comparison.}
\label{tab:robotwin-fusion}
\small\setlength{\tabcolsep}{3pt}
\begin{tabular}{clccc}\toprule
ID & Task & Sparse & Forward & Fusion\\\midrule
2 & place\_a2b\_right & 39.84 & 45.31 & 46.88\\
4 & grab\_roller & 42.97 & 39.84 & 33.59\\
5 & place\_phone\_stand & 64.84 & 60.16 & 63.28\\
6 & lift\_pot & 20.31 & 21.09 & 23.44\\
7 & move\_pillbottle\_pad & 12.50 & 15.62 & 18.75\\
8 & pick\_diverse\_bottles & 35.94 & 39.84 & 45.31\\
10 & place\_mouse\_pad & 21.88 & 21.88 & 12.50\\
\midrule
\multicolumn{2}{l}{Average} & 34.04 & 34.82 & 34.82\\
\bottomrule\end{tabular}

    \end{minipage}
\end{table*}

\begin{figure*}[!tbp]
    \centering
    \includegraphics[width=\textwidth]{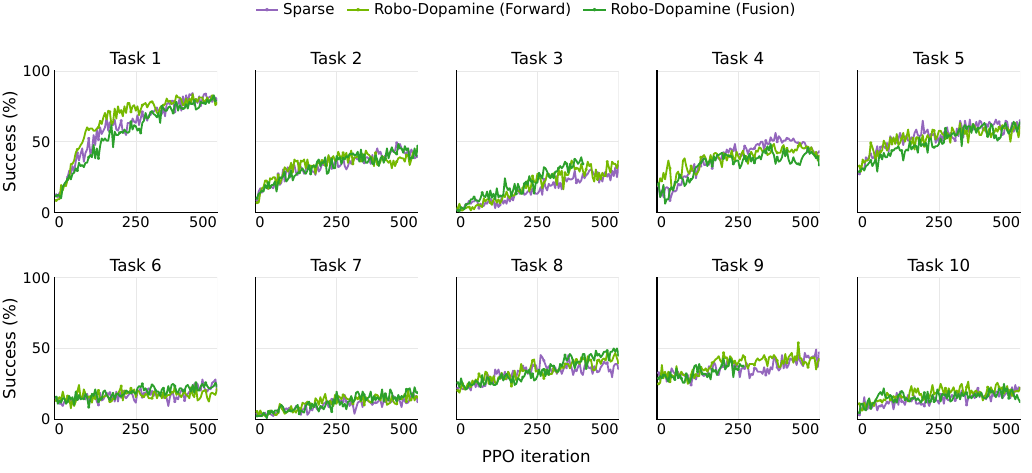}
    \caption{\textbf{Forward and Fusion scoring within the ten RoboTwin tasks.} Task IDs follow Table~\ref{tab:robotwin-tasks}. All three conditions retain the original single-run batch. Both scoring modes use the same adapted Robo-Dopamine model for each task. Curves show the available evaluation points through iteration 500. Fusion stops earlier on Tasks~1, 3, and~9. No smoothing or extrapolation is applied. Each task and condition uses one training seed.}
    \label{fig:robotwin-fusion-curves}
\end{figure*}

\subsection{Real-Robot Results}\label{nav:10}
\label{app:real-world-results}

Table~\ref{tab:real-world-run-results} gives successful episodes out of 40 autonomous evaluations at each one-hour checkpoint. Each task and condition has three independent training runs. We report the mean and sample standard deviation across those runs.

\begin{table}[!tbp]
\centering
\caption{\textbf{Real-robot results across training runs.} Runs 1--3 list successful episodes out of 40. Success (\%) reports the mean $\pm$ sample standard deviation across the three runs.}
\label{tab:real-world-run-results}
\begingroup\fontsize{9}{11}\selectfont
\setlength{\tabcolsep}{2pt}\renewcommand{\arraystretch}{1.18}
\begin{tabular*}{\linewidth}{@{\extracolsep{\fill}}lcccc@{}}
\toprule
Reward & Run 1 & Run 2 & Run 3 & Success \\
\midrule
\multicolumn{5}{@{}l}{\textit{Stack Bowls}} \\
Sparse & 25 & 18 & 22 & 54.2 $\pm$ 8.8 \\
Robo-Dopamine & 34 & 27 & 32 & 77.5 $\pm$ 9.0 \\
RoboMeter & 26 & 25 & 27 & 65.0 $\pm$ 2.5 \\
\midrule
\multicolumn{5}{@{}l}{\textit{Press Buttons}} \\
Sparse & 14 & 19 & 17 & 41.7 $\pm$ 6.3 \\
Robo-Dopamine & 22 & 19 & 22 & 52.5 $\pm$ 4.3 \\
RoboMeter & 21 & 27 & 24 & 60.0 $\pm$ 7.5 \\
\midrule
\multicolumn{5}{@{}l}{\textit{Plate Vegetables}} \\
Sparse & 15 & 22 & 19 & 46.7 $\pm$ 8.8 \\
Robo-Dopamine & 25 & 21 & 26 & 60.0 $\pm$ 6.6 \\
RoboMeter & 26 & 32 & 29 & 72.5 $\pm$ 7.5 \\
\bottomrule
\end{tabular*}
\endgroup
\end{table}

\section{Controlled Reward Transformations}\label{nav:11}
\label{app:ranking-details}

This appendix supports Sections~\ref{sec:ranking-utility} and~\ref{sec:prediction-diagnostics} by separating three questions: which offline scores remain unchanged, which numerical rewards can change, and whether those changes matter for policy learning. The theoretical constructions address the first two questions. The prediction-error corollary then states a limitation conditional on a nonzero gap in expected learning utility. The learning comparisons estimate utility differences under the specified protocols and training budgets.

We report the transformation family, matched comparisons, endpoint evaluation, reference-RMS calibration, and translation controls. Section~\ref{app:lambda-sensitivity} adds a global shaping-weight comparison whose offline scores are also unchanged. The final geometric intervention changes the potential outside a reference region and is analyzed separately because it is not globally rank preserving.

Section~\ref{app:fixed-update-cadence} additionally compares $q$ and $q^4$ with equal learner-update counts at every evaluation snapshot.

\subsection{Ordering Invariance and Reward Differences}\label{nav:12}
\label{app:rank-theory}
\paragraph{Potentials used in the controlled comparisons.}
Let \(q_i=q_m(z_i)\in[0,1]\) be predictions on a fixed set of queries and define
\begin{equation}
    \Phi_p(z_i)=q_i^p,\qquad p\in\{\tfrac12,1,2,4\}.
    \label{eq:controlled-potentials}
\end{equation}
These potentials retain the shaping construction above. The following propositions concern their offline orderings and numerical reward differences, whose learning effects are evaluated empirically.

\paragraph{Proposition 1. Invariance of ordinal evaluation.}
For any strictly increasing function $f$ on the score domain, transforming each $q_i$ to $f(q_i)$ preserves every pairwise ordering and tie. Consequently, any metric depending only on these orderings and fixed evaluation targets is unchanged. This includes VOC computed with average ranks, the evaluated Kendall statistics, and binary success--failure AUC, whenever the corresponding statistic is defined. In particular, the claim holds for $f(q)=q^p$ with any $p>0$ on $[0,1]$.

\noindent\textit{Proof.}
Strict increase gives $q_i<q_j$ if and only if $f(q_i)<f(q_j)$, and equality holds on one side if and only if it holds on the other. Average ranks are therefore identical, which preserves their correlation with fixed target ranks. Concordant and discordant pairs and tie counts are also unchanged, preserving Kendall statistics. AUC averages success--failure comparisons with half credit for ties, so it is unchanged for a fixed pool containing both classes. Undefined rank correlations, such as VOC for constant predictions, remain undefined. The proposition assigns them no numerical value. The power map is strictly increasing on $[0,1]$ for every $p>0$, proving the special case.

The same result holds after multiplication by a fixed positive coefficient within an evaluation group. Task-specific coefficients therefore preserve within-task orderings, without guaranteeing the same ranking across different tasks. The transformation must act on the scalar being ranked. A nonlinear transformation of individual frames need not preserve the ordering of their trajectory averages. Here, trajectory-quality ranking uses endpoint scores. These statements concern exact arithmetic. The cached-output checks below separately verify the implemented powers and ties. Pearson correlation with time depends on numerical values and is not covered by ordinal invariance.

\paragraph{Proposition 2. Ordinal invariance does not fix shaping feedback.}
For the reward interface in Equation~\ref{eq:chunk-training-reward}, define the unscaled shaping increment
\begin{equation}
    F_p(z,z')=\gamma_{\mathrm{env}}^k b\,q_m(z')^p-q_m(z)^p.
    \label{eq:power-feedback}
\end{equation}
The ordering of predictions does not determine $F_p$.

\noindent\textit{Proof.}
Consider an admissible nonterminal transition with $q_m(z)=0$, $q_m(z')=1/2$, $b=1$, and $0<\gamma_{\mathrm{env}}^k\leq1$. The identity and fourth-power expressions have the same ordering, but $F_1=\gamma_{\mathrm{env}}^k/2$ and $F_4=\gamma_{\mathrm{env}}^k/16$. Hence their shaping increments differ. This is an algebraic example, not an assertion that this particular transition occurs in the collected data. It shows that ordinal evaluation leaves aspects of the numerical feedback unspecified.

\paragraph{Proposition 3. Endpoint scores do not determine local feedback.}
Consider a fixed collection of trajectories with predictions $q_t\in[0,1]$ at chunk boundaries $t=0,\ldots,T$, where $T\geq1$ may differ between trajectories. Assume $0<\gamma_{\mathrm{env}}\leq1$ and positive integer chunk lengths $k_t$. Let $\widehat q_t=q_t+e_t\in[0,1]$, with $e_T=0$ on every trajectory, and require equal model inputs to receive equal modified predictions. Define $d_t=\gamma_{\mathrm{env}}^{k_t}b_t$, where $b_t=1$ before the final transition and $b_{T-1}=0$. Every endpoint score, and hence every statistic depending only on these scores and fixed outcome labels, is unchanged. The unscaled shaping difference is
\begin{equation}
    \Delta F_t=\widehat F_t-F_t=d_te_{t+1}-e_t.
    \label{eq:endpoint-feedback-masked}
\end{equation}
If $|e_t|\leq\eta$ throughout the collection, then
\begin{equation}
    |\Delta F_t|\leq(1+d_t)\eta\leq2\eta.
    \label{eq:endpoint-feedback-bound}
\end{equation}
Let $K_0=0$ and $K_{t+1}=K_t+k_t$. On each trajectory,
\begin{equation}
    \sum_{t=0}^{T-1}\gamma_{\mathrm{env}}^{K_t}\Delta F_t=-e_0.
    \label{eq:endpoint-feedback-telescope}
\end{equation}
Thus, also fixing the initial prediction makes the complete discounted shaping returns identical, while individual increments may differ.

\noindent\textit{Proof.}
The condition $e_T=0$ preserves each raw endpoint prediction. Terminal masking is applied only to reward construction, so it does not alter this endpoint comparison. Direct subtraction gives
\begin{equation*}
\begin{aligned}
    \widehat F_t-F_t
    &=d_t(q_{t+1}+e_{t+1})-(q_t+e_t)\\
    &\quad-\bigl(d_tq_{t+1}-q_t\bigr)\\
    &=d_te_{t+1}-e_t.
\end{aligned}
\end{equation*}
The triangle inequality and $0\leq d_t\leq1$ give Equation~\ref{eq:endpoint-feedback-bound}. Since $K_{t+1}=K_t+k_t$ and $b_{T-1}=0$, summing the difference yields
\begin{equation*}
\begin{aligned}
    &\sum_{t=0}^{T-1}\gamma_{\mathrm{env}}^{K_t}
          (d_te_{t+1}-e_t)\\
    &=\sum_{t=1}^{T-1}\gamma_{\mathrm{env}}^{K_t}e_t
       -\sum_{t=0}^{T-1}\gamma_{\mathrm{env}}^{K_t}e_t
     =-e_0.
\end{aligned}
\end{equation*}
At termination the local difference is $-e_{T-1}$, because the successor is masked. On a nonterminal transition, Equation~\ref{eq:endpoint-feedback-masked} reduces to Equation~\ref{eq:endpoint-local-feedback} with the query-level discount $\gamma=\gamma_{\mathrm{env}}^{k_t}$. Multiplying by the fixed shaping weight $\lambda$ gives the corresponding differences in training rewards and returns.

\paragraph{A bounded, endpoint-preserving construction.}
To exhibit a nonzero local change, take a trajectory with $T\geq2$ and an internal query $j\in\{1,\ldots,T-1\}$ with $q_j\in(0,1)$ whose input differs from every other query input in the construction. Choose
\begin{equation*}
    0<|\varepsilon|<\min(q_j,1-q_j),\qquad
    e_j=\varepsilon,\quad e_t=0\ (t\ne j).
\end{equation*}
This can be defined as a fixed perturbation function of the query input, with value $\varepsilon$ at that input and zero elsewhere. It uses no future-dependent assignment and preserves the $[0,1]$ range, initial predictions, and endpoints. Its only nonzero shaping differences are
\begin{equation}
    \Delta F_{j-1}=d_{j-1}\varepsilon,\qquad
    \Delta F_j=-\varepsilon.
    \label{eq:two-transition-perturbation}
\end{equation}
The first is nonzero because the transition into the internal query is nonterminal. Their discounted sum is zero because $\gamma_{\mathrm{env}}^{K_{j-1}}d_{j-1}=\gamma_{\mathrm{env}}^{K_j}$. The construction therefore changes local feedback without changing endpoint evaluation or total discounted shaping return. It does not allow arbitrary independent changes to every increment, which remain constrained by Equation~\ref{eq:endpoint-feedback-telescope}.

This finite-query construction establishes what endpoint scores leave unspecified. It does not assert that a particular evaluated model realizes the perturbation or that every perturbation changes learning. The loss and recovery examples in Section~\ref{sec:prediction-diagnostics} examine local prediction behavior in recorded executions. Endpoint ordering alone cannot establish that behavior.

\paragraph{Proposition 4. High global rank correlation permits local reversals.}
A related construction shows that near-perfect temporal VOC need not imply correct ordering at every adjacent query. For any even $n\geq2$, let the time coordinates be $i=1,\ldots,n$ and define
\begin{equation}
    q_i=\frac{r_i}{n},\qquad
    r_i=\begin{cases}i+1,&i\text{ odd},\\i-1,&i\text{ even}.\end{cases}
    \label{eq:adjacent-swap-construction}
\end{equation}
These predictions lie in $[0,1]$. Their Spearman correlation with time is
\begin{equation}
    \rho_S=1-\frac{6}{n^2-1},
    \label{eq:adjacent-swap-voc}
\end{equation}
although $n/2$ of the $n-1$ adjacent pairs decrease with time.

\noindent\textit{Proof.}
The $r_i$ form a permutation of $1,\ldots,n$, so they are also the prediction ranks and there are no ties. Each rank differs from its time rank by exactly one, giving $\sum_{i=1}^n(r_i-i)^2=n$. Substituting into the no-ties Spearman identity gives
\begin{equation*}
    \rho_S=1-\frac{6\sum_i(r_i-i)^2}{n(n^2-1)}
           =1-\frac{6}{n^2-1}.
\end{equation*}
For each odd $i<n$, $r_i=i+1>r_{i+1}=i$, yielding exactly $n/2$ descending adjacent pairs. The other adjacent pairs increase. Consequently $\rho_S\to1$ while the fraction of descending pairs tends to $1/2$.

For $n=100$, the correlation is approximately $0.9994$ with 50 local decreases. Each decrease has magnitude $1/n$, so this example concerns local directions rather than large prediction errors. Time remains an evaluation proxy, and the construction supplies neither physical-progress annotations nor a learning-utility bound.

\paragraph{From feedback differences to learning utility.}
The propositions establish distinctions that ordinal or endpoint evaluation leaves unspecified. Different intermediate rewards can still preserve the ordering of complete task returns under the terminal and discount conventions in Appendix A, as shown by Equation~\ref{eq:episodic-shaping-telescope}. A change in feedback therefore does not by itself establish a learning gain. The corollary below makes the additional expected-utility premise explicit, and the subsequent experiments evaluate finite-budget learning outcomes.

\paragraph{Corollary. A metric-only prediction error lower bound.}
Fix a learning protocol $\mathcal L$, including its initialization distribution, reward interface, update rule, and task distribution, and a training budget $B$. Let $U_{\mathcal L,B}(\Phi)$ be expected task performance under that protocol, measured by final success or NAUC on the fractional scale $[0,1]$. Let $M(\Phi)$ be an offline metric, or a vector of metrics that the construction simultaneously preserves. Suppose two candidates satisfy
\begin{equation}
\begin{aligned}
    M(\Phi_a)&=M(\Phi_b)=m,\\
    \delta&=\bigl|U_{\mathcal L,B}(\Phi_a)
                   -U_{\mathcal L,B}(\Phi_b)\bigr|>0.
\end{aligned}
\label{eq:equal-metric-unequal-utility}
\end{equation}
For every deterministic predictor $h$ whose only candidate-specific input is $M(\Phi)$,
\begin{equation}
    \max_{i\in\{a,b\}}
       \bigl|h(m)-U_{\mathcal L,B}(\Phi_i)\bigr|
       \geq\frac{\delta}{2}.
    \label{eq:metric-only-error-bound}
\end{equation}

\noindent\textit{Proof.}
Write $u_a=U_{\mathcal L,B}(\Phi_a)$ and $u_b=U_{\mathcal L,B}(\Phi_b)$. The predictor receives the same input $m$ for both candidates. The triangle inequality gives
\begin{equation*}
\begin{aligned}
    \delta=|u_a-u_b|
       &\leq |u_a-h(m)|+|h(m)-u_b|\\
       &\leq2\max_{i\in\{a,b\}}|h(m)-u_i|.
\end{aligned}
\end{equation*}
Dividing by two proves the bound. For these two values the bound is sharp, since $h(m)=(u_a+u_b)/2$ attains it. In particular, no function of $M$ alone can reproduce both utilities exactly. Because the utility here lies in $[0,1]$, its pairwise gap is at most one.

\paragraph{Connection to the empirical claims.}
The algebra establishes the equal-metric premise for the relevant ordinal metrics. The paired learning comparisons estimate utility differences and their uncertainty under the stated protocols. A nonzero gap in expected utility remains a separate premise of the bound, and a difference between individual training runs is not itself the expected gap $\delta$. Power transformations need not preserve Pearson, so the corollary applies to their preserved ordinal metrics rather than automatically to a vector that also contains Pearson.

Together, the constructions and learning comparisons examine whether reward distinctions omitted by offline evaluation matter for policy learning. The bound concerns prediction from the chosen metric values alone. It does not imply zero statistical association in another candidate population or that a metric-based selector must perform worse than uniform random selection. The model-selection experiment in Section~\ref{sec:offline-selection} evaluates selection utility separately.

\subsection{Offline Scoring Protocol}\label{nav:13}
\label{app:offline-details}

\paragraph{Trajectory selection and sampling.}
We selected ten successful $\pi_0$ rollouts per Object task by deterministic hash ordering, verifying success against dataset metadata and recorded labels. The list was frozen before scoring, after learning outcomes were known. Sampling every five frames and including both endpoints gives 2,951 queries over 100 trajectories.

\paragraph{Model inputs and predictions.}
Both models score the same queries once using the checkpoints and causal inputs in Appendix A, without future frames, trajectory lengths, or success labels. We apply each transformation to the same parsed prediction clipped to $[0,1]$. The recorded $224\!\times\!224$ videos are not exact replays of the online $256\!\times\!256$ renderings.

\paragraph{Temporal statistics and comparison coverage.}
We use the temporal metrics in Appendix A and additionally report Kendall $\tau_b$. All correlations are defined. The family comparison uses all 100 trajectories. For the matched $q/q^4$ comparisons, RoboMeter uses the 40 trajectories from its four learning tasks and Robo-Dopamine uses all 100.

We evaluate all four powers from the fixed predictions of each model and check pairwise orderings, ties, and average ranks against $q$. For RoboMeter, we additionally evaluate the task-scaled potentials corresponding to the reference-RMS conditions defined below. Ordering checks for these task-specific scalings are performed within tasks. Robo-Dopamine's $\sqrt q$ and $q^2$ measurements extend the offline analysis only. Its matched learning comparison remains $q/q^4$.

\paragraph{Statistical units and uncertainty.}
Offline intervals use 20,000 paired trajectory resamples within fixed tasks. Learning seeds provide repeated utility measurements for each model, task, and expression, with shared offline predictions across seeds.

\paragraph{Relation to the original evaluation protocols.}
Offline endpoint scores retain the model prediction before learner terminal zeroing. Appendix D describes the separate selection pools, and Appendix E examines aggregation in the public evaluator.

\subsection{Learning Comparisons and Magnitude Calibration}\label{nav:14}
\paragraph{Reference-RMS calibration.}
The RoboMeter family experiment also includes reference-RMS calibration to examine sensitivity to a fixed scale adjustment. For $\Phi_p(z)=q_m(z)^p$, define the shaping increment $F_p=\gamma_{\mathrm{env}}^k b\,\Phi_p(z')-\Phi_p(z)$. For task $t$, the calibrated condition sets $\lambda=c_{t,p}$, where
\begin{equation}
    c_{t,p}=\frac{\operatorname{RMS}_{\mathcal D_t^{\mathrm{fit}}}(F_1)}
    {\operatorname{RMS}_{\mathcal D_t^{\mathrm{fit}}}(F_p)},\quad
    \operatorname{RMS}_{\mathcal D}(F)=\sqrt{\frac{1}{|\mathcal D|}\sum_{u\in\mathcal D}F(u)^2}.
    \label{eq:reference-rms}
\end{equation}
Here $\mathcal D_t^{\mathrm{fit}}$ contains chunk transitions, including terminal chunks, from 80 fixed reference episodes per task. Another 20 episodes are reserved for a holdout check. The reference set contains base-policy, fixed-noise, and fixed-pause rollouts and is distinct from the 100 successful videos used for temporal evaluation. The positive coefficients are frozen before the family runs and shared across seeds. They scale only the shaping increment, leaving $R_{\mathrm{env}}$ unchanged. This calibration equalizes RMS on the fitting reference. It does not ensure equal RMS on the states subsequently visited during learning.

\paragraph{Comparison groups.}
Table~\ref{tab:learning-campaigns} gives the comparison groups. The 300-run RoboMeter family crosses $\sqrt q,q^2,q^4$ with uncalibrated and reference-RMS settings on ten tasks and seeds 7, 8, 9, 17, and 27. Its identity-$q$ reference reuses 50 earlier benchmark runs.

The matched RoboMeter experiment compares $q$, $q-1$, $q^4$, $q^4-1$, and Sparse with inference retained, on T0/T1/T3/T6 with seeds 7--9. The $q/q^4$ contrast uses 24 of the 60 runs. Robo-Dopamine contributes 100 $q/q^4$ runs across all ten tasks, with seeds 7--11. Within each campaign, expressions share the learner, base policy, and interaction budget.

The 150-run geometric intervention uses $q$ and $q\pm0.25g$ on ten tasks with seeds 7--11. Its state-dependent gate vanishes inside a demonstration envelope and can change rankings elsewhere (Section~\ref{app:geometry-details}).

Section~\ref{app:fixed-update-cadence} compares both models at $q$ and $q^4$ with update counts aligned across all 200 runs.

\paragraph{Development-task selection.}
The four RoboMeter development tasks were chosen before the October 24 campaign, after inspecting earlier transformations. Their Sparse curves illustrate a moderate start (T0), low success with large seed differences (T1), learning from zero (T3), and degradation from high initial success (T6). These are development comparisons.

\begin{table}[!tbp]
    \centering
    \caption{Learning campaigns for controlled reward comparisons. All runs use 300K environment steps.}
    \label{tab:learning-campaigns}
    \begin{tabular}{lrrrr}
        \toprule
        Campaign & Tasks & Cond. & Seeds & Runs \\
        \midrule
        RoboMeter family & 10 & 6 & 5 & 300 \\
        RoboMeter matched & 4 & 5 & 3 & 60 \\
        Robo-Dopamine & 10 & 2 & 5 & 100 \\
        RoboMeter geometry & 10 & 3 & 5 & 150 \\
        Weight sensitivity & 10 & 4 & 5 & 200 \\
        Fixed updates & 10 & 4 & 5 & 200 \\
        \bottomrule
    \end{tabular}
\end{table}

\paragraph{Uncertainty of controlled comparisons.}
Descriptive paired-seed bootstrap intervals use 20,000 draws for the RoboMeter family campaign, 50,000 for its four-task comparison, and 20,000 for Robo-Dopamine. The fixed-task interpretation follows Appendix A. Resampling tasks and seeds provides a separate sensitivity analysis. The four RoboMeter tasks were selected during development, so their comparisons are reported separately from the ten-task results.

\subsection{Offline Equivalence and Family Results}\label{nav:15}

For each model, we evaluate all four power transformations on the same 2,951 cached predictions and check whether pairwise orderings and ties are preserved. For every expression, all 43,021 within-trajectory pairs retain their ordering and ties. RoboMeter has no tied pairs in this set. Robo-Dopamine has 1,138. VOC and temporal Kendall $\tau_b$ are unchanged on every trajectory. Mean $\tau_b$ is 0.9123 for RoboMeter and 0.9810 for Robo-Dopamine across all ten tasks. RoboMeter's four-task subset has mean $\tau_b=0.8937$. Positive reference-RMS coefficients also preserve these within-task statistics and Pearson correlation. This statement does not extend to global rankings across tasks with different coefficients.

Table~\ref{tab:family-complete} reports all six conditions of the 300-run RoboMeter campaign. Table~\ref{tab:family-tasks} retains every task, including conditions with low success and large seed variation. The earlier ten-task identity-$q$ reference achieves 35.73\% NAUC and 69.68\% final success. Those 50 runs belong to the 30-task LIBERO evaluation and are already included in Section~\ref{sec:utility-overview}. They are not an additional same-campaign arm of the family comparison.

In the uncalibrated family, the mean NAUC gains over $\sqrt q$ are 8.92 pp [4.34, 13.57] for $q^2$ and 13.73 pp [9.68, 17.60] for $q^4$. The $q^4-q^2$ NAUC difference is 4.81 pp [1.54, 8.20], despite lower Pearson correlation for $q^4$. The reference-RMS $q^4-\sqrt q$ difference is 13.87 pp [10.39, 17.45], and the $q^4-q^2$ difference is 8.72 pp [5.47, 12.03]. These are descriptive, fixed-task paired-seed bootstrap intervals under Section~\ref{app:learning-details}. Figure~\ref{fig:ranking-utility-supplement}a shows the calibrated curves. Calibration uses fixed reference transitions rather than states visited during each learning run. The tables report realized learner-update counts at 300K environment steps.

\begin{figure*}[!tbp]
    \centering
    \includegraphics[width=\textwidth]{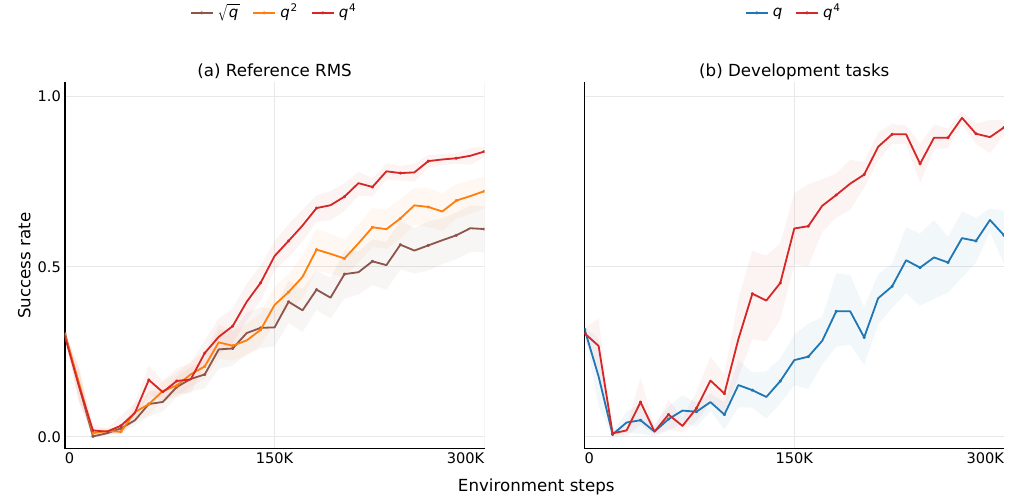}
    \caption{\textbf{Supplementary RoboMeter learning comparisons.} (a) Reference-RMS calibration on ten tasks with five seeds per task. (b) The original $q$ and $q^4$ on four development tasks with three seeds per task, drawn from the October 24 five-condition diagnostic campaign. Each panel averages seeds within tasks and then tasks equally. Shading shows pointwise 95\% intervals from paired-seed resampling within fixed tasks. Comparisons are within panels.}
    \label{fig:ranking-utility-supplement}
\end{figure*}

\begin{table*}[!tbp]
    \centering
    \small
    \caption{\textbf{Complete RoboMeter family results.} All ten Object tasks and five seeds; learning outcomes are percentages. Reference RMS uses the frozen coefficients in Eq.~\ref{eq:reference-rms}.}
    \label{tab:family-complete}
    \begin{tabular}{llrrrrr}
        \toprule
        Setting & Expression & VOC $\uparrow$ & Pearson $\uparrow$ & NAUC $\uparrow$ & Final $\uparrow$ & Updates \\
        \midrule
        Uncalibrated & $\sqrt{q}$ & 0.9722 & 0.9457 & 32.91 & 63.52 & 74,289 \\
        Uncalibrated & $q^2$ & 0.9722 & 0.9530 & 41.83 & 76.36 & 75,270 \\
        Uncalibrated & $q^4$ & 0.9722 & 0.8912 & 46.64 & 79.48 & 75,152 \\
        \midrule
        Reference RMS & $\sqrt{q}$ & 0.9722 & 0.9457 & 32.97 & 61.00 & 73,979 \\
        Reference RMS & $q^2$ & 0.9722 & 0.9530 & 38.12 & 72.12 & 74,345 \\
        Reference RMS & $q^4$ & 0.9722 & 0.8912 & 46.83 & 83.76 & 75,174 \\
        \bottomrule
    \end{tabular}
\end{table*}

\begin{table*}[!tbp]
    \centering
    \small
    \caption{\textbf{Task-level RoboMeter family results.} NAUC (\%) is mean $\pm$ sample standard deviation over five seeds. Task indices are the original zero-based Object indices.}
    \label{tab:family-tasks}
    \begin{tabular}{lrrrrrr}
        \toprule
        & \multicolumn{3}{c}{Uncalibrated} & \multicolumn{3}{c}{Reference RMS} \\
        \cmidrule(lr){2-4}\cmidrule(lr){5-7}
        Task & $\sqrt{q}$ & $q^2$ & $q^4$ & $\sqrt{q}$ & $q^2$ & $q^4$ \\
        \midrule
        0 & $44.87 \pm 8.75$ & $52.47 \pm 11.42$ & $54.88 \pm 7.68$ & $51.38 \pm 4.91$ & $53.19 \pm 5.58$ & $53.00 \pm 5.50$ \\
        1 & $21.41 \pm 14.34$ & $33.19 \pm 25.21$ & $41.85 \pm 18.11$ & $5.30 \pm 8.00$ & $29.01 \pm 19.42$ & $46.96 \pm 7.07$ \\
        2 & $21.51 \pm 12.62$ & $42.51 \pm 12.61$ & $40.69 \pm 19.90$ & $33.47 \pm 26.62$ & $30.35 \pm 21.07$ & $42.18 \pm 11.09$ \\
        3 & $33.52 \pm 20.75$ & $46.57 \pm 7.92$ & $46.38 \pm 5.95$ & $30.18 \pm 18.43$ & $41.22 \pm 6.00$ & $43.37 \pm 5.29$ \\
        4 & $0.09 \pm 0.11$ & $0.21 \pm 0.31$ & $0.71 \pm 0.31$ & $0.05 \pm 0.06$ & $0.07 \pm 0.07$ & $0.23 \pm 0.25$ \\
        5 & $44.11 \pm 14.05$ & $46.01 \pm 9.40$ & $56.37 \pm 4.50$ & $43.75 \pm 22.25$ & $42.83 \pm 11.28$ & $54.44 \pm 6.27$ \\
        6 & $21.08 \pm 22.50$ & $25.76 \pm 13.63$ & $46.32 \pm 11.77$ & $35.70 \pm 21.62$ & $15.39 \pm 11.89$ & $48.22 \pm 8.20$ \\
        7 & $64.85 \pm 1.94$ & $63.68 \pm 4.78$ & $66.97 \pm 6.53$ & $62.19 \pm 5.38$ & $66.82 \pm 1.73$ & $68.88 \pm 1.29$ \\
        8 & $15.69 \pm 18.05$ & $45.74 \pm 6.66$ & $47.33 \pm 10.04$ & $9.85 \pm 13.16$ & $40.22 \pm 9.65$ & $47.84 \pm 4.87$ \\
        9 & $62.00 \pm 3.79$ & $62.17 \pm 6.59$ & $64.89 \pm 4.25$ & $57.79 \pm 6.61$ & $62.07 \pm 2.04$ & $63.23 \pm 2.00$ \\
        \bottomrule
    \end{tabular}
\end{table*}

\subsection{Matched Comparisons and Uncertainty}\label{nav:16}

Table~\ref{tab:matched-tasks} reports task means and every paired seed difference for the matched $q/q^4$ comparisons. For Robo-Dopamine, all ten task means favor $q^4$, with a mean NAUC gain of 12.93 pp [8.95, 16.67]. Across the 50 matched task--seed pairs, $q^4$ has higher NAUC in 41 and lower NAUC in the other nine. Its aggregate final success changes from 72.20\% to 81.84\%. RoboMeter's changes from 59.17\% to 90.83\%. These secondary endpoint outcomes are distinct from the NAUC contrasts in the main text.

Figure~\ref{fig:ranking-utility}a,b shows training success. Figure~\ref{fig:ranking-utility-supplement} gives the calibrated ten-task and matched four-task comparisons. Curve bands use 20,000 paired seed resamples within fixed tasks. Scalar contrasts use the campaign-specific draw counts above.

In the four-task RoboMeter comparison, mean NAUC increases from 27.15\% for $q$ to 50.24\% for $q^4$, a difference of 23.09 pp [17.49, 29.09]. Both expressions have mean VOC 0.9631, while Pearson changes from 0.9584 to 0.8825. Table~\ref{tab:translation-summary} reports all five conditions, and Table~\ref{tab:translation-contrasts} retains all archived contrasts. These are development-task results, not a held-out confirmation.

Temporal correlations use the successful trajectories in Section~\ref{app:offline-details}. We check trajectory-quality ranking invariance separately on the outcome pool below. The calibrated and uncalibrated RoboMeter families share predictions, and positive within-task scaling preserves each trajectory's Pearson correlation. The four-task subset overlaps the ten-task family. These comparisons assess reward expressions within a model.

\begin{table*}[!tbp]
    \centering
    \small
    \caption{\textbf{Task and seed differences in the matched comparisons.} NAUC and final success are percentages; seed differences are $q^4-q$ in pp, listed in ascending seed order.}
    \label{tab:matched-tasks}
    \begin{tabular}{lrrrrrl}
        \toprule
        & \multicolumn{2}{c}{NAUC $\uparrow$} & \multicolumn{2}{c}{Final $\uparrow$} & & \\
        \cmidrule(lr){2-3}\cmidrule(lr){4-5}
        Task & $q$ & $q^4$ & $q$ & $q^4$ & Mean $\Delta$ & Seed differences \\
        \midrule
        \multicolumn{7}{l}{\textit{RoboMeter (seeds 7, 8, 9)}} \\
        0 & 36.10 & 55.01 & 80.67 & 96.00 & +18.91 & +24.1, +9.2, +23.4 \\
        1 & 0.62 & 48.12 & 4.67 & 82.00 & +47.50 & +43.0, +55.4, +44.1 \\
        3 & 47.70 & 49.41 & 87.33 & 96.67 & +1.71 & +21.8, -4.5, -12.1 \\
        6 & 24.18 & 48.42 & 64.00 & 88.67 & +24.24 & +19.9, +12.4, +40.4 \\
        \midrule
        \multicolumn{7}{l}{\textit{Robo-Dopamine (seeds 7--11)}} \\
        0 & 51.63 & 57.64 & 93.20 & 92.00 & +6.01 & +6.9, +9.3, +7.0, +5.8, +1.0 \\
        1 & 32.24 & 40.05 & 55.60 & 84.00 & +7.81 & -1.3, -32.2, +23.3, +27.2, +22.1 \\
        2 & 25.99 & 56.70 & 77.20 & 94.00 & +30.71 & +24.0, +38.8, +39.4, +47.4, +4.0 \\
        3 & 31.13 & 47.53 & 64.00 & 84.00 & +16.39 & +14.7, +15.3, +1.3, +40.7, +9.9 \\
        4 & 0.17 & 0.97 & 0.00 & 3.20 & +0.80 & +0.1, +3.7, +0.3, +0.4, -0.5 \\
        5 & 52.95 & 58.65 & 97.20 & 92.00 & +5.70 & -3.0, +11.9, +20.1, +1.6, -2.2 \\
        6 & 22.27 & 56.76 & 52.80 & 93.20 & +34.49 & +6.4, +53.1, +19.2, +57.0, +36.8 \\
        7 & 67.88 & 68.38 & 99.20 & 96.80 & +0.50 & -0.9, +5.1, +9.9, -5.0, -6.6 \\
        8 & 30.33 & 50.95 & 86.00 & 86.40 & +20.61 & -13.3, +33.0, +9.8, +54.8, +18.7 \\
        9 & 61.62 & 67.87 & 96.80 & 92.80 & +6.25 & +0.4, +10.0, +7.5, +1.2, +12.2 \\
        \bottomrule
    \end{tabular}
\end{table*}

\subsection{Reward Transformations with Fixed Learner Updates}\label{nav:17}
\label{app:fixed-update-cadence}

Earlier $q/q^4$ comparisons fixed the interaction budget but allowed asynchronous learner-update counts to vary. Here we match those counts at every evaluation snapshot.

\paragraph{Experimental setup.}
We cross RoboMeter and Robo-Dopamine with $\Phi=q$ and $\Phi=q^4$ at $\lambda=1$ on all ten Object tasks and seeds 7, 8, 9, 17, and 27. All 200 runs (50 per condition) follow the Object settings in Appendix B and contribute every evaluation.\footnote{One Robo-Dopamine $q$ run on Object~2, seed~17, had a process-shutdown exception after training and evaluation completed.}

\paragraph{Update schedule and evaluation.}
After the 5,000-step warm-up, the learner catches up to one outer iteration per five executed environment steps. Each outer iteration has five critic updates, one actor update, and one temperature update. At each nominal step $N\in\{0,10{,}000,\ldots,300{,}000\}$, we save the snapshot after exactly $N/5$ iterations, before the next update. The final snapshot has 60,000 iterations. Each snapshot receives the independent 50-episode evaluation in Appendix A, with NAUC computed on the nominal grid.

Actor sampling remains asynchronous. At the 10K and 20K snapshots, RoboMeter is ahead by medians of 5,007 and 3,381.5 steps for $q$, and 5,171 and 3,516.5 for $q^4$. From 40K onward its maxima are 1,765 and 2,794 steps, respectively. Robo-Dopamine's maxima over the full grid are 187 and 184.

\paragraph{Statistical comparisons.}
We contrast $q^4$ with $q$ within each model and Robo-Dopamine with RoboMeter under each potential.\footnote{The inclusion rules and four contrasts were fixed after 118 completions, before inspecting aggregate outcomes. One run's NAUC had been viewed while validating the acceptance format.} We use 20,000 fixed-task paired-seed bootstrap draws shared across contrasts (random seed 20261120, Appendix A). Tables~\ref{tab:fixed-updates-summary} and~\ref{tab:fixed-updates-contrasts} give the aggregate results and paired intervals. Table~\ref{tab:fixed-updates-tasks} includes all ten tasks.

\begin{table}[!tbp]
\centering
\caption{\textbf{Learning outcomes with fixed learner updates.} Each condition uses ten LIBERO-Object tasks, five seeds, 300K environment steps, and 60,000 outer iterations. Entries are percentages, averaging seeds within tasks and then tasks equally. Final success uses the 300K snapshot.}
\label{tab:fixed-updates-summary}
\begingroup\fontsize{9}{11}\selectfont
\setlength{\tabcolsep}{4pt}\renewcommand{\arraystretch}{1.15}
\begin{tabular}{llrr}
\toprule
Model & Potential & NAUC $\uparrow$ & \shortstack{Final success\\$\uparrow$} \\
\midrule
RoboMeter & $q$ & 33.62 & 71.28 \\
RoboMeter & $q^4$ & 45.24 & 78.44 \\
Robo-Dopamine & $q$ & 38.13 & 70.20 \\
Robo-Dopamine & $q^4$ & 42.94 & 79.36 \\
\bottomrule
\end{tabular}
\endgroup
\end{table}

\begin{table*}[!tbp]
\centering
\caption{\textbf{Paired differences with fixed learner updates.} Differences are percentage points with descriptive 95\% percentile intervals from 20,000 paired seed resamples within ten fixed tasks (random seed 20261120). Intervals are unadjusted for multiple comparisons. Positive task and run counts refer to NAUC. RM denotes RoboMeter and RD denotes Robo-Dopamine.}
\label{tab:fixed-updates-contrasts}
\begingroup\fontsize{9}{11}\selectfont
\setlength{\tabcolsep}{4pt}\renewcommand{\arraystretch}{1.15}
\begin{tabular}{lrrrr}
\toprule
Contrast & $\Delta$NAUC [95\% interval] & \shortstack{Positive\\tasks} & \shortstack{Positive\\paired runs} & $\Delta$Success [95\% interval] \\
\midrule
RM $q^4$ $-$ RM $q$ & $+11.62$ $[+7.09, +16.00]$ & 10/10 & 36/50 & $+7.16$ $[-0.52, +14.76]$ \\
RD $q^4$ $-$ RD $q$ & $+4.81$ $[-0.31, +10.13]$ & 8/10 & 31/50 & $+9.16$ $[+1.64, +16.84]$ \\
RD $q$ $-$ RM $q$ & $+4.51$ $[-1.04, +10.09]$ & 8/10 & 32/50 & $-1.08$ $[-10.20, +8.24]$ \\
RD $q^4$ $-$ RM $q^4$ & $-2.29$ $[-5.14, +0.66]$ & 3/10 & 20/50 & $+0.92$ $[-4.04, +5.92]$ \\
\bottomrule
\end{tabular}
\endgroup
\end{table*}

\paragraph{Learning differences at identical ranking scores.}
For RoboMeter, identical ranking scores still accompany a substantial NAUC difference under the fixed update schedule. The potentials $q$ and $q^4$ have the same VOC and trajectory-quality $\tau_a$, while Pearson favors $q$ (0.9601 versus 0.8912), using the fixed offline predictions in Table~\ref{tab:ranking-utility}. Nevertheless, $q^4$ increases mean NAUC by 11.62 percentage points, with interval $[7.09,16.00]$. All ten task means and 36 of the 50 paired runs favor $q^4$. The final-success difference is $+7.16$ points, with interval $[-0.52,14.76]$.

For Robo-Dopamine, the fixed-update comparison supports a final-success gain from $q^4$. The difference is $+9.16$ points, with interval $[1.64,16.84]$. Its NAUC difference is $+4.81$ points, with interval $[-0.31,10.13]$, and is positive on eight task means and 31 paired runs. Here too, ranking scores are identical and Pearson favors $q$ (0.9913 versus 0.8266). The NAUC interval includes zero, so the evidence over the training budget remains less conclusive.

\paragraph{Cross-model comparison.}
The cross-model NAUC point estimates also change order with the potential. Robo-Dopamine has higher VOC than RoboMeter (0.9957 versus 0.9722), yet its mean NAUC is 4.51 points higher with $q$ and 2.29 points lower with $q^4$. Both NAUC contrast intervals contain zero (Table~\ref{tab:fixed-updates-contrasts}), leaving the cross-model ordering uncertain under either potential.

\paragraph{Comparison with the earlier campaigns.}
The observed transformation effects vary across learning protocols. RoboMeter's NAUC gap is similar in size to the earlier ten-task comparison in Table~\ref{tab:ranking-utility}, at 11.62 versus 10.91 points. The earlier $q$ and $q^4$ results came from separate campaigns, whereas the current comparison trains both in the same campaign. Robo-Dopamine's gap is smaller here, at 4.81 versus 12.93 points, with positive task means on eight tasks versus all ten previously. Its earlier runs use seeds 7--11, and execution conditions also differ across campaigns. Because these factors change alongside the update schedule, the observed shifts cannot be attributed uniquely to that schedule.

\begin{table*}[!tbp]
\centering
\caption{\textbf{Complete task-level results with fixed learner updates.} Mean $\pm$ sample standard deviation over five seeds, in percent. All 200 runs are included, with final success evaluated at 300K environment steps.}
\label{tab:fixed-updates-tasks}
\begingroup\fontsize{9}{11}\selectfont
\setlength{\tabcolsep}{4pt}\renewcommand{\arraystretch}{1.15}
\begin{tabular}{lrrrr}
\toprule
 & \multicolumn{2}{c}{NAUC $\uparrow$} & \multicolumn{2}{c}{Final success $\uparrow$} \\
\cmidrule(lr){2-3}\cmidrule(lr){4-5}
Task & $q$ & $q^4$ & $q$ & $q^4$ \\
\midrule
\multicolumn{5}{l}{\textbf{RoboMeter}} \\
Object 0 & $39.16 \pm 9.31$ & $56.87 \pm 4.98$ & $84.00 \pm 4.69$ & $92.00 \pm 4.69$ \\
Object 1 & $13.20 \pm 14.65$ & $45.53 \pm 6.87$ & $42.40 \pm 43.78$ & $93.20 \pm 5.59$ \\
Object 2 & $26.45 \pm 19.52$ & $37.91 \pm 21.03$ & $75.20 \pm 37.59$ & $76.40 \pm 36.45$ \\
Object 3 & $34.60 \pm 21.00$ & $40.78 \pm 20.68$ & $91.20 \pm 7.95$ & $79.60 \pm 35.59$ \\
Object 4 & $0.11 \pm 0.17$ & $1.12 \pm 1.94$ & $0.00 \pm 0.00$ & $0.80 \pm 1.10$ \\
Object 5 & $40.81 \pm 8.81$ & $53.23 \pm 6.06$ & $91.60 \pm 10.04$ & $95.60 \pm 4.56$ \\
Object 6 & $33.55 \pm 17.16$ & $46.12 \pm 6.57$ & $72.80 \pm 31.23$ & $85.60 \pm 6.69$ \\
Object 7 & $59.94 \pm 6.52$ & $61.27 \pm 4.31$ & $79.20 \pm 11.88$ & $98.00 \pm 3.46$ \\
Object 8 & $28.50 \pm 4.34$ & $45.45 \pm 13.71$ & $81.20 \pm 11.28$ & $81.20 \pm 16.77$ \\
Object 9 & $59.88 \pm 5.92$ & $64.07 \pm 3.27$ & $95.20 \pm 3.35$ & $82.00 \pm 22.09$ \\
\midrule
\multicolumn{5}{l}{\textbf{Robo-Dopamine}} \\
Object 0 & $45.48 \pm 14.58$ & $53.25 \pm 7.96$ & $91.60 \pm 6.69$ & $92.80 \pm 3.35$ \\
Object 1 & $38.66 \pm 22.57$ & $39.03 \pm 4.89$ & $70.00 \pm 31.14$ & $92.80 \pm 8.67$ \\
Object 2 & $30.81 \pm 17.36$ & $37.03 \pm 12.70$ & $75.60 \pm 41.41$ & $78.80 \pm 28.02$ \\
Object 3 & $37.97 \pm 23.31$ & $30.41 \pm 21.09$ & $75.20 \pm 42.06$ & $66.00 \pm 38.44$ \\
Object 4 & $0.15 \pm 0.12$ & $0.33 \pm 0.18$ & $0.00 \pm 0.00$ & $0.40 \pm 0.89$ \\
Object 5 & $46.37 \pm 22.29$ & $53.53 \pm 3.59$ & $83.20 \pm 31.04$ & $92.80 \pm 4.38$ \\
Object 6 & $25.83 \pm 22.47$ & $45.47 \pm 7.06$ & $53.20 \pm 49.41$ & $90.40 \pm 5.55$ \\
Object 7 & $53.27 \pm 24.51$ & $61.39 \pm 7.11$ & $82.80 \pm 29.69$ & $95.20 \pm 4.60$ \\
Object 8 & $36.72 \pm 22.15$ & $43.29 \pm 4.13$ & $74.80 \pm 42.18$ & $85.60 \pm 20.56$ \\
Object 9 & $66.03 \pm 4.75$ & $65.68 \pm 3.49$ & $95.60 \pm 2.97$ & $98.80 \pm 2.68$ \\
\bottomrule
\end{tabular}
\endgroup
\end{table*}

\subsection{Recorded Outcome Discrimination}\label{nav:18}
\label{app:outcome-details}

The 120-attempt pool contains 30 trajectories for each of T0, T1, T3, and T6: 20 base-policy attempts, five with fixed noise, and five with fixed pauses. Labels are recorded environment outcomes, not the intervention type or the trajectory's temporal position. Each trajectory contributes its final queried score, without learner terminal zeroing or additional clipping. Table~\ref{tab:endpoint-complete} reports every task. T0 has four successes and 26 failures, and T6 has 23 successes and seven failures. T1 and T3 contain only failures and cannot support success--failure discrimination statistics.

For tasks with both outcomes, we report endpoint AUROC, its cross-outcome equivalent $\tau_a$ (Equation~\ref{eq:quality-tau-auc}), and RoboMeter's magnitude-sensitive gap between mean successful and failed endpoint scores~\cite{robometer2026}. Ties receive half credit in AUROC.

The transformation preserves all 7,140 endpoint orderings and ties, including 1,740 within-task pairs, also in float32. Both eligible tasks retain their AUC and $\tau_a$ while their endpoint score gaps increase.

For all 120 attempts, we verified recorded outcome labels against the input manifests and checked the archived collection and scoring records.

\paragraph{Statistical scope.}
The 104 and 161 success--failure pairs share trajectories. Initial layouts recur and attempts share a per-task policy service. The learning comparisons for these two tasks reuse six task--seed pairs from the matched campaign.

\begin{table*}[!tbp]
    \centering
    \small
    \caption{\textbf{Endpoint discrimination on 120 recorded attempts.} AUC and $\tau_a$ are identical for $q$ and $q^4$. Gap denotes the successful minus failed mean score; $\Delta$ NAUC is $q^4-q$ in the matched learning runs.}
    \label{tab:endpoint-complete}
    \begin{tabular}{lcrrrrr}
        \toprule
        Task & Success/failure & AUC & $\tau_a$ & Gap $q$ & Gap $q^4$ & $\Delta$ NAUC (pp) \\
        \midrule
        T0 & 4/26 & 0.9135 & 0.8269 & 0.5263 & 0.5777 & +18.91 \\
        T1 & 0/30 & --- & --- & --- & --- & +47.50 \\
        T3 & 0/30 & --- & --- & --- & --- & +1.71 \\
        T6 & 23/7 & 1.0000 & 1.0000 & 0.2582 & 0.5270 & +24.24 \\
        \bottomrule
    \end{tabular}
    \par\smallskip\begin{minipage}{\linewidth}\footnotesize T1 and T3 contain only failures, so their outcome statistics are undefined. These task IDs are LIBERO-Object indices, distinct from the representative panel numbers in Figure~\ref{fig:voc450-representative}.\end{minipage}
\end{table*}

\subsection{Translation and Inference-Retaining Sparse Controls}\label{nav:19}
\label{app:translation-details}

The complete 60-run campaign includes $q$, $q-1$, $q^4$, $q^4-1$, and Sparse with reward-model inference retained. Each condition uses the same four tasks and three seeds. Table~\ref{tab:translation-summary} gives aggregate utility and learner-update counts, Table~\ref{tab:translation-tasks} reports all task means, and Figure~\ref{fig:translation-complete} shows all learning curves. These are the same runs whose $q/q^4$ subset appears in Figure~\ref{fig:ranking-utility-supplement}b.

The translated potentials are passed to shaping without reclipping. The following derivation establishes their metric invariance and the change in feedback, including terminal boundaries.

\paragraph{Positive affine invariance and shaping feedback.}
Within a fixed evaluation group, let $y_i=a q_i+c$ with fixed $a>0$ and $c\in\mathbb R$. This map preserves every ordering and tie. Suppose that the prediction and time vectors both have nonzero variance, so that Pearson correlation is defined. With bars denoting sample means, $y_i-\bar y=a(q_i-\bar q)$, and therefore
\begin{equation}
\begin{aligned}
    \operatorname{Corr}(y,\theta)
    &=\frac{a\sum_i(q_i-\bar q)(\theta_i-\bar\theta)}
      {a\sqrt{\sum_i(q_i-\bar q)^2\sum_i(\theta_i-\bar\theta)^2}}\\
    &=\operatorname{Corr}(q,\theta).
\end{aligned}
\label{eq:positive-affine-pearson}
\end{equation}
If a vector is constant, its correlation remains undefined. These statements concern the transformed scores themselves, with no subsequent clipping or nonlinear aggregation. Task-specific affine maps preserve the corresponding within-task metrics, without guaranteeing invariance of pooled cross-task rankings.

For $\Phi'=a\Phi+c$ and $d=\gamma_{\mathrm{env}}^k b$, direct substitution gives the unscaled shaping increment
\begin{equation}
\begin{aligned}
    F_{\Phi'}
    &=d\bigl[a\Phi(z')+c\bigr]-\bigl[a\Phi(z)+c\bigr]\\
    &=aF_\Phi+c(d-1).
\end{aligned}
\label{eq:affine-shaping-feedback}
\end{equation}
In particular, $\Phi'=\Phi-1$ gives $F_{\Phi'}-F_\Phi=1-d$. This is $1-\gamma_{\mathrm{env}}^k$ on a nonterminal chunk and one on a terminal chunk. Thus, unchanged Pearson and ordinal evaluations do not determine the feedback sequence. For a complete episode under the conventions of Section~\ref{app:reward-details}, the discounted difference for this translation is exactly $\lambda$, since the initial potential decreases by one. This action-independent return offset preserves policy ordering while allowing a different allocation of feedback across transitions. The algebra alone does not identify the cause or direction of a finite-budget learning difference.

The primary NAUC differences are $+6.49$ pp [$-1.24$, 14.38] for $(q-1)-q$ and $+2.13$ pp [$-4.80$, 8.38] for $(q^4-1)-q^4$. Both intervals span zero. Final success for $q-1$, however, exceeds that for $q$ by 21.00 pp [9.67, 32.83] under fixed-task seed resampling. Its task-and-seed sensitivity interval is [$-2.67$, 54.00], showing substantial task uncertainty. For $(q^4-1)-q^4$, final success differs by $-1.83$ pp [$-7.67$, 3.33]. The translation evidence is therefore endpoint-dependent and cannot be summarized as no effect.

Relative to Sparse retaining inference, $q$ has a NAUC difference of $-4.09$ pp [$-12.51$, 4.82], whereas $q^4$ differs by $+19.00$ pp [9.00, 28.94]. Table~\ref{tab:translation-contrasts} retains all eight archived exploratory contrasts, including the translation interaction. Intervals use 50,000 paired-seed bootstrap draws within fixed tasks and are unadjusted for multiplicity.

\begin{table}[!tbp]
    \centering
    \small
    \caption{\textbf{All five conditions of the 60-run RoboMeter campaign.} NAUC and final success average four tasks and three seeds; updates are mean learner-update counts.}
    \label{tab:translation-summary}
    \begin{tabular}{lrrr}
        \toprule
        Condition & NAUC (\%) $\uparrow$ & Final (\%) $\uparrow$ & Updates \\
        \midrule
        Sparse (inference) & 31.24 & 63.17 & 74,662 \\
        $q$ & 27.15 & 59.17 & 73,028 \\
        $q-1$ & 33.64 & 80.17 & 73,583 \\
        $q^4$ & 50.24 & 90.83 & 76,694 \\
        $q^4-1$ & 52.37 & 89.00 & 76,113 \\
        \bottomrule
    \end{tabular}

\end{table}

\begin{table*}[!tbp]
    \centering
    \small
    \caption{\textbf{Complete archived contrasts for the five-condition campaign.} Differences are percentage points with unadjusted 95\% intervals from paired-seed resampling within the four fixed tasks.}
    \label{tab:translation-contrasts}
    \begin{tabular}{lrr}
        \toprule
        Contrast & $\Delta$ NAUC & $\Delta$ final success \\
        \midrule
        $(q-1)-q$ & $+6.49\;[-1.24,\,14.38]$ & $+21.00\;[9.67,\,32.83]$ \\
        $(q^4-1)-q^4$ & $+2.13\;[-4.80,\,8.38]$ & $-1.83\;[-7.67,\,3.33]$ \\
        $q^4-q$ & $+23.09\;[17.49,\,29.09]$ & $+31.67\;[24.50,\,40.50]$ \\
        $(q^4-1)-(q-1)$ & $+18.73\;[12.27,\,25.29]$ & $+8.83\;[-2.00,\,20.00]$ \\
        Translation interaction & $-4.36\;[-10.23,\,2.12]$ & $-22.83\;[-37.67,\,-9.00]$ \\
        $q-$Sparse & $-4.09\;[-12.51,\,4.82]$ & $-4.00\;[-24.50,\,16.33]$ \\
        $q^4-$Sparse & $+19.00\;[9.00,\,28.94]$ & $+27.67\;[3.83,\,52.17]$ \\
        $(q^4-1)-$Sparse & $+21.13\;[10.05,\,33.12]$ & $+25.83\;[3.50,\,48.83]$ \\
        \bottomrule
    \end{tabular}
    \par\smallskip\begin{minipage}{\linewidth}\footnotesize Translation interaction is $[(q^4-1)-q^4]-[(q-1)-q]$. Sparse retains model inference. These exploratory intervals are not adjusted for multiplicity.\end{minipage}
\end{table*}

\begin{table*}[!tbp]
    \centering
    \small
    \caption{\textbf{Every task and condition in the RoboMeter campaign.} Each row averages three seeds at 300K environment steps.}
    \label{tab:translation-tasks}
\begin{minipage}[t]{0.49\textwidth}
\centering
\setlength{\tabcolsep}{3pt}
\begin{tabular}{llrrr}
\toprule
Task & Condition & \shortstack{NAUC (\%)\\$\uparrow$} & \shortstack{Final (\%)\\$\uparrow$} & Updates \\
\midrule
T0 & Sparse (inference) & 50.38 & 95.33 & 78,698 \\
T0 & $q$ & 36.10 & 80.67 & 74,837 \\
T0 & $q-1$ & 50.88 & 82.67 & 75,107 \\
T0 & $q^4$ & 55.01 & 96.00 & 76,177 \\
T0 & $q^4-1$ & 57.64 & 86.00 & 79,560 \\
\midrule
T1 & Sparse (inference) & 32.26 & 58.67 & 75,367 \\
T1 & $q$ & 0.62 & 4.67 & 73,222 \\
T1 & $q-1$ & 26.86 & 73.33 & 73,490 \\
T1 & $q^4$ & 48.12 & 82.00 & 77,493 \\
T1 & $q^4-1$ & 53.04 & 90.67 & 76,018 \\
\bottomrule
\end{tabular}
\end{minipage}\hfill
\begin{minipage}[t]{0.49\textwidth}
\centering
\setlength{\tabcolsep}{3pt}
\begin{tabular}{llrrr}
\toprule
Task & Condition & \shortstack{NAUC (\%)\\$\uparrow$} & \shortstack{Final (\%)\\$\uparrow$} & Updates \\
\midrule
T3 & Sparse (inference) & 13.73 & 34.67 & 72,728 \\
T3 & $q$ & 47.70 & 87.33 & 73,891 \\
T3 & $q-1$ & 33.54 & 94.00 & 74,034 \\
T3 & $q^4$ & 49.41 & 96.67 & 77,583 \\
T3 & $q^4-1$ & 56.46 & 90.00 & 75,674 \\
\midrule
T6 & Sparse (inference) & 28.60 & 64.00 & 71,857 \\
T6 & $q$ & 24.18 & 64.00 & 70,162 \\
T6 & $q-1$ & 23.28 & 70.67 & 71,702 \\
T6 & $q^4$ & 48.42 & 88.67 & 75,521 \\
T6 & $q^4-1$ & 42.34 & 89.33 & 73,201 \\
\bottomrule
\end{tabular}
\end{minipage}

\end{table*}

\begin{figure*}[!tbp]
    \centering
    \includegraphics[width=\textwidth]{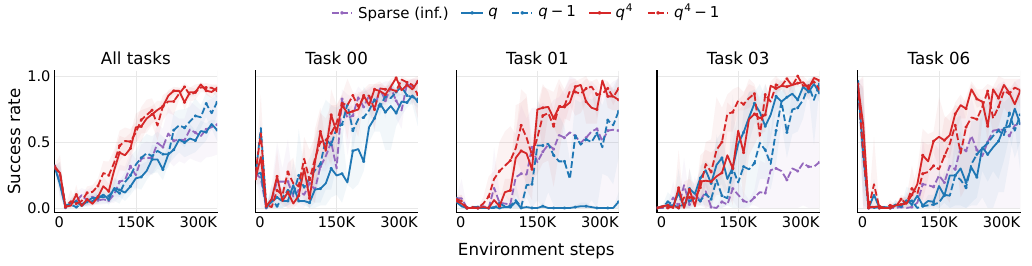}
    \caption{\textbf{Complete learning curves for the five-condition RoboMeter campaign.} The first panel averages four tasks. The others show each task. Lines average three training seeds, with pointwise 95\% bootstrap intervals. Sparse (inf.) retains reward-model inference.}
    \label{fig:translation-complete}
\end{figure*}

Pointwise curve bands use 20,000 paired seed resamples within fixed tasks, compared with 50,000 for scalar contrasts.

\subsection{Shaping-Weight Sensitivity}\label{nav:20}
\label{app:lambda-sensitivity}

\paragraph{Motivation.}
Within each reward model, changing the shaping weight leaves its predictions on the fixed offline inputs unchanged. These comparisons assess learning sensitivity to a reward-design choice that the evaluated offline scores leave unspecified. Equivalently, $\lambda F_q=F_{\lambda q}$ under the common terminal mask, and positive scaling preserves the temporal correlations and ordinal statistics considered here. We vary a single global weight within each model, complementing the task- and expression-specific reference-RMS calibration above.

\paragraph{Protocol and coverage.}
We test $\lambda=0.1$ and $0.3$ with $\Phi=q$ for both models on all ten Object tasks and seeds 7, 8, 9, 17, and 27, using the settings in Appendix B. We specified each weight before its batch. The $\lambda=1$ reference reuses 100 benchmark runs. Sparse, RynnValue, and Event2Reward also reuse their Object runs.

All 200 additional runs reached 300K steps with 31 independent 50-episode evaluations. Infrastructure retries retained every task--seed pair without selection on outcomes, including one run with a shutdown exception after evaluation.

\paragraph{Summary and paired comparisons.}
Tables~\ref{tab:lambda-summary} and~\ref{tab:lambda-contrasts} report results and paired differences using 20,000 fixed-task bootstrap draws (random seed 20261119, Appendix A). The asynchronous runs share an interaction budget but differ in realized learner updates, which are reported alongside the outcomes.

At $\lambda=0.1$, mean NAUC is 38.75\% for RoboMeter and 41.17\% for Robo-Dopamine. At $\lambda=0.3$, it is 40.90\% and 45.61\%, respectively, compared with 35.73\% and 41.00\% at $\lambda=1$. RoboMeter's $\lambda=0.3$ versus $\lambda=1$ contrast is $+5.17$ points in NAUC, with interval $[2.01,8.31]$, and $+6.84$ points in final success, with interval $[0.68,13.20]$. The corresponding Robo-Dopamine contrasts are $+4.62$ and $+5.64$ points, with intervals $[-0.53,9.72]$ and $[-0.32,11.88]$. Thus, the observed means vary with the weight despite unchanged offline scores, with differing uncertainty across the contrasts. This analysis measures sensitivity on the evaluated tasks and does not select a weight for a new task.

Robo-Dopamine at $\lambda=0.3$ has observed means close to RynnValue. Its paired differences from RynnValue are $-0.33$ points in NAUC and $-1.80$ points in final success, with intervals $[-5.05,4.54]$ and $[-7.20,2.92]$. The intervals include zero and do not establish equivalence. All reference conditions retain their original potentials and weights. This weight comparison covers Object and the stated weights, with no Spatial or Goal sweep.

\begin{table}[!tbp]
\centering
\caption{\textbf{Shaping-weight sensitivity on LIBERO-Object.} Ten tasks, five seeds, and 300K environment steps per condition. The four $\lambda=0.1/0.3$ RoboMeter and Robo-Dopamine conditions contribute 200 additional runs. Other rows reuse accepted runs. Updates are the mean recorded learner count; the asynchronous protocol does not equalize this count.}
\label{tab:lambda-summary}
\begingroup\fontsize{9}{11}\selectfont
\setlength{\tabcolsep}{4pt}\renewcommand{\arraystretch}{1.15}
\begin{tabular}{llrrr}
\toprule
Model & $\lambda$ & NAUC (\%) & \shortstack{Final success\\(\%)} & \shortstack{Mean\\updates} \\
\midrule
RoboMeter & 0.1 & 38.75 & 70.12 & 73,574 \\
RoboMeter & 0.3 & 40.90 & 76.52 & 74,332 \\
RoboMeter & 1 & 35.73 & 69.68 & 74,059 \\
\midrule
Robo-Dopamine & 0.1 & 41.17 & 74.08 & 154,993 \\
Robo-Dopamine & 0.3 & 45.61 & 80.84 & 156,451 \\
Robo-Dopamine & 1 & 41.00 & 75.20 & 160,905 \\
\midrule
Sparse & --- & 34.40 & 61.48 & 72,694 \\
RynnValue & 0.1 & 45.94 & 82.64 & 73,996 \\
Event2Reward & 1 & 46.02 & 83.84 & --- \\
\bottomrule
\end{tabular}
\endgroup
\end{table}

\begin{table*}[!tbp]
\centering
\caption{\textbf{Paired contrasts for shaping-weight sensitivity.} Differences in percentage points with 95\% percentile intervals from 20,000 paired seed resamples within ten fixed tasks (random seed 20261119). Intervals are descriptive and unadjusted; the comparisons are assembled after all runs completed. RM, RD, RV, and E2R denote the four reward models.}
\label{tab:lambda-contrasts}
\begingroup\fontsize{9}{11}\selectfont
\setlength{\tabcolsep}{4pt}\renewcommand{\arraystretch}{1.15}
\begin{tabular}{lrrrr}
\toprule
Contrast & $\Delta$NAUC & 95\% interval & $\Delta$Success & 95\% interval \\
\midrule
RM ($\lambda=0.1$) $-$ RM ($\lambda=1$) & $+3.03$ & $[-2.03, +8.17]$ & $+0.44$ & $[-7.92, +8.92]$ \\
RM ($\lambda=0.3$) $-$ RM ($\lambda=1$) & $+5.17$ & $[+2.01, +8.31]$ & $+6.84$ & $[+0.68, +13.20]$ \\
RD ($\lambda=0.1$) $-$ RD ($\lambda=1$) & $+0.18$ & $[-5.75, +5.75]$ & $-1.12$ & $[-10.92, +7.96]$ \\
RD ($\lambda=0.3$) $-$ RD ($\lambda=1$) & $+4.62$ & $[-0.53, +9.72]$ & $+5.64$ & $[-0.32, +11.88]$ \\
RD ($\lambda=0.1$) $-$ RM ($\lambda=0.1$) & $+2.42$ & $[-3.77, +8.43]$ & $+3.96$ & $[-6.00, +13.40]$ \\
RD ($\lambda=0.3$) $-$ RM ($\lambda=0.3$) & $+4.71$ & $[+0.08, +9.05]$ & $+4.32$ & $[-2.28, +10.80]$ \\
RD ($\lambda=1$) $-$ RM ($\lambda=1$) & $+5.27$ & $[+0.41, +10.21]$ & $+5.52$ & $[-2.28, +13.52]$ \\
RD ($\lambda=0.3$) $-$ RV ($\lambda=0.1$) & $-0.33$ & $[-5.05, +4.54]$ & $-1.80$ & $[-7.20, +2.92]$ \\
RD ($\lambda=0.3$) $-$ E2R ($\lambda=1$) & $-0.41$ & $[-4.18, +3.27]$ & $-3.00$ & $[-7.20, +0.72]$ \\
\bottomrule
\end{tabular}
\endgroup
\end{table*}

\paragraph{Complete results and curves.}
Table~\ref{tab:lambda-all-tasks} reports every task, including low-success Object~4. Figure~\ref{fig:lambda-learning-summary} averages all ten tasks. Figures~\ref{fig:lambda-complete-rm} and~\ref{fig:lambda-complete-rd} show their individual curves. Pointwise intervals use 20,000 paired seed resamples within fixed tasks (random seed 20261104).

\begin{table*}[!tbp]
\centering
\caption{\textbf{Complete task-level shaping-weight results.} Mean $\pm$ sample standard deviation over five seeds, in percent. The $\lambda=1$ columns reuse the corresponding Object benchmark runs.}
\label{tab:lambda-all-tasks}
\begingroup\fontsize{9}{11}\selectfont
\setlength{\tabcolsep}{5pt}\renewcommand{\arraystretch}{1.15}
\begin{tabular}{lrrrrrr}
\toprule
 & \multicolumn{3}{c}{NAUC $\uparrow$} & \multicolumn{3}{c}{Final success $\uparrow$} \\
\cmidrule(lr){2-4}\cmidrule(lr){5-7}
Task & $\lambda=0.1$ & $\lambda=0.3$ & $\lambda=1$ & $\lambda=0.1$ & $\lambda=0.3$ & $\lambda=1$ \\
\midrule
\multicolumn{7}{l}{\textbf{RoboMeter}} \\
Object 0 & $57.05 \pm 5.86$ & $55.68 \pm 7.99$ & $52.89 \pm 4.73$ & $80.80 \pm 11.54$ & $91.60 \pm 6.99$ & $77.20 \pm 8.32$ \\
Object 1 & $32.03 \pm 24.13$ & $33.67 \pm 16.28$ & $24.61 \pm 15.71$ & $69.20 \pm 39.71$ & $88.80 \pm 11.63$ & $70.40 \pm 31.67$ \\
Object 2 & $14.03 \pm 18.42$ & $25.79 \pm 27.13$ & $17.33 \pm 16.33$ & $38.40 \pm 52.58$ & $52.40 \pm 44.17$ & $67.20 \pm 40.76$ \\
Object 3 & $28.27 \pm 26.19$ & $41.41 \pm 13.11$ & $26.39 \pm 14.16$ & $68.00 \pm 41.09$ & $95.60 \pm 7.67$ & $64.40 \pm 37.61$ \\
Object 4 & $0.08 \pm 0.11$ & $0.09 \pm 0.06$ & $0.04 \pm 0.04$ & $0.40 \pm 0.89$ & $0.00 \pm 0.00$ & $0.00 \pm 0.00$ \\
Object 5 & $35.93 \pm 21.50$ & $46.29 \pm 9.32$ & $39.34 \pm 9.79$ & $80.80 \pm 22.83$ & $90.80 \pm 9.44$ & $89.60 \pm 5.90$ \\
Object 6 & $46.49 \pm 12.47$ & $41.13 \pm 21.92$ & $32.65 \pm 24.32$ & $89.20 \pm 12.46$ & $75.20 \pm 42.25$ & $58.80 \pm 38.56$ \\
Object 7 & $63.39 \pm 4.80$ & $65.37 \pm 3.31$ & $65.85 \pm 3.56$ & $90.40 \pm 13.81$ & $88.80 \pm 15.40$ & $89.60 \pm 10.90$ \\
Object 8 & $45.08 \pm 11.19$ & $36.47 \pm 12.35$ & $33.65 \pm 5.30$ & $88.00 \pm 11.75$ & $86.00 \pm 10.49$ & $82.80 \pm 8.67$ \\
Object 9 & $65.19 \pm 4.47$ & $63.09 \pm 2.45$ & $64.52 \pm 4.70$ & $96.00 \pm 4.00$ & $96.00 \pm 4.69$ & $96.80 \pm 2.28$ \\
\midrule
\multicolumn{7}{l}{\textbf{Robo-Dopamine}} \\
Object 0 & $38.18 \pm 24.88$ & $56.11 \pm 7.20$ & $54.07 \pm 13.72$ & $75.60 \pm 42.90$ & $90.40 \pm 7.54$ & $94.40 \pm 4.10$ \\
Object 1 & $34.12 \pm 12.66$ & $47.85 \pm 17.66$ & $42.30 \pm 13.08$ & $91.60 \pm 11.35$ & $85.60 \pm 23.55$ & $90.40 \pm 10.90$ \\
Object 2 & $37.65 \pm 22.19$ & $29.81 \pm 21.82$ & $34.82 \pm 14.41$ & $72.40 \pm 36.81$ & $79.20 \pm 32.39$ & $94.00 \pm 7.35$ \\
Object 3 & $44.42 \pm 12.30$ & $44.87 \pm 15.62$ & $45.53 \pm 10.08$ & $86.00 \pm 15.75$ & $91.60 \pm 11.26$ & $83.60 \pm 10.14$ \\
Object 4 & $0.21 \pm 0.30$ & $0.24 \pm 0.24$ & $0.14 \pm 0.15$ & $0.00 \pm 0.00$ & $0.80 \pm 1.10$ & $0.40 \pm 0.89$ \\
Object 5 & $46.03 \pm 24.13$ & $54.46 \pm 11.58$ & $55.57 \pm 8.88$ & $80.40 \pm 37.16$ & $97.20 \pm 3.03$ & $95.60 \pm 3.58$ \\
Object 6 & $32.05 \pm 26.29$ & $33.09 \pm 26.13$ & $22.21 \pm 26.46$ & $56.40 \pm 46.40$ & $69.20 \pm 40.01$ & $40.40 \pm 48.15$ \\
Object 7 & $70.58 \pm 3.67$ & $75.39 \pm 3.00$ & $67.03 \pm 2.87$ & $96.40 \pm 6.99$ & $99.60 \pm 0.89$ & $93.60 \pm 5.18$ \\
Object 8 & $34.62 \pm 18.89$ & $40.19 \pm 16.27$ & $22.41 \pm 19.49$ & $89.20 \pm 16.77$ & $97.60 \pm 3.29$ & $64.80 \pm 41.05$ \\
Object 9 & $73.87 \pm 6.04$ & $74.09 \pm 3.44$ & $65.88 \pm 12.15$ & $92.80 \pm 6.72$ & $97.20 \pm 1.10$ & $94.80 \pm 3.63$ \\
\bottomrule
\end{tabular}
\endgroup
\end{table*}

\begin{figure*}[!tbp]
    \centering
    \includegraphics[width=\textwidth]{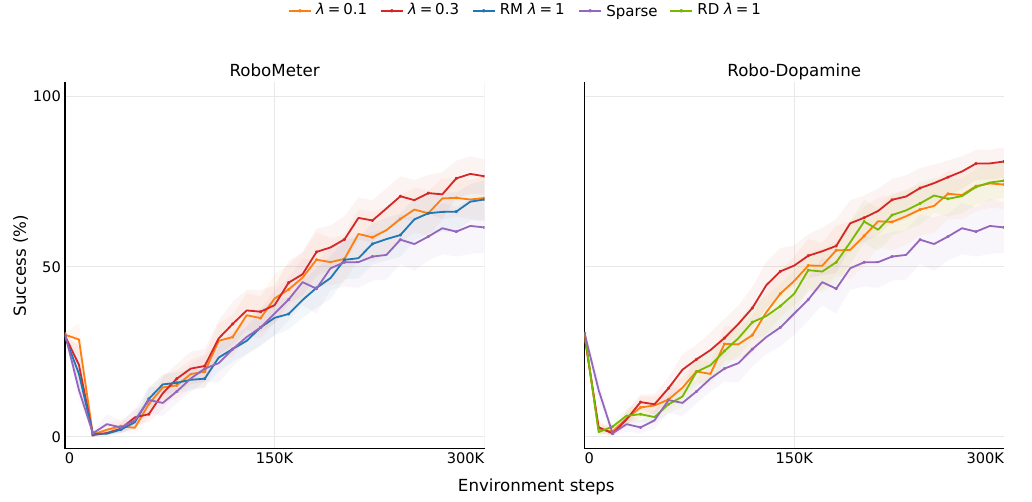}
    \caption{\textbf{Shaping-weight sensitivity averaged over all ten Object tasks.} Each model is evaluated at three weights. Sparse is the same reused benchmark reference in both panels. Curves show independent evaluation success, averaged over five seeds within tasks and then equally across tasks, with pointwise 95\% bootstrap intervals.}
    \label{fig:lambda-learning-summary}
\end{figure*}

\begin{figure*}[!tbp]
    \centering
    \includegraphics[width=\textwidth]{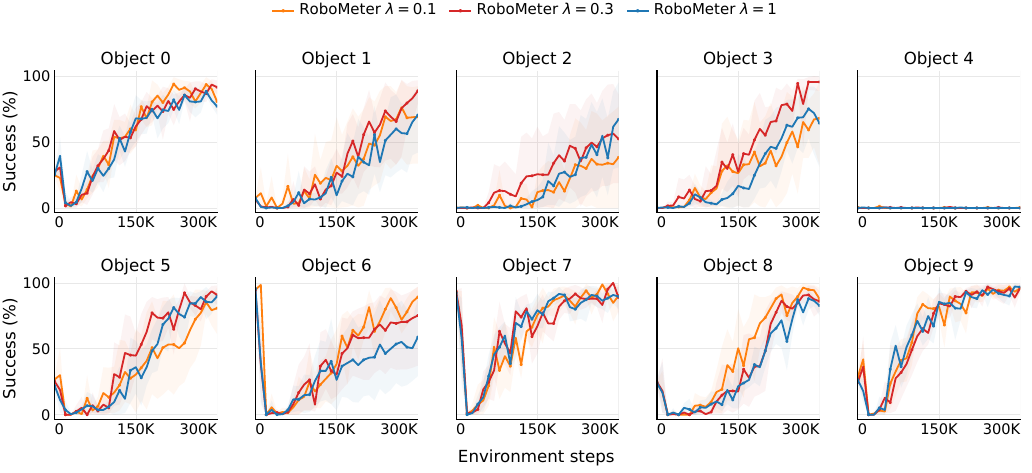}
    \caption{\textbf{Complete RoboMeter shaping-weight curves.} All ten Object tasks, three weights, five seeds, and 31 independent evaluation nodes. Shading gives pointwise 95\% bootstrap intervals.}
    \label{fig:lambda-complete-rm}
\end{figure*}

\begin{figure*}[!tbp]
    \centering
    \includegraphics[width=\textwidth]{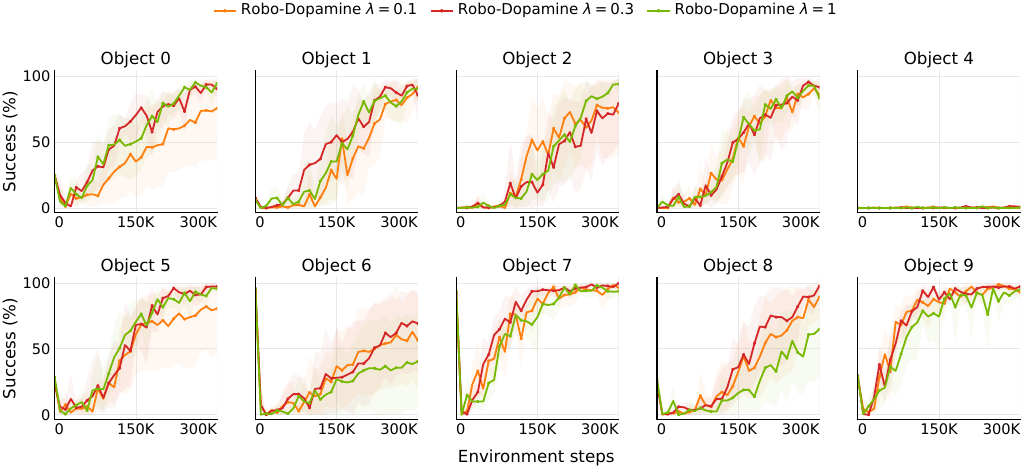}
    \caption{\textbf{Complete Robo-Dopamine shaping-weight curves.} All ten Object tasks, three weights, five seeds, and 31 independent evaluation nodes. Shading gives pointwise 95\% bootstrap intervals.}
    \label{fig:lambda-complete-rd}
\end{figure*}

\subsection{Geometric Intervention Outside a Reference Envelope}\label{nav:21}
\label{app:geometry-details}

\subsubsection{Construction and Offline Coverage}

This separate RoboMeter campaign tests an intervention that is invisible on a finite construction set but can change rewards elsewhere. For each Object task, the first ten successful source episodes in ascending episode-index order define an axis-aligned envelope of end-effector positions. Its coordinate-wise extrema are expanded by 0.02 m. The next ten successful episodes are held out from envelope construction. Let $\ell_t,u_t$ be the expanded bounds for task $t$, and $x$ the end-effector position. The gate is
\begin{equation}
    g_t(x)=\operatorname{clip}_{[0,1]}\!\left(
    \frac{\max_j\{\ell_{t,j}-x_j,\;x_j-u_{t,j}\}}{0.05\,\mathrm{m}}
    \right).
\end{equation}
Thus $g_t=0$ inside the envelope and increases with the largest coordinate-wise excursion outside it. The three potentials are $q$, $q+0.25g_t$, and $q-0.25g_t$, with no additional clipping. The implementation returns $q$ exactly when the gate is zero. This intervention accesses robot state and is not a globally rank-preserving transformation of the visual score. Being outside the envelope is not an annotation of failure.

The offline check contains 200 successful trajectories and 5,844 queries: 2,948 queries on 100 construction trajectories and 2,896 on 100 held-out trajectories. A single cached RoboMeter prediction at each query supplies all three potentials. All construction queries have $g=0$, making their predictions and temporal metrics identical by construction. Only 13 held-out queries activate the gate. This sparse activation characterizes the offline check set. It neither estimates visitation during learning nor establishes why an online difference is weak or strong. This envelope protocol selects episodes by index, whereas the common-video evaluation in Section~\ref{app:offline-details} uses hash ordering.

\subsubsection{Learning Results and Prespecified Tests}

The three potentials use ten tasks and seeds 7--11 (150 runs) with the LIBERO training and evaluation budgets in Appendix A. The initial evaluation uses the initialized full residual policy. Evaluation noise is keyed by task, seed, checkpoint, initial state, and decision index, independently of training randomness. Paired comparisons use only runs from this campaign.

Mean NAUC is 34.00\%, 36.09\%, and 31.73\% for $q$, $q+0.25g$, and $q-0.25g$, respectively (Table~\ref{tab:geometry-summary}). The $+$ versus $-$ difference is $+4.36$ pp [$-0.79$, 9.37]. Relative to $q$, the differences are $+2.10$ pp [$-2.18$, 6.38] and $-2.27$ pp [$-5.52$, 1.16]. Final success is 73.20\%, 69.00\%, and 64.60\%, respectively. Tables~\ref{tab:geometry-tests} and~\ref{tab:geometry-tasks}, together with Figure~\ref{fig:geometry-complete}, retain all planned comparisons and tasks.

Before outcomes, the three arms were assigned to execution slots and order within each task--seed block using a frozen randomized queue. The prespecified test family contains a three-arm task-profile omnibus and all three pairwise suite-mean NAUC contrasts. The omnibus statistic averages, over tasks, the summed squared deviations of arm means from each task's three-arm mean. We use 99,999 within-block label permutations for the omnibus and paired label swaps for each contrast, with a Monte Carlo plus-one correction. Holm correction controls the four-test family at 0.05. No test rejects after correction. This does not establish equivalence, and the prespecified five-point practical reporting threshold is not a power guarantee.

Descriptive intervals use 20,000 paired seed resamples within the ten fixed tasks. Leaving out one task at a time gives $+$ versus $-$ differences of 3.09--5.04 points. Hardware variation, infrastructure retries, and runtime changes limit the exchangeability assumption underlying permutation inference. The analysis includes 150 completed runs. Four superseded attempts had unresolved cleanup status.

\begin{table}[!tbp]
    \centering
    \small
    \caption{\textbf{The 150-run geometric intervention.} Each condition averages ten tasks and five seeds; updates are mean learner-update counts.}
    \label{tab:geometry-summary}
    \begin{tabular}{lrrr}
        \toprule
        Potential & NAUC (\%) $\uparrow$ & Final (\%) $\uparrow$ & Updates \\
        \midrule
        $q$ & 34.00 & 73.20 & 72,981 \\
        $q+0.25g$ & 36.09 & 69.00 & 73,190 \\
        $q-0.25g$ & 31.73 & 64.60 & 72,811 \\
        \bottomrule
    \end{tabular}

\end{table}

\begin{table*}[!tbp]
    \centering
    \small
    \caption{\textbf{All four prespecified tests for the geometric intervention.} Pairwise NAUC differences (pp) have descriptive unadjusted 95\% intervals; Holm correction covers all four tests.}
    \label{tab:geometry-tests}
    \begin{tabular}{lrrr}
        \toprule
        Test & $\Delta$ NAUC & Raw $p$ & Holm $p$ \\
        \midrule
        Three-arm task-profile omnibus & --- & 0.92523 & 0.92523 \\
        $(q+0.25g)-(q-0.25g)$ & $+4.36\;[-0.79,\,9.37]$ & 0.11522 & 0.46088 \\
        $(q+0.25g)-q$ & $+2.10\;[-2.18,\,6.38]$ & 0.37105 & 0.74210 \\
        $(q-0.25g)-q$ & $-2.27\;[-5.52,\,1.16]$ & 0.20822 & 0.62466 \\
        \bottomrule
    \end{tabular}

\end{table*}

\begin{table}[!tbp]
    \centering
    \small
    \caption{\textbf{All ten tasks in the geometric intervention.} NAUC and final success are percentages, averaged over five seeds; $+$ and $-$ denote $q+0.25g$ and $q-0.25g$.}
    \label{tab:geometry-tasks}
    \setlength{\tabcolsep}{4pt}
    \begin{tabular}{lrrrrrr}
        \toprule
        & \multicolumn{3}{c}{NAUC} & \multicolumn{3}{c}{Final} \\
        \cmidrule(lr){2-4}\cmidrule(lr){5-7}
Task & $q$ & $+$ & $-$ & $q$ & $+$ & $-$ \\
        \midrule
        T0 & 49.21 & 50.00 & 48.83 & 93.20 & 92.40 & 89.60 \\
        T1 & 12.37 & 18.01 & 8.90 & 60.00 & 33.60 & 25.20 \\
        T2 & 19.71 & 30.47 & 14.65 & 54.80 & 77.20 & 37.20 \\
        T3 & 33.49 & 37.77 & 36.75 & 89.20 & 91.60 & 84.40 \\
        T4 & 0.15 & 0.07 & 0.09 & 0.00 & 0.80 & 0.00 \\
        T5 & 45.42 & 48.29 & 39.92 & 91.20 & 91.20 & 90.40 \\
        T6 & 32.15 & 22.97 & 24.71 & 85.20 & 46.40 & 50.80 \\
        T7 & 61.10 & 60.98 & 57.79 & 90.80 & 86.80 & 90.80 \\
        T8 & 25.97 & 30.58 & 24.91 & 71.20 & 76.40 & 80.00 \\
        T9 & 60.41 & 61.80 & 60.77 & 96.40 & 93.60 & 97.60 \\
        \bottomrule
    \end{tabular}

\end{table}

\begin{figure*}[!tbp]
    \centering
    \includegraphics[width=\textwidth]{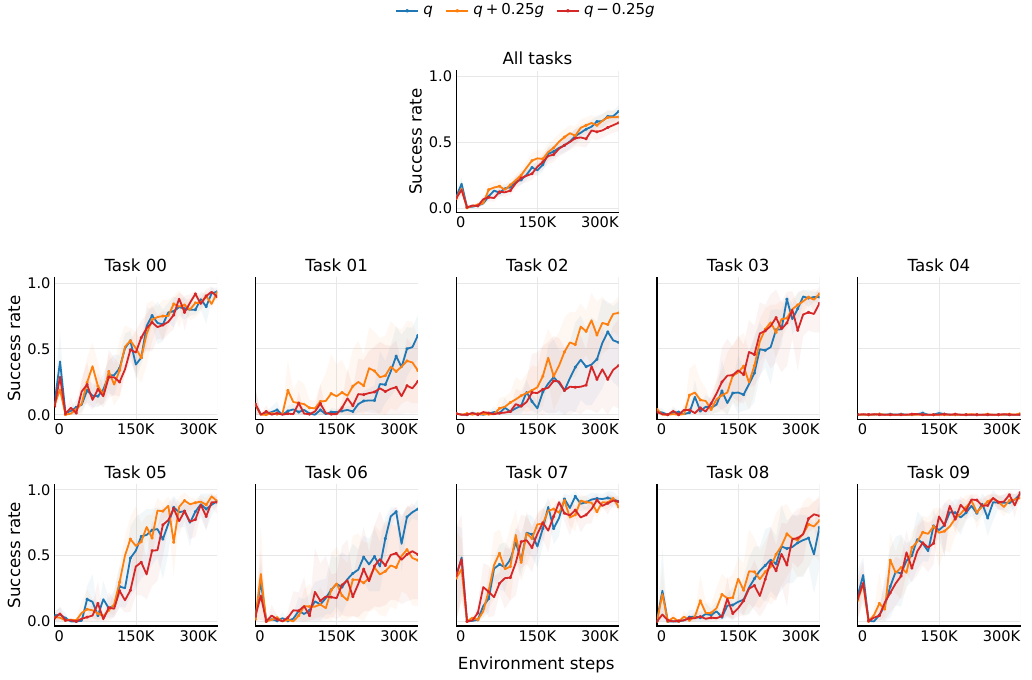}
    \caption{\textbf{Complete learning curves for the geometric intervention.} The first panel averages ten tasks. The remaining panels show every task. Lines average five training seeds, with pointwise 95\% bootstrap intervals.}
    \label{fig:geometry-complete}
\end{figure*}

Pointwise curve bands use the same fixed-task resampling without multiplicity adjustment.

\section{Reward Selection by Offline Scores}\label{nav:22}
\label{app:selection-details}

Section~\ref{sec:offline-selection} compares four candidates on Object and three across all 30 tasks. We also report two earlier comparisons with different candidate sets.

\subsection{Four-Candidate Object Comparison}\label{nav:23}

On ten Object tasks we compare RoboMeter, Robo-Dopamine, Event2Reward, RynnValue, and the Sparse reference. Each has five training seeds (7, 8, 9, 17, and 27), giving 250 runs. RoboMeter, Robo-Dopamine, and Sparse reuse the original benchmark runs. Each selection rule uses the independent evaluations of its chosen candidates.

\subsubsection{Shared Offline Pool}

The starting offline pool is the Object subset of the 30-task archive described in the two-candidate extension below: 200 demonstrations and 184 attempts, including 100 successes and 84 failures. Restoring 15,938 missing frame positions supplies consecutive recorded-frame histories while preserving every original cached main-camera pixel and query point. RoboMeter and Robo-Dopamine retain their original scoring timelines and predictions. As in the original selection analysis, the recording's first frame and source-frame indices are not independently verified simulator reset observations and absolute environment steps. The historical image sources and resolutions are retained.

The primary offline pool excludes trajectories overlapping the released Event2Reward checkpoint's recorded data sources or task-goal inputs. We match attempts by trajectory identity and demonstrations by their complete float32 action sequences. This identifies 38 overlapping trajectories, comprising 21 demonstrations and 17 failed attempts. Three of these demonstrations also supply task-goal images. We additionally exclude 52 demonstrations whose source mappings remain unresolved. The retained pool contains 127 demonstrations and 167 attempts, with 100 successes and 67 failures. Each task has 6--16 demonstrations and both attempt outcomes, and all four candidates use the same subset. This check covers the recorded Object data and goal inputs. It does not establish absence from general pretraining. The filtering rules were fixed before the additional offline scoring, after the learning results were available.

RynnValue uses the four-frame causal prefix and negative remaining-time prediction in Appendix A. The four candidates share 294 trajectories and 3,734 query positions each. VOC and Pearson average over successful demonstrations, omitting undefined correlations. Trajectory-quality $\tau_a$ uses endpoint scores from successful and failed attempts.

\subsubsection{Selection Rules and Learning Outcomes}

Each rule chooses the highest task-level VOC, Pearson, or $\tau_a$. An exact tie splits weight equally across the tied candidates' measured learning outcomes. Uniform selection averages all four outcomes within each task and seed. Sparse is an external reference.

VOC and Pearson make identical choices, selecting Robo-Dopamine on nine tasks and Event2Reward on one. They never select RoboMeter or RynnValue. The $\tau_a$ rule assigns effective task weights of $13/3$, $1/2$, $4/3$, and $23/6$ to RoboMeter, Robo-Dopamine, Event2Reward, and RynnValue, respectively. These weights sum to ten and include exact ties.

\begin{table*}[!tbp]
\centering\small
\caption{\textbf{Four-candidate offline scores and learning outcomes.} Means over ten Object tasks. NAUC and Success are percentages. Intervals are fixed-task paired-seed 95\% bootstrap intervals.}
\label{tab:selection-four-summary}
\setlength{\tabcolsep}{4pt}
\begin{tabular}{lrrrrrrr}
\toprule
Model & VOC & Pearson & $\tau_a$ & NAUC & 95\% CI & Success & 95\% CI \\
\midrule
RoboMeter & 0.9390 & 0.9364 & 0.8079 & 35.73 & [32.68, 38.69] & 69.68 & [63.40, 75.44] \\
Robo-Dopamine & 0.9935 & 0.9895 & 0.3417 & 41.00 & [37.54, 44.49] & 75.20 & [70.00, 80.32] \\
Event2Reward & 0.6394 & 0.6818 & 0.6433 & 46.02 & [43.83, 48.10] & 83.84 & [82.24, 85.36] \\
RynnValue & 0.7773 & 0.7775 & 0.6508 & 45.94 & [43.03, 48.65] & 82.64 & [79.76, 85.04] \\
\bottomrule
\end{tabular}
\end{table*}

\begin{table*}[!tbp]
\centering\small
\caption{\textbf{All Object task outcomes for the four-candidate comparison.} RM, RD, E2, and RV denote RoboMeter, Robo-Dopamine, Event2Reward, and RynnValue. Each entry averages five seeds and is a percentage. Task indices are zero-based.}
\label{tab:selection-four-tasks}
\setlength{\tabcolsep}{4pt}
\begin{tabular}{lrrrrrrrrrr}
\toprule
& \multicolumn{5}{c}{NAUC} & \multicolumn{5}{c}{Success} \\
\cmidrule(lr){2-6}\cmidrule(lr){7-11}
Task & Sparse & RM & RD & E2 & RV & Sparse & RM & RD & E2 & RV \\
\midrule
0 & 55.83 & 52.89 & 54.07 & 55.65 & 57.05 & 92.40 & 77.20 & 94.40 & 91.20 & 96.40 \\
1 & 11.39 & 24.61 & 42.30 & 43.46 & 49.29 & 19.60 & 70.40 & 90.40 & 88.80 & 95.20 \\
2 & 20.79 & 17.33 & 34.82 & 45.73 & 40.37 & 29.60 & 67.20 & 94.00 & 90.40 & 82.80 \\
3 & 29.59 & 26.39 & 45.53 & 38.65 & 38.65 & 68.00 & 64.40 & 83.60 & 96.00 & 85.20 \\
4 & 0.08 & 0.04 & 0.14 & 1.43 & 0.29 & 0.00 & 0.00 & 0.40 & 2.40 & 0.80 \\
5 & 35.41 & 39.34 & 55.57 & 52.13 & 55.60 & 76.40 & 89.60 & 95.60 & 97.20 & 96.00 \\
6 & 19.10 & 32.65 & 22.21 & 43.96 & 37.44 & 49.60 & 58.80 & 40.40 & 90.00 & 83.60 \\
7 & 61.36 & 65.85 & 67.03 & 66.55 & 66.35 & 98.80 & 89.60 & 93.60 & 88.80 & 95.20 \\
8 & 48.37 & 33.65 & 22.41 & 48.03 & 49.16 & 85.60 & 82.80 & 64.80 & 98.40 & 97.20 \\
9 & 62.06 & 64.52 & 65.88 & 64.63 & 65.20 & 94.80 & 96.80 & 94.80 & 95.20 & 94.00 \\
\bottomrule
\end{tabular}
\end{table*}

\begin{table}[!tbp]
\centering\small
\caption{\textbf{Task-level outcomes of four-candidate selection.} NAUC and Success are percentages. Tied choices contribute the equal-weight mean of their candidate outcomes.}
\label{tab:selection-four-rules}
\setlength{\tabcolsep}{4pt}
\begin{tabular}{lrrrrrr}
\toprule
& \multicolumn{2}{c}{VOC} & \multicolumn{2}{c}{Pearson} & \multicolumn{2}{c}{$\tau_a$} \\
Task & NAUC & Success & NAUC & Success & NAUC & Success \\
\midrule
0 & 54.07 & 94.40 & 54.07 & 94.40 & 52.89 & 77.20 \\
1 & 42.30 & 90.40 & 42.30 & 90.40 & 42.88 & 89.60 \\
2 & 34.82 & 94.00 & 34.82 & 94.00 & 43.05 & 86.60 \\
3 & 45.53 & 83.60 & 45.53 & 83.60 & 34.56 & 81.87 \\
4 & 0.14 & 0.40 & 0.14 & 0.40 & 0.04 & 0.00 \\
5 & 55.57 & 95.60 & 55.57 & 95.60 & 55.60 & 96.00 \\
6 & 22.21 & 40.40 & 22.21 & 40.40 & 32.65 & 58.80 \\
7 & 67.03 & 93.60 & 67.03 & 93.60 & 66.35 & 95.20 \\
8 & 22.41 & 64.80 & 22.41 & 64.80 & 33.65 & 82.80 \\
9 & 64.63 & 95.20 & 64.63 & 95.20 & 65.20 & 94.00 \\
\bottomrule
\end{tabular}
\end{table}

VOC/Pearson selection yields 40.87\% NAUC and 75.24\% Success. Selection by $\tau_a$ yields 42.69\% and 76.21\%, compared with 42.17\% and 77.84\% for uniform random selection. Table~\ref{tab:selection-four-tasks} retains every task, and Table~\ref{tab:selection-four-rules} reports the resulting task-level utility for each rule. The separate mean of the largest observed task-level outcomes is 48.07\% NAUC and 86.16\% Success. This hindsight reference chooses the maximum separately for each outcome and is optimistic because selection and evaluation use the same observed means.

\subsubsection{Uncertainty and Pool Sensitivity}

We use 20,000 paired seed bootstrap draws within fixed tasks (random seed 20261116, Appendix A), holding offline choices fixed. Table~\ref{tab:selection-four-contrasts} compares each rule with the fixed conditions and with uniform selection. For both rules, the NAUC and final-success intervals relative to uniform selection include zero.

\begin{table*}[!tbp]
\centering\small
\caption{\textbf{Four-candidate selection contrasts.} Differences subtract each reference from the selection rule, in percentage points. Offline choices remain fixed in the paired-seed bootstrap.}
\label{tab:selection-four-contrasts}
\setlength{\tabcolsep}{4pt}
\begin{tabular}{llrrrr}
\toprule
Rule & Reference & $\Delta$NAUC & 95\% CI & $\Delta$Success & 95\% CI \\
\midrule
VOC & RoboMeter & 5.14 & [0.42, 9.95] & 5.56 & [-2.28, 13.64] \\
VOC & Robo-Dopamine & -0.13 & [-1.27, 1.46] & 0.04 & [-0.44, 0.52] \\
VOC & Event2Reward & -5.15 & [-9.36, -0.92] & -8.60 & [-14.00, -3.28] \\
VOC & RynnValue & -5.07 & [-9.14, -0.59] & -7.40 & [-13.32, -1.32] \\
VOC & Sparse & 6.47 & [1.40, 11.63] & 13.76 & [3.44, 24.24] \\
VOC & Uniform random & -1.30 & [-4.11, 1.57] & -2.60 & [-6.82, 1.57] \\
Pearson & RoboMeter & 5.14 & [0.42, 9.95] & 5.56 & [-2.28, 13.64] \\
Pearson & Robo-Dopamine & -0.13 & [-1.27, 1.46] & 0.04 & [-0.44, 0.52] \\
Pearson & Event2Reward & -5.15 & [-9.36, -0.92] & -8.60 & [-14.00, -3.28] \\
Pearson & RynnValue & -5.07 & [-9.14, -0.59] & -7.40 & [-13.32, -1.32] \\
Pearson & Sparse & 6.47 & [1.40, 11.63] & 13.76 & [3.44, 24.24] \\
Pearson & Uniform random & -1.30 & [-4.11, 1.57] & -2.60 & [-6.82, 1.57] \\
$\tau_a$ & RoboMeter & 6.96 & [4.64, 9.30] & 6.53 & [2.05, 11.40] \\
$\tau_a$ & Robo-Dopamine & 1.69 & [-2.63, 5.82] & 1.01 & [-5.56, 7.29] \\
$\tau_a$ & Event2Reward & -3.33 & [-6.81, 0.13] & -7.63 & [-11.49, -4.01] \\
$\tau_a$ & RynnValue & -3.25 & [-6.84, 0.40] & -6.43 & [-10.91, -2.10] \\
$\tau_a$ & Sparse & 8.29 & [3.64, 12.76] & 14.73 & [6.51, 22.71] \\
$\tau_a$ & Uniform random & 0.52 & [-1.78, 2.67] & -1.63 & [-4.88, 1.32] \\
\bottomrule
\end{tabular}
\end{table*}

\begin{table*}[!tbp]
\centering\small
\caption{\textbf{Four-candidate sensitivity to the offline pool.} Effective task weights share exact ties equally. The same learning outcomes are used for all pools.}
\label{tab:selection-four-pools}
\setlength{\tabcolsep}{4pt}
\begin{tabular}{lrllrr}
\toprule
Pool & Traj. & Rule & RM/RD/E2/RV & NAUC & Success \\
\midrule
Full archive & 384 & VOC & 0.00/10.00/0.00/0.00 & 41.00 & 75.20 \\
Full archive & 384 & Pearson & 0.00/9.00/1.00/0.00 & 40.87 & 75.24 \\
Full archive & 384 & $\tau_a$ & 4.00/0.50/2.00/3.50 & 43.10 & 77.62 \\
Known overlaps excluded & 346 & VOC & 0.00/10.00/0.00/0.00 & 41.00 & 75.20 \\
Known overlaps excluded & 346 & Pearson & 0.00/9.00/1.00/0.00 & 40.87 & 75.24 \\
Known overlaps excluded & 346 & $\tau_a$ & 4.33/0.50/1.33/3.83 & 42.69 & 76.21 \\
Primary subset & 294 & VOC & 0.00/9.00/1.00/0.00 & 40.87 & 75.24 \\
Primary subset & 294 & Pearson & 0.00/9.00/1.00/0.00 & 40.87 & 75.24 \\
Primary subset & 294 & $\tau_a$ & 4.33/0.50/1.33/3.83 & 42.69 & 76.21 \\
\bottomrule
\end{tabular}
\end{table*}

Table~\ref{tab:selection-four-pools} compares the full archived pool, the pool excluding known source overlaps, and the primary pool that also excludes unresolved mappings. It holds learning outcomes fixed and varies only the offline inputs used for selection. The analyses are retrospective comparisons on the evaluated tasks.

\subsubsection{Main-Text Training Curves}

Figure~\ref{fig:selection-examples} illustrates training behavior on two Object tasks. On Object~8, VOC/Pearson selects Robo-Dopamine (22.41\% independent-evaluation NAUC) and $\tau_a$ selects RoboMeter (33.65\%). Sparse reaches 48.37\%, Event2Reward 48.03\%, and RynnValue 49.16\%.

\subsection{Three-Candidate Extension across 30 Tasks}\label{nav:24}
\label{app:selection-rv30}

Across Spatial, Object, and Goal, the candidate set comprises RoboMeter, Robo-Dopamine, and RynnValue. We reuse all 450 visual-reward runs from the 600-run benchmark in Appendix B. Its 150 Sparse runs provide the external reference.

\paragraph{Shared offline inputs.}
All three candidates share 600 demonstrations and 577 historical attempts, with RoboMeter and Robo-Dopamine predictions reused from the two-candidate analysis below. Object, Goal, and Spatial contribute 384, 396, and 397 trajectories (4,872, 4,948, and 4,956 queries per model). VOC and Pearson use demonstrations. Endpoint $\tau_a$ uses attempts, with both outcomes on every task. This full historical pool differs from the filtered Object pool above, and the two candidate sets have different uniform-selection references.

Object choices were recorded before formal RynnValue learning. Goal and Spatial choices were recorded before completed RynnValue outcomes were available, with some Goal runs in progress and Spatial runs not yet started. Earlier benchmark results and short engineering checks were already available. The comparison therefore evaluates selection on the stated tasks, without constituting validation on unseen tasks.

\paragraph{Choices and observed utility.}
Table~\ref{tab:selection-thirty-tasks} gives all task-level VOC and $\tau_a$ scores. VOC and Pearson select Robo-Dopamine on every task. The $\tau_a$ rule assigns effective task weights of 15.5, 6, and 8.5 to RoboMeter, Robo-Dopamine, and RynnValue. The half weights arise from an exact tie on Goal~2. Uniform random selection weights each candidate by $1/3$ within every task.

Across all 30 tasks, VOC/Pearson yields 38.06\% NAUC and 63.24\% final success, and $\tau_a$ yields 38.70\% and 66.80\%. The random reference yields 39.58\% and 68.12\%; fixed RynnValue yields 44.67\% and 77.28\%. Table~\ref{tab:selection-rv30-summary} also retains the suite-specific results. Figure~\ref{fig:selection-thirty-contrasts} shows the corresponding paired contrasts without treating the three suites as independent training repetitions.

\paragraph{Uncertainty.}
For each suite and all 30 tasks, uncertainty uses 20,000 fixed-task paired seed bootstrap draws (random seed 20261119), conditional on the offline choices. Across all tasks, VOC/Pearson minus uniform selection has intervals of $[-3.11,0.06]$ points for NAUC and $[-7.67,-2.02]$ for final success. The corresponding $\tau_a$ intervals are $[-2.35,0.54]$ and $[-4.20,1.43]$.

Across all tasks, VOC/Pearson has lower final success than uniform selection. The remaining intervals span zero. At the suite level, both VOC/Pearson intervals are negative on Goal, as is the $\tau_a$ NAUC interval on Spatial (Figure~\ref{fig:selection-thirty-contrasts}).

\begin{table*}[!tbp]
\centering
\caption{\textbf{Three-candidate selection across LIBERO suites.} Task weights list RM/RD/RV. NAUC and success are percentages; contrasts against uniform random selection are percentage points with descriptive 95\% paired-seed bootstrap intervals. All tasks and five seeds per task are retained; choices are fixed during resampling.}
\label{tab:selection-rv30-summary}
\begingroup\fontsize{8}{10}\selectfont
\setlength{\tabcolsep}{3pt}\renewcommand{\arraystretch}{1.15}
\begin{tabular}{llcrrrr}
\toprule
Range & Rule & Task weights & NAUC & Success & $\Delta$NAUC [95\% interval] & $\Delta$Success [95\% interval] \\
\midrule
Spatial & VOC/Pearson & 0/10/0 & 31.11 & 54.16 & $+0.77$ $[-1.86, +3.56]$ & $-3.99$ $[-10.17, +2.60]$ \\
 & $\tau_a$ & 6/2/2 & 27.16 & 55.20 & $-3.17$ $[-5.80, -0.51]$ & $-2.95$ $[-9.27, +3.35]$ \\
\midrule
Object & VOC/Pearson & 0/10/0 & 41.00 & 75.20 & $+0.11$ $[-2.57, +2.81]$ & $-0.64$ $[-4.53, +3.27]$ \\
 & $\tau_a$ & 5/1/4 & 41.54 & 74.16 & $+0.66$ $[-2.14, +3.29]$ & $-1.68$ $[-5.96, +2.39]$ \\
\midrule
Goal & VOC/Pearson & 0/10/0 & 42.07 & 60.36 & $-5.45$ $[-8.23, -2.68]$ & $-10.00$ $[-13.89, -5.97]$ \\
 & $\tau_a$ & 4.5/3/2.5 & 47.39 & 71.04 & $-0.13$ $[-2.22, +1.95]$ & $+0.68$ $[-2.72, +3.93]$ \\
\midrule
All & VOC/Pearson & 0/30/0 & 38.06 & 63.24 & $-1.52$ $[-3.11, +0.06]$ & $-4.88$ $[-7.67, -2.02]$ \\
 & $\tau_a$ & 15.5/6/8.5 & 38.70 & 66.80 & $-0.88$ $[-2.35, +0.54]$ & $-1.32$ $[-4.20, +1.43]$ \\
\bottomrule
\end{tabular}
\endgroup
\end{table*}

\begin{table}[!tbp]
\centering
\caption{\textbf{Offline scores and selections for the three-candidate 30-task extension.} VOC/Pearson selects RD on every task. The last column gives the $\tau_a$ choice; RM/RV denotes equal weights on an exact tie. RM, RD, and RV denote RoboMeter, Robo-Dopamine, and RynnValue. Corresponding learning outcomes appear in Table~\ref{tab:voc450-all-tasks}.}
\label{tab:selection-thirty-tasks}
\begingroup\fontsize{9}{11}\selectfont
\setlength{\tabcolsep}{2pt}\renewcommand{\arraystretch}{1.02}
\begin{tabular}{lrrrrrrl}
\toprule
 & \multicolumn{3}{c}{VOC $\uparrow$} & \multicolumn{3}{c}{$\tau_a\uparrow$} & \\
\cmidrule(lr){2-4}\cmidrule(lr){5-7}
Task & RM & RD & RV & RM & RD & RV & \shortstack{$\tau_a$\\choice} \\
\midrule
\multicolumn{8}{l}{\textit{Spatial}} \\
0 & 0.9464 & 0.9853 & 0.8909 & 0.4800 & 0.3200 & 0.2400 & RM \\
1 & 0.9448 & 0.9796 & 0.9099 & 0.3600 & 0.4000 & 0.3400 & RD \\
2 & 0.9566 & 0.9796 & 0.8579 & 0.3600 & -0.1100 & 0.2200 & RM \\
3 & 0.9518 & 0.9759 & 0.8366 & 0.5200 & 0.2200 & -0.4000 & RM \\
4 & 0.9579 & 0.9901 & 0.8711 & 0.7600 & 0.7800 & 0.8600 & RV \\
5 & 0.8678 & 0.9889 & 0.7846 & 0.0600 & -0.2200 & -0.3800 & RM \\
6 & 0.9678 & 0.9883 & 0.9394 & 0.0000 & -0.1429 & -0.1714 & RM \\
7 & 0.8671 & 0.9861 & 0.6627 & 0.1800 & 0.1000 & 0.3000 & RV \\
8 & 0.9451 & 0.9857 & 0.8919 & -0.7800 & -0.6200 & -0.8200 & RD \\
9 & 0.9664 & 0.9925 & 0.8385 & 0.8800 & 0.5800 & 0.4600 & RM \\
\midrule
\multicolumn{8}{l}{\textit{Object}} \\
0 & 0.9562 & 0.9950 & 0.9012 & 0.7200 & 0.5400 & 0.4800 & RM \\
1 & 0.9785 & 0.9960 & 0.7876 & 0.9200 & 1.0000 & 0.9600 & RD \\
2 & 0.9892 & 0.9927 & 0.8976 & 0.9500 & -0.5000 & 1.0000 & RV \\
3 & 0.9641 & 0.9922 & 0.8387 & 0.9800 & -0.0700 & 0.8200 & RM \\
4 & 0.9830 & 0.9930 & 0.9584 & 0.7400 & 0.5100 & 0.6000 & RM \\
5 & 0.9819 & 0.9944 & 0.9216 & 0.8600 & 0.5000 & 1.0000 & RV \\
6 & 0.9769 & 0.9950 & 0.5167 & 0.9143 & 0.4429 & 0.4571 & RM \\
7 & 0.9694 & 0.9952 & 0.6564 & 0.8500 & 0.5250 & 0.9000 & RV \\
8 & 0.6477 & 0.9896 & 0.2979 & 0.5556 & 0.5222 & -0.8667 & RM \\
9 & 0.9822 & 0.9930 & 0.9671 & 0.6400 & 0.1000 & 1.0000 & RV \\
\midrule
\multicolumn{8}{l}{\textit{Goal}} \\
0 & 0.9645 & 0.9921 & 0.9707 & -0.4000 & 0.5000 & 0.3000 & RD \\
1 & 0.9371 & 0.9968 & 0.9660 & 0.6400 & 0.1300 & 0.4200 & RM \\
2 & 0.9744 & 0.9862 & 0.7683 & 1.0000 & 0.6900 & 1.0000 & RM/RV \\
3 & 0.6046 & 0.9860 & 0.1816 & 0.9600 & 1.0000 & 0.6400 & RD \\
4 & 0.9598 & 0.9946 & 0.9219 & 1.0000 & 0.3800 & 0.7000 & RM \\
5 & 0.8314 & 0.9669 & 0.8454 & 0.8400 & 0.5200 & 0.2600 & RM \\
6 & 0.9024 & 0.9801 & 0.8997 & 0.1000 & 0.5300 & 0.5400 & RV \\
7 & 0.9086 & 0.9898 & 0.9461 & 0.9000 & 0.2833 & 0.2333 & RM \\
8 & 0.9368 & 0.9926 & 0.9146 & -0.5800 & -0.6600 & -0.4800 & RV \\
9 & 0.9260 & 0.9830 & 0.6010 & 0.2600 & 0.6200 & -0.3600 & RD \\
\bottomrule
\end{tabular}
\endgroup
\end{table}

\begin{figure*}[!tbp]
    \centering
    \includegraphics[width=\textwidth]{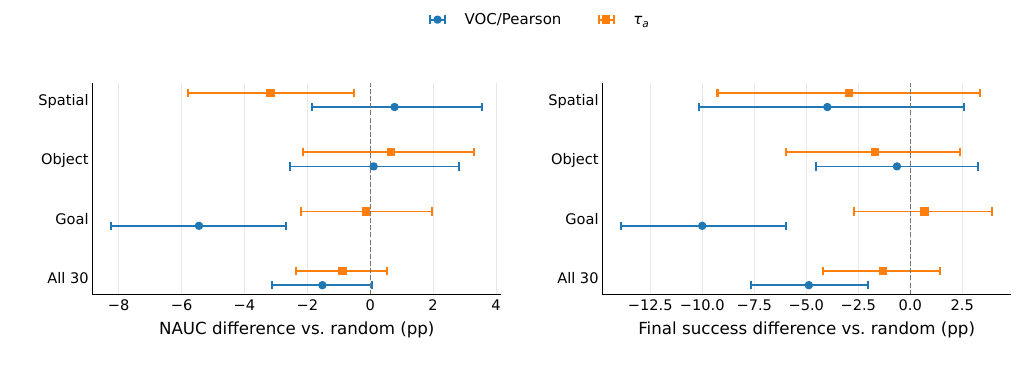}
    \caption{\textbf{Three-candidate selection contrasts across LIBERO suites.} Points show the mean difference from uniform random selection among RoboMeter, Robo-Dopamine, and RynnValue; bars are descriptive 95\% paired-seed bootstrap intervals within fixed tasks. Positive values favor the selection rule. ``All 30'' averages all tasks equally. Offline choices remain fixed during resampling.}
    \label{fig:selection-thirty-contrasts}
\end{figure*}

\subsection{Two-Candidate Extension across 30 Tasks}\label{nav:25}

This earlier comparison restricts the 30-task candidate set to RoboMeter and Robo-Dopamine.

\subsubsection{Offline Inputs for the Thirty-Task Analysis}

The 1,177 trajectories comprise 20 successful demonstrations per task (600 total) and up to ten successful and ten failed historical $\pi_0$ rollouts per task (577 total). Deterministic hash selection excluded local demonstration episode 0 and used neither model scores nor learning outcomes. A later 900-trajectory $\pi_{0.5}$ association pool is separate.

Candidates share query positions and retain their benchmark checkpoints, model-specific inputs (Appendix A), and predictions clipped to $[0,1]$. Source demonstrations (128 pixels) and historical videos (224 pixels) are resized with padding to 224 pixels. Their initial frames are unverified as simulator resets, and the images differ from the online renderings.

Over the 600 demonstrations, mean VOC is 0.9249 for RoboMeter and 0.9885 for Robo-Dopamine. On Tasks~1--4 of Figure~\ref{fig:voc450-representative}, Robo-Dopamine's VOC is 0.9960, 0.9944, 0.9898, and 0.9896, respectively.

All 30 tasks contain both outcomes, so converting endpoint AUROC to $\tau_a$ by Equation~\ref{eq:quality-tau-auc} preserves every choice.

The auxiliary early-AUROC rule averages the defined AUROCs at source frames 50, 100, and 150. Each time point uses only available trajectories and requires both outcomes. All tasks have one to three defined time points per model. The contributing trajectories can change across time, and frame indices need not represent equal physical durations across videos.

VOC, $\tau_a$, and early AUROC select the higher feature, with no ties here. Time MAE selects the smaller mean absolute deviation from normalized source time and agrees with VOC on all 30 tasks. All rules were fixed without fitting thresholds to learning outcomes. Sparse remains an external reference.

\subsubsection{Thirty-Task Selection Results}

\begin{table}[!tbp]
    \centering
    \caption{\textbf{Thirty-task selection between RoboMeter and Robo-Dopamine.} Independent evaluation results averaged over 30 tasks and five training seeds. Success is measured at 300K steps. RM/RD denotes RoboMeter/Robo-Dopamine. Task counts indicate model choices.}
    \label{tab:selection-thirty-summary}
    \begingroup\fontsize{9}{11}\selectfont
    \setlength{\tabcolsep}{3pt}\renewcommand{\arraystretch}{1.18}
    \begin{tabular}{lccc}
        \toprule
        Reward choice & \shortstack{Tasks\\RM/RD} & NAUC (\%) $\uparrow$ & \shortstack{Success@300K\\(\%) $\uparrow$} \\
        \midrule
        Sparse & --- & 39.68 & 60.63 \\
        Fixed RM & 30/0 & 36.01 & 63.83 \\
        Fixed RD & 0/30 & 38.06 & 63.24 \\
        \midrule
        VOC & 0/30 & 38.06 & 63.24 \\
        $\tau_a$ & 22/8 & 36.82 & 64.59 \\
        \bottomrule
    \end{tabular}
    \endgroup
\end{table}

VOC always selects Robo-Dopamine (38.06\% NAUC, versus 36.01\% for RoboMeter). The $\tau_a$ rule selects RoboMeter on 22 tasks and Robo-Dopamine on eight, yielding 36.82\% NAUC and 64.59\% final success (Table~\ref{tab:selection-thirty-summary}). Its paired intervals relative to either model span zero for both outcomes, as do those for VOC versus RoboMeter. Sparse has the highest mean NAUC at 39.68\%.

\subsubsection{Offline Preferences and Learning Outcomes}

In Figure~\ref{fig:selection-preferences}, opposite signs identify tasks where the model preferred offline has lower mean NAUC. The two-candidate $\tau_a$ differences are twice the corresponding AUROC differences.

\begin{figure*}[!tbp]
    \centering
    \includegraphics[width=93mm]{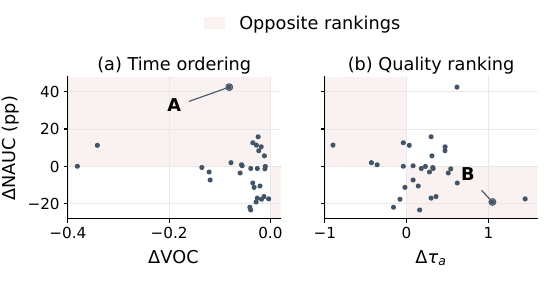}
    \caption{\textbf{Offline preferences and learning outcomes across all 30 tasks.} Each point shows RoboMeter minus Robo-Dopamine. NAUC averages five training seeds. Shaded regions indicate opposite rankings. A and B correspond to the examples in Figure~\ref{fig:selection-thirty-examples}.}
    \label{fig:selection-preferences}
\end{figure*}

Table~\ref{tab:selection-disagreement} counts disagreements with the observed mean for each outcome. One final-success tie contributes no disagreement. No NAUC means are tied.

Table~\ref{tab:selection-thresholds} varies the minimum absolute five-seed mean NAUC gap $\delta$ after observing outcomes. At $\delta=5$ points, $\tau_a$ agrees with the higher mean on nine of 19 tasks and disagrees on ten. All 30 tasks enter the primary analysis. These descriptive counts do not establish equivalence to random selection.

We chose Examples A (Goal~7, turn on the stove) and B (Object~3, pick up the bbq sauce and place it in the basket) after observing opposite types of disagreement. Table~\ref{tab:selection-examples} gives their offline scores and independent evaluations. The NAUC ordering holds across all five paired seeds in both examples. The final-success ordering holds in five seeds for A and four for B. The largest observed $\tau_a$ loss is 23.42 points on Spatial~0.

\begin{figure}[!tbp]
    \centering
    \includegraphics[width=\linewidth]{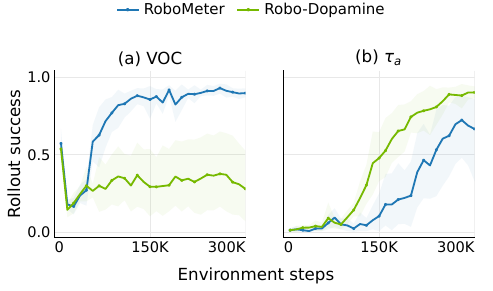}
    \caption{\textbf{Training behavior in two-candidate selection examples.} Mean training rollout success over five seeds in 10K-step intervals. Shading shows pointwise 95\% bootstrap intervals. Offline metrics favor Robo-Dopamine in (a) and RoboMeter in (b). NAUC and final success come from separate checkpoint evaluations. Panel (a) revisits Task~3 in Figure~\ref{fig:voc450-representative} and compares the two visual reward models.}
    \label{fig:selection-thirty-examples}
\end{figure}

Figure~\ref{fig:selection-thirty-examples} shows training success in 10K-step windows (Appendix A). The 30 windows are plotted at their right edges, with pointwise intervals from 20,000 paired seed resamples per task (random seed 20261104). Table~\ref{tab:selection-examples} reports the separate checkpoint evaluations.

Taking the higher observed five-seed mean NAUC per task gives a hindsight reference of 42.09\%, 4.03 points above VOC and 5.27 above $\tau_a$. Selecting and evaluating the maximum on the same noisy candidate means biases this reference upward.

\subsubsection{Learning Outcomes and Uncertainty}

The two candidates cover 60 model--task combinations with paired seeds 7, 8, 9, 17, and 27 from the original 450-run benchmark.

Primary intervals use 20,000 paired seed draws within fixed tasks (random seed 20261106, Appendix A). The sensitivity analysis draws ten tasks per suite and then five paired seeds per sampled task, both with replacement (10,000 draws, random seed 202610072). Both schemes share draws across rules and hold offline choices fixed. Intervals describe learning uncertainty on this benchmark.

Table~\ref{tab:selection-tasks} gives all task-level differences. Tables~\ref{tab:selection-nauc} and~\ref{tab:selection-final} give fixed-task intervals for all rules, including time MAE and early AUROC. Table~\ref{tab:selection-sensitivity} gives the task-and-seed sensitivity intervals.

\begin{table}[!tbp]
    \centering
    \small
    \caption{\textbf{All task-level offline and learning differences.} Each entry is RoboMeter minus Robo-Dopamine. Learning differences are in pp; success is evaluated at 300K steps.}
    \label{tab:selection-tasks}
    \setlength{\tabcolsep}{2.8pt}
    \begin{tabular}{lrrrrr}
        \toprule
        Task & VOC & $\tau_a$ & \shortstack{Early\\AUROC} & NAUC & \shortstack{Success\\@300K} \\
        \midrule
        Goal 0 & $-0.0276$ & $-0.9000$ & $-0.1433$ & $+11.33$ & $+22.00$ \\
        Goal 1 & $-0.0597$ & $+0.5100$ & $-0.1800$ & $-3.61$ & $-4.80$ \\
        Goal 2 & $-0.0119$ & $+0.3100$ & $-0.0450$ & $+5.60$ & $+27.60$ \\
        Goal 3 & $-0.3814$ & $-0.0400$ & $-0.0467$ & $+0.01$ & $+0.00$ \\
        Goal 4 & $-0.0348$ & $+0.6200$ & $-0.1925$ & $-8.96$ & $-1.60$ \\
        Goal 5 & $-0.1354$ & $+0.3200$ & $+0.0261$ & $-0.66$ & $+4.80$ \\
        Goal 6 & $-0.0778$ & $-0.4300$ & $-0.0650$ & $+1.94$ & $+5.20$ \\
        Goal 7 & $-0.0812$ & $+0.6167$ & $-0.2417$ & $+42.45$ & $+55.60$ \\
        Goal 8 & $-0.0558$ & $+0.0800$ & $-0.3300$ & $+0.28$ & $+2.80$ \\
        Goal 9 & $-0.0570$ & $-0.3600$ & $-0.0400$ & $+0.81$ & $-3.60$ \\
        \midrule
        Object 0 & $-0.0388$ & $+0.1800$ & $+0.0383$ & $-1.17$ & $-17.20$ \\
        Object 1 & $-0.0175$ & $-0.0800$ & $-0.0500$ & $-17.69$ & $-20.00$ \\
        Object 2 & $-0.0034$ & $+1.4500$ & $+0.1500$ & $-17.49$ & $-26.80$ \\
        Object 3 & $-0.0281$ & $+1.0500$ & $+0.0050$ & $-19.13$ & $-19.20$ \\
        Object 4 & $-0.0100$ & $+0.2300$ & $-0.1394$ & $-0.10$ & $-0.40$ \\
        Object 5 & $-0.0126$ & $+0.3600$ & $-0.0233$ & $-16.23$ & $-6.00$ \\
        Object 6 & $-0.0181$ & $+0.4714$ & $-0.0762$ & $+10.45$ & $+18.40$ \\
        Object 7 & $-0.0258$ & $+0.3250$ & $+0.0792$ & $-1.18$ & $-4.00$ \\
        Object 8 & $-0.3418$ & $+0.0333$ & $-0.0974$ & $+11.23$ & $+18.00$ \\
        Object 9 & $-0.0108$ & $+0.5400$ & $-0.0850$ & $-1.36$ & $+2.00$ \\
        \midrule
        Spatial 0 & $-0.0389$ & $+0.1600$ & $+0.2050$ & $-23.42$ & $-38.40$ \\
        Spatial 1 & $-0.0347$ & $-0.0400$ & $+0.0475$ & $+12.61$ & $+19.60$ \\
        Spatial 2 & $-0.0230$ & $+0.4700$ & $-0.0800$ & $+8.35$ & $+11.20$ \\
        Spatial 3 & $-0.0241$ & $+0.3000$ & $+0.1700$ & $+15.82$ & $+42.00$ \\
        Spatial 4 & $-0.0322$ & $-0.0200$ & $-0.0300$ & $-11.31$ & $-39.20$ \\
        Spatial 5 & $-0.1211$ & $+0.2800$ & $-0.1300$ & $-3.08$ & $+20.00$ \\
        Spatial 6 & $-0.0206$ & $+0.1429$ & $-0.0456$ & $-10.58$ & $+0.40$ \\
        Spatial 7 & $-0.1190$ & $+0.0800$ & $-0.0317$ & $-7.36$ & $-18.00$ \\
        Spatial 8 & $-0.0406$ & $-0.1600$ & $+0.0125$ & $-21.96$ & $-6.80$ \\
        Spatial 9 & $-0.0260$ & $+0.3000$ & $-0.0525$ & $-17.07$ & $-26.00$ \\
        \bottomrule
    \end{tabular}
\end{table}

\begin{table*}[!tbp]
    \centering
    \small
    \caption{\textbf{Examples of opposite offline and learning preferences.} Learning outcomes are means over five training seeds; success is evaluated at 300K steps.}
    \label{tab:selection-examples}
    \begin{tabular}{llrrrr}
        \toprule
        Example & Model & VOC & $\tau_a$ & NAUC (\%) & Success@300K (\%) \\
        \midrule
        A & RoboMeter & 0.9086 & 0.9000 & 72.35 & 84.80 \\
        A & Robo-Dopamine & 0.9898 & 0.2833 & 29.90 & 29.20 \\
        \midrule
        B & RoboMeter & 0.9641 & 0.9800 & 26.39 & 64.40 \\
        B & Robo-Dopamine & 0.9922 & -0.0700 & 45.53 & 83.60 \\
        \bottomrule
    \end{tabular}
\end{table*}

\begin{table}[!tbp]
    \centering
    \small
    \caption{\textbf{Tasks where the selected model has lower mean learning performance.} Counts compare five-seed means, not significance tests.}
    \label{tab:selection-disagreement}
    \begin{tabular}{lcc}
        \toprule
        Criterion & NAUC & Success@300K \\
        \midrule
        VOC & 12/30 & 14/30 \\
        $\tau_a$ & 20/30 & 14/30 \\
        \bottomrule
    \end{tabular}
\end{table}

\begin{table}[!tbp]
    \centering
    \small
    \caption{\textbf{Descriptive ordering counts at illustrative NAUC-gap thresholds.} Retain tasks whose absolute difference between the candidates\textquotesingle{} five-seed mean NAUC exceeds $\delta$ pp. These post-hoc thresholds are not significance or equivalence criteria. Counts compare selected models with observed task means.}
    \label{tab:selection-thresholds}
    \begin{tabular}{rrrrrr}
        \toprule
        & & \multicolumn{2}{c}{VOC} & \multicolumn{2}{c}{$\tau_a$} \\
        \cmidrule(lr){3-4}\cmidrule(lr){5-6}
        $\delta$ (pp) & Tasks & Agree & Disagree & Agree & Disagree \\
        \midrule
        0 & 30 & 18 & 12 & 10 & 20 \\
        1 & 25 & 16 & 9 & 9 & 16 \\
        2 & 21 & 13 & 8 & 9 & 12 \\
        5 & 19 & 11 & 8 & 9 & 10 \\
        10 & 15 & 9 & 6 & 7 & 8 \\
        \bottomrule
    \end{tabular}
\end{table}

\begin{table*}[!tbp]
    \centering
    \small
    \caption{\textbf{NAUC for all selection rules.} Differences (pp) include descriptive 95\% intervals from paired seed resampling within fixed tasks; offline choices are held fixed.}
    \label{tab:selection-nauc}
    \begin{tabular}{lcrrr}
        \toprule
        Rule & RM/RD tasks & NAUC (\%) $\uparrow$ & $\Delta$ vs. fixed RM & $\Delta$ vs. fixed RD \\
        \midrule
        Fixed Sparse & --- & 39.68 & $+3.67\;[0.99,\,6.34]$ & $+1.62\;[-1.12,\,4.37]$ \\
        Fixed RoboMeter & 30/0 & 36.01 & --- & $-2.05\;[-4.81,\,0.76]$ \\
        Fixed Robo-Dopamine & 0/30 & 38.06 & $+2.05\;[-0.76,\,4.81]$ & --- \\
        \midrule
        VOC & 0/30 & 38.06 & $+2.05\;[-0.76,\,4.81]$ & $0.00$ \\
        Time MAE & 0/30 & 38.06 & $+2.05\;[-0.76,\,4.81]$ & $0.00$ \\
        $\tau_a$ & 22/8 & 36.82 & $+0.81\;[-0.50,\,2.12]$ & $-1.24\;[-3.64,\,1.21]$ \\
        Early AUROC & 9/21 & 36.17 & $+0.16\;[-2.23,\,2.49]$ & $-1.89\;[-3.41,\,-0.38]$ \\
        \bottomrule
    \end{tabular}
\end{table*}

\begin{table*}[!tbp]
    \centering
    \small
    \caption{\textbf{Final success for all selection rules.} Differences (pp) include descriptive 95\% intervals from paired seed resampling within fixed tasks; offline choices are held fixed.}
    \label{tab:selection-final}
    \begin{tabular}{lcrrr}
        \toprule
        Rule & RM/RD tasks & Final success (\%) $\uparrow$ & $\Delta$ vs. fixed RM & $\Delta$ vs. fixed RD \\
        \midrule
        Fixed Sparse & --- & 60.63 & $-3.20\;[-8.29,\,1.84]$ & $-2.61\;[-7.75,\,2.60]$ \\
        Fixed RoboMeter & 30/0 & 63.83 & --- & $+0.59\;[-4.61,\,5.68]$ \\
        Fixed Robo-Dopamine & 0/30 & 63.24 & $-0.59\;[-5.68,\,4.61]$ & --- \\
        \midrule
        VOC & 0/30 & 63.24 & $-0.59\;[-5.68,\,4.61]$ & $0.00$ \\
        Time MAE & 0/30 & 63.24 & $-0.59\;[-5.68,\,4.61]$ & $0.00$ \\
        $\tau_a$ & 22/8 & 64.59 & $+0.76\;[-1.52,\,3.09]$ & $+1.35\;[-3.35,\,5.93]$ \\
        Early AUROC & 9/21 & 61.71 & $-2.12\;[-6.49,\,2.24]$ & $-1.53\;[-4.44,\,1.19]$ \\
        \bottomrule
    \end{tabular}
\end{table*}

\begin{table*}[!tbp]
    \centering
    \small
    \caption{\textbf{Sensitivity to task composition.} Mean differences (pp) and descriptive 95\% intervals resample tasks within each suite and paired seeds within each sampled task. All frozen choices, including auxiliary rules, are retained.}
    \label{tab:selection-sensitivity}
    \begin{tabular}{llrr}
        \toprule
        Outcome & Rule & $\Delta$ vs. fixed RM & $\Delta$ vs. fixed RD \\
        \midrule
        NAUC & Fixed Sparse & $+3.67\;[-1.63,\,8.99]$ & $+1.62\;[-5.27,\,8.88]$ \\
         & Fixed RoboMeter & --- & $-2.05\;[-7.13,\,3.53]$ \\
         & Fixed Robo-Dopamine & $+2.05\;[-3.53,\,7.13]$ & --- \\
         & VOC & $+2.05\;[-3.53,\,7.13]$ & $0.00$ \\
         & Time MAE & $+2.05\;[-3.53,\,7.13]$ & $0.00$ \\
         & $\tau_a$ & $+0.81\;[-1.73,\,3.41]$ & $-1.24\;[-5.79,\,3.84]$ \\
         & Early AUROC & $+0.16\;[-4.37,\,4.25]$ & $-1.89\;[-5.31,\,1.26]$ \\
        \midrule
        Final success & Fixed Sparse & $-3.20\;[-12.52,\,6.05]$ & $-2.61\;[-15.31,\,10.17]$ \\
         & Fixed RoboMeter & --- & $+0.59\;[-8.07,\,9.51]$ \\
         & Fixed Robo-Dopamine & $-0.59\;[-9.51,\,8.07]$ & --- \\
         & VOC & $-0.59\;[-9.51,\,8.07]$ & $0.00$ \\
         & Time MAE & $-0.59\;[-9.51,\,8.07]$ & $0.00$ \\
         & $\tau_a$ & $+0.76\;[-3.19,\,5.12]$ & $+1.35\;[-6.44,\,9.57]$ \\
         & Early AUROC & $-2.12\;[-9.15,\,4.83]$ & $-1.53\;[-6.81,\,3.93]$ \\
        \bottomrule
    \end{tabular}
\end{table*}

\subsection{Three-Candidate Selection on Object}\label{nav:26}
\label{app:event2reward-selection}

This earlier Object comparison uses RoboMeter, Robo-Dopamine, and Event2Reward~\cite{nie2026event2reward}. It uses 200 runs on the same ten tasks and five seeds as the four-candidate comparison, including 50 with the released Event2Reward checkpoint and 150 existing RoboMeter, Robo-Dopamine, and Sparse runs. The overlapping runs are shared evidence.

\begin{table*}[!tbp]
\centering
\savebox{\VOCsummarybox}{\begin{minipage}[t]{0.43\textwidth}
    \centering
    \caption{\textbf{Complete fixed-condition and selection results on Object.} Mean independent-evaluation outcomes over ten tasks and five seeds. Offline choices use the same 294 trajectories for all candidates. Exact ties share selection weight equally.}
    \label{tab:selection-object-extension}
    \begingroup\fontsize{9}{11}\selectfont
    \setlength{\tabcolsep}{4pt}\renewcommand{\arraystretch}{1.18}
    \begin{tabular}{lcc}
        \toprule
        Reward choice & NAUC (\%) $\uparrow$ & \shortstack{Success@300K\\(\%) $\uparrow$} \\
        \midrule
        Sparse & 34.40 & 61.48 \\
        Fixed RoboMeter & 35.73 & 69.68 \\
        Fixed Robo-Dopamine & 41.00 & 75.20 \\
        Fixed Event2Reward & \textbf{46.02} & \textbf{83.84} \\
        \midrule
        VOC / Pearson & 40.87 & 75.24 \\
        $\tau_a$ & 41.02 & 75.34 \\
        \bottomrule
    \end{tabular}
    \endgroup

\end{minipage}}
\savebox{\VOCdetailbox}{\begin{minipage}[t]{0.55\textwidth}
\centering
\small
\caption{\textbf{Offline scores on the shared 294-trajectory subset.} RM, RD, and E2 denote RoboMeter, Robo-Dopamine, and Event2Reward. S/F counts successful and failed attempts.}
\label{tab:selection-object-metrics}
\setlength{\tabcolsep}{4pt}
\begin{tabular}{llrrrrrr}
\toprule
Task & Model & Demos & S/F & VOC & Pearson & AUROC & $\tau_a$ \\
\midrule
0 & RM & 10 & 10/8 & 0.9508 & 0.9558 & 0.9125 & 0.8250 \\
0 & RD & 10 & 10/8 & 0.9945 & 0.9927 & 0.7125 & 0.4250 \\
0 & E2 & 10 & 10/8 & 0.6619 & 0.6927 & 0.5125 & 0.0250 \\
1 & RM & 11 & 10/7 & 0.9812 & 0.9615 & 0.9429 & 0.8857 \\
1 & RD & 11 & 10/7 & 0.9968 & 0.9934 & 1.0000 & 1.0000 \\
1 & E2 & 11 & 10/7 & 0.5315 & 0.5953 & 1.0000 & 1.0000 \\
2 & RM & 16 & 10/4 & 0.9897 & 0.9702 & 0.9750 & 0.9500 \\
2 & RD & 16 & 10/4 & 0.9915 & 0.9883 & 0.2500 & -0.5000 \\
2 & E2 & 16 & 10/4 & 0.9761 & 0.9801 & 1.0000 & 1.0000 \\
3 & RM & 12 & 10/7 & 0.9704 & 0.9678 & 1.0000 & 1.0000 \\
3 & RD & 12 & 10/7 & 0.9904 & 0.9846 & 0.4143 & -0.1714 \\
3 & E2 & 12 & 10/7 & 0.6185 & 0.6751 & 1.0000 & 1.0000 \\
4 & RM & 16 & 10/8 & 0.9850 & 0.9684 & 0.8375 & 0.6750 \\
4 & RD & 16 & 10/8 & 0.9932 & 0.9886 & 0.6937 & 0.3875 \\
4 & E2 & 16 & 10/8 & 0.7380 & 0.7529 & 0.7500 & 0.5000 \\
5 & RM & 6 & 10/6 & 0.9806 & 0.9779 & 0.8833 & 0.7667 \\
5 & RD & 6 & 10/6 & 0.9954 & 0.9863 & 0.7500 & 0.5000 \\
5 & E2 & 6 & 10/6 & 0.4621 & 0.5690 & 0.8500 & 0.7000 \\
6 & RM & 12 & 10/7 & 0.9776 & 0.9578 & 0.9571 & 0.9143 \\
6 & RD & 12 & 10/7 & 0.9961 & 0.9934 & 0.7214 & 0.4429 \\
6 & E2 & 12 & 10/7 & 0.5987 & 0.6442 & 0.8571 & 0.7143 \\
7 & RM & 16 & 10/4 & 0.9700 & 0.9741 & 0.9250 & 0.8500 \\
7 & RD & 16 & 10/4 & 0.9957 & 0.9902 & 0.7625 & 0.5250 \\
7 & E2 & 16 & 10/4 & 0.6205 & 0.6321 & 0.7500 & 0.5000 \\
8 & RM & 14 & 10/9 & 0.5998 & 0.6659 & 0.7778 & 0.5556 \\
8 & RD & 14 & 10/9 & 0.9895 & 0.9905 & 0.7611 & 0.5222 \\
8 & E2 & 14 & 10/9 & 0.1934 & 0.2861 & 0.5111 & 0.0222 \\
9 & RM & 14 & 10/7 & 0.9852 & 0.9645 & 0.8286 & 0.6571 \\
9 & RD & 14 & 10/7 & 0.9915 & 0.9866 & 0.6429 & 0.2857 \\
9 & E2 & 14 & 10/7 & 0.9931 & 0.9905 & 0.9857 & 0.9714 \\
\bottomrule
\end{tabular}

\end{minipage}}
\savebox{\VOCchoicebox}{\begin{minipage}[t]{0.43\textwidth}
\centering
\small
\caption{\textbf{Task-level choices in the Object extension.} A slash indicates an exact tie with equal weights. Model abbreviations follow Table~\ref{tab:selection-object-metrics}.}
\label{tab:selection-object-choices}
\setlength{\tabcolsep}{4pt}
\begin{tabular}{llll}
\toprule
Task & VOC & Pearson & $\tau_a$ \\
\midrule
0 & RD & RD & RM \\
1 & RD & RD & RD/E2 \\
2 & RD & RD & E2 \\
3 & RD & RD & RM/E2 \\
4 & RD & RD & RM \\
5 & RD & RD & RM \\
6 & RD & RD & RM \\
7 & RD & RD & RM \\
8 & RD & RD & RM \\
9 & E2 & E2 & E2 \\
\bottomrule
\end{tabular}

\end{minipage}}
\begin{minipage}[t]{0.43\textwidth}
\vspace{0pt}
\usebox{\VOCsummarybox}\par\vspace{12pt}
\usebox{\VOCchoicebox}
\end{minipage}\hfill
\begin{minipage}[t]{0.55\textwidth}
\vspace{0pt}
\usebox{\VOCdetailbox}
\end{minipage}
\end{table*}

The three candidates use the same filtered 294-trajectory pool as the four-candidate comparison. Model interfaces and metric definitions follow Appendix A.

VOC and Pearson are defined for every primary demonstration. Under $\tau_a$, RoboMeter wins outright on six tasks and Event2Reward on two. Event2Reward ties with Robo-Dopamine on task 1 and with RoboMeter on task 3. Equal tie weights give effective task counts of 6.5, 0.5, and 3.0 for RoboMeter, Robo-Dopamine, and Event2Reward.

Mean VOC is 0.9390 for RoboMeter, 0.9935 for Robo-Dopamine, and 0.6394 for Event2Reward. This ordering differs from the mean NAUC ordering in Table~\ref{tab:selection-object-extension}.

Table~\ref{tab:selection-object-contrasts} gives contrasts with each fixed condition using the fixed-task paired bootstrap (20,000 draws, random seed 20261107). Offline choices are held fixed.

\begin{table*}[!tbp]
\centering
\small
\caption{\textbf{Selection minus fixed-condition utility on Object.} Differences are percentage points. Intervals resample paired seeds within ten fixed tasks and hold offline choices fixed.}
\label{tab:selection-object-contrasts}
\setlength{\tabcolsep}{4pt}
\begin{tabular}{llrrrr}
\toprule
Rule & Reference & $\Delta$NAUC & 95\% interval & $\Delta$Success & 95\% interval \\
\midrule
VOC / Pearson & RM & $+5.14$ & $[+0.52, +9.96]$ & $+5.56$ & $[-2.08, +13.72]$ \\
VOC / Pearson & RD & $-0.13$ & $[-1.27, +1.46]$ & $+0.04$ & $[-0.44, +0.52]$ \\
VOC / Pearson & E2 & $-5.15$ & $[-9.28, -0.91]$ & $-8.60$ & $[-13.96, -3.32]$ \\
VOC / Pearson & Sparse & $+6.47$ & $[+1.40, +11.66]$ & $+13.76$ & $[+3.40, +24.28]$ \\
$\tau_a$ & RM & $+5.29$ & $[+3.19, +7.41]$ & $+5.66$ & $[+2.26, +9.56]$ \\
$\tau_a$ & RD & $+0.02$ & $[-4.59, +4.45]$ & $+0.14$ & $[-6.68, +6.58]$ \\
$\tau_a$ & E2 & $-5.00$ & $[-8.22, -1.79]$ & $-8.50$ & $[-12.56, -4.64]$ \\
$\tau_a$ & Sparse & $+6.62$ & $[+1.43, +11.45]$ & $+13.86$ & $[+5.30, +22.02]$ \\
\bottomrule
\end{tabular}
\end{table*}

Uniform selection among the three candidates yields expected NAUC of 40.91\% and final success of 76.24\%. Table~\ref{tab:selection-object-random} subtracts this expectation in each paired draw. Both rules' intervals include zero for both outcomes. They quantify training-seed uncertainty in the expected difference.

\begin{table}[!tbp]
\centering\small
\caption{\textbf{Selection minus expected uniform-random utility on Object.} Differences are percentage points. Intervals resample paired seeds within ten fixed tasks and hold offline choices fixed. The reference averages the three candidates with equal weights on each task.}
\label{tab:selection-object-random}
\setlength{\tabcolsep}{4pt}
\begin{tabular}{llrr}
\toprule
Rule & Outcome & $\Delta$ (pp) & 95\% interval \\
\midrule
VOC / Pearson & NAUC & $-0.04$ & $[-2.75, +2.72]$ \\
VOC / Pearson & Success & $-1.00$ & $[-5.03, +3.13]$ \\
$\tau_a$ & NAUC & $+0.10$ & $[-2.22, +2.37]$ \\
$\tau_a$ & Success & $-0.90$ & $[-4.17, +2.17]$ \\
\bottomrule
\end{tabular}
\end{table}

The mean of the largest observed task-level NAUCs is 47.23\%, versus 46.02\% for fixed Event2Reward. This optimistic hindsight reference exceeds VOC by 6.36 points and $\tau_a$ by 6.21.

\paragraph{Earlier example contrasts.}
Table~\ref{tab:selection-object-example-seeds} gives the paired independent-evaluation differences for Object~8 (chocolate pudding) and Object~5 (tomato sauce). The main-text curves show training success for the expanded candidate set.

On Object~8, Event2Reward exceeds selected Robo-Dopamine by 25.61 points in mean NAUC (four positive pairs, $-3.53$ in seed 8) and wins four final-success pairs with one tie. On Object~5, Robo-Dopamine exceeds selected RoboMeter by 16.23 points in mean NAUC, winning all five NAUC pairs and four of five final-success pairs.

\begin{table}[!tbp]
\centering\small
\caption{\textbf{Paired learning differences for the Object examples.} On Object 8, differences subtract selected Robo-Dopamine from Event2Reward. On Object 5, differences subtract selected RoboMeter from Robo-Dopamine. Both outcomes are percentage-point differences from independent evaluations.}
\label{tab:selection-object-example-seeds}
\setlength{\tabcolsep}{4pt}
\begin{tabular}{rrrrr}
\toprule
& \multicolumn{2}{c}{Object 8} & \multicolumn{2}{c}{Object 5} \\
\cmidrule(lr){2-3}\cmidrule(lr){4-5}
Seed & $\Delta$NAUC & $\Delta$Success & $\Delta$NAUC & $\Delta$Success \\
\midrule
7 & +40.33 & +18.00 & +2.10 & +6.00 \\
8 & -3.53 & +0.00 & +36.90 & +10.00 \\
9 & +56.40 & +98.00 & +7.37 & -4.00 \\
17 & +24.83 & +48.00 & +10.53 & +12.00 \\
27 & +10.03 & +4.00 & +24.27 & +6.00 \\
\bottomrule
\end{tabular}
\end{table}

Across the full pool, the pool excluding known overlaps, and the primary subset, temporal choices change on one task and quality choices also vary. Both primary rules remain below fixed Event2Reward in mean NAUC and final success in every pool (Table~\ref{tab:selection-object-pools}).

\begin{table}[!tbp]
\centering
\small
\caption{\textbf{Sensitivity to the offline trajectory subset.} Columns RM/RD/E2 report effective task weights, with exact ties shared equally. All rows use the same accepted learning outcomes.}
\label{tab:selection-object-pools}
\setlength{\tabcolsep}{3pt}
\begin{tabular}{rrllrr}
\toprule
Traj. & Queries & Rule & RM/RD/E2 & \shortstack{NAUC\\(\%)} & \shortstack{Success\\(\%)} \\
\midrule
\multicolumn{6}{l}{\textit{Full archive}} \\
 384 & 4872 & VOC & 0/10/0 & 41.00 & 75.20 \\
384 & 4872 & Pearson & 0/9/1 & 40.87 & 75.24 \\
384 & 4872 & $\tau_a$ & 6/0.5/3.5 & 41.63 & 76.92 \\
\midrule
\multicolumn{6}{l}{\textit{Known overlaps excluded}} \\
 346 & 4378 & VOC & 0/10/0 & 41.00 & 75.20 \\
346 & 4378 & Pearson & 0/9/1 & 40.87 & 75.24 \\
346 & 4378 & $\tau_a$ & 6.5/0.5/3 & 41.02 & 75.34 \\
\midrule
\multicolumn{6}{l}{\textit{Primary subset}} \\
 294 & 3734 & VOC & 0/9/1 & 40.87 & 75.24 \\
294 & 3734 & Pearson & 0/9/1 & 40.87 & 75.24 \\
294 & 3734 & $\tau_a$ & 6.5/0.5/3 & 41.02 & 75.34 \\
\bottomrule
\end{tabular}
\end{table}

\section{Scores without Visual Input}\label{nav:27}
\label{app:protocol-details}

We test whether the public RoboMeter evaluator~\cite{robometer2026} can yield high temporal Pearson correlation for a predictor that always returns the same sequence.

\begin{table}[!tbp]
    \centering
    \small
    \caption{\textbf{Pearson under two score-extraction rules.} Query order selects the response element at the query index, while Last element always selects the final element. Scores are averaged over 30 successful trajectories. $\dagger$ Undefined correlation, recorded as zero by the evaluator.}
    \label{tab:protocol-control}
    \renewcommand{\arraystretch}{1.12}
    \begin{tabular*}{\linewidth}{@{\extracolsep{\fill}}lcc@{}}
        \toprule
        Scorer & Query order & Last element \\
        \midrule
        RoboMeter & 0.9117 & 0.8803 \\
        Constant sequence & $0^{\dagger}$ & $0^{\dagger}$ \\
        Fixed increasing sequence & 0.9525 & $0^{\dagger}$ \\
        \bottomrule
    \end{tabular*}
\end{table}

\subsection{Controls and Score Extraction}\label{nav:28}

We reuse 30 successful trajectories with five ordered prefix queries each (150 requests). Predictions and targets have eight elements. One control always returns $c_j=j/7$ for $j=0,\ldots,7$. The other returns eight values of 0.5. Neither control observes the video, task, query index, or outcome. We replace predictions only, retaining the evaluator's targets and metadata.

In frame-step mode with \texttt{last\_frame\_only=False}, the evaluator orders prefixes by frame step. For zero-based prefix $i$ and response length $L_i$, it selects prediction element $\min(i,L_i-1)$ and applies the same indexing rule to the target. The fixed ramp therefore yields
\begin{equation}
    s_i=c_i=\frac{i}{7},\qquad i=0,\ldots,4.
    \label{eq:fixed-output-indexing}
\end{equation}
The evaluator supplies the index, so identical responses at successive prefixes yield increasing scores.

With \texttt{last\_frame\_only=True}, the evaluator selects the last prediction and target element at each prefix. The ramp now yields five ones. The constant control yields five values of 0.5 under either rule. Pearson is undefined for these constant outputs. The evaluator records it as zero before averaging (Table~\ref{tab:protocol-control}).

\subsection{Results and Interpretation}\label{nav:29}

With indexed extraction, mean Pearson is 0.9525 for the fixed ramp and 0.9117 for RoboMeter. With last-element extraction, it is 0.8803 for RoboMeter and undefined for both controls. Because the rule also changes the target elements, the two modes need not evaluate against identical targets. Under indexed extraction, a high Pearson score alone does not establish recognition of visual progress.

\clearpage
\endgroup
\end{document}